\documentclass{article}

\usepackage{microtype}
\usepackage{graphicx}
\usepackage{booktabs}
\usepackage{hyperref}
\usepackage{xurl}

\let\APaddcontentsline\addcontentsline

\usepackage[preprint]{icml2026}

\usepackage{amsmath,amsfonts,bm}

\def\eqref#1{equation~\ref{#1}}
\def\1{\bm{1}}

\DeclareMathAlphabet{\mathsfit}{\encodingdefault}{\sfdefault}{m}{sl}
\SetMathAlphabet{\mathsfit}{bold}{\encodingdefault}{\sfdefault}{bx}{n}

\newcommand{\E}{\mathbb{E}}

\newcommand{\R}{\mathbb{R}}

\newcommand{\Var}{\mathrm{Var}}

\newcommand{\Cov}{\mathrm{Cov}}
\DeclareMathOperator{\Tr}{Tr}

\usepackage{url}
\usepackage{amsmath,amssymb,amsthm}
\usepackage{booktabs}
\usepackage{colortbl}
\usepackage{multirow}
\usepackage{graphicx}
\usepackage{float}
\usepackage{enumitem}
\usepackage[section,above]{placeins}
\usepackage{caption}

\newtheorem{theorem}{Theorem}
\newtheorem{proposition}{Proposition}
\newtheorem{corollary}{Corollary}
\newtheorem{lemma}{Lemma}
\theoremstyle{definition}

\newcommand{\Ncal}{\mathcal{N}}
\newcommand{\Hcal}{\mathcal{H}}
\newcommand{\Ogroup}{\mathrm{O}}
\newcommand{\He}{\mathrm{He}}
\newcommand{\method}{AP-JEPA}
\newcommand{\apsig}{AP+SIGReg}
\newcommand{\appair}{AP+PairSIGReg}

\definecolor{APgain}{HTML}{15607A}
\definecolor{APloss}{HTML}{A33A20}

\definecolor{armGrey}{HTML}{9CA3AF}
\definecolor{armDark}{HTML}{4B5563}
\definecolor{armBlue}{HTML}{0072B2}
\definecolor{armOrange}{HTML}{D55E00}

\usepackage{marvosym}

\makeatletter
\renewcommand{\printAffiliationsAndNotice}[1]{\global\icml@noticeprintedtrue%
  \stepcounter{@affiliationcounter}%
  {\let\thefootnote\relax\footnotetext{\hspace*{-\footnotesep}#1%
      \forloop{@affilnum}{1}{\value{@affilnum} < \value{@affiliationcounter}}{
        \textsuperscript{\arabic{@affilnum}}\csname @affilname\the@affilnum\endcsname
      }.%
      { }Emails: \icmlcorrespondingauthor@text.
      \ \\
      \Notice@String
    }
  }
}
\makeatother

\icmltitlerunning{Resolving Rotational Ambiguity in JEPA World Models}

\begin{document}

\twocolumn[
  \icmltitle{Resolving Rotational Ambiguity in JEPA World Models\\
    with Anisotropic Predictors}

  \icmlsetsymbol{equal}{*}
  \icmlsetsymbol{corr}{\Letter}

  \begin{icmlauthorlist}
    \icmlauthor{Carmen Wang}{equal,ind}
    \icmlauthor{Xin Gao}{equal,yale,corr}
  \end{icmlauthorlist}

  \icmlaffiliation{ind}{Independent Researcher}
  \icmlaffiliation{yale}{Yale University}

  \icmlcorrespondingauthor{Carmen Wang}{wangcarmen7@gmail.com}
  \icmlcorrespondingauthor{Xin Gao}{stella.gao@yale.edu}

  \icmlkeywords{Joint-Embedding Predictive Architectures, World Models,
    Identifiability, Representation Learning}

  \vskip 0.3in
]

\printAffiliationsAndNotice{\textsuperscript{*}Equal contribution; author
order was determined by a coin flip.
\textsuperscript{\Letter}Corresponding author. }

\addtocontents{toc}{\protect\setcounter{tocdepth}{-1}}

% --------------------------------------------------------------------------
% Body
% --------------------------------------------------------------------------
\begin{abstract}
Joint-Embedding Predictive Architectures (JEPAs) learn latent world models,
yet dense predictors and isotropic regularizers absorb arbitrary rotations,
leaving physical factors entangled. Recovering one factor per coordinate
therefore requires both the right subspace and basis. To fix the basis
without adding parameters or raising linear predictive risk, we introduce a
closed-form anisotropic predictor (\textbf{\method{}}). Its loss provably
splits into a rotation-invariant \textbf{\textit{dense-predictor term}} that
selects the subspace and a \textbf{\textit{cross-talk term}} that aligns
coordinates with factors of distinct timescales. However, nonlinear
encoders can still fill this subspace with spurious features, such as squares
of slow factors. We characterize when whitening and SIGReg prevent this and
propose PairSIGReg to jointly regularize consecutive embeddings, recovering
the factor subspace for any distinct timescale spectrum. Across six dynamical and image
benchmarks, \method{} with PairSIGReg raises average mean correlation
coefficient (MCC) from $.636$ to $.778$ while achieving the highest linear
readout ($R^2=.902$). Because cross-talk decouples from the subspace,
minimizing it in closed form on frozen I-JEPA and V-JEPA preserves linear
readout and lifts single-coordinate $R^2$ from~$.10$ to~$.81$. Finally, adding
these terms to the LeWM world model improves both its native MCC and its
goal-image planning success.
\end{abstract}

% In two columns, placeins' barrier at each \section would push the section to
% the page after a pending full-width float and leave the column half empty.
% Body floats are flushed once, before the bibliography (\APFloatBarrier).
\let\APFloatBarrier\FloatBarrier
\let\FloatBarrier\relax
% Body float settings, restored before the appendix: forbid sparse float-only
% pages (default 0.5) and allow three top floats per page (default 2), so that
% every figure and table can sit at the top of a text page.
\renewcommand{\floatpagefraction}{0.8}
\renewcommand{\dblfloatpagefraction}{0.8}
\setcounter{topnumber}{3}
\setcounter{dbltopnumber}{3}
\setlength{\floatsep}{8pt plus 2pt minus 2pt}
\setlength{\textfloatsep}{12pt plus 2pt minus 4pt}
\setlength{\dblfloatsep}{8pt plus 2pt minus 2pt}
\setlength{\dbltextfloatsep}{12pt plus 2pt minus 4pt}
\section{Introduction}
\label{sec:intro}

Joint-Embedding Predictive Architectures (JEPAs) learn representations by
predicting in embedding space rather than pixel space \citep{lecun2022path}.
The approach has proven effective across images, video, audio and point
clouds \citep{assran2023ijepa,bardes2024vjepa,fei2023ajepa,saito2025pointjepa},
and in world models that plan in embedding space
\citep{assran2025vjepa2,zhou2025dino,sobal2025learning,maes2026leworldmodel}.
LeJEPA recently put its training on a provable footing with an isotropic
Gaussian regularizer, SIGReg \citep{balestriero2025lejepa}. These objectives
share a blind spot, as they do not change when the representation space is
rotated. For representations $y,y'$ of consecutive observations, a dense
linear predictor $W$ gives the prediction loss $L_{\mathrm{dense}}$, and any
rotation $Q$ of the representation is absorbed into the predictor,
\begin{equation}
\begin{aligned}
&L_{\mathrm{dense}}=\min_W\E\|y'-Wy\|^2,\\
&\bigl\|Qy'-(QWQ^\top)\,Qy\bigr\|^2=\bigl\|y'-Wy\bigr\|^2 .
\end{aligned}
\label{eq:intro-rotation}
\end{equation}
The isotropic regularizers that prevent collapse are unchanged by $Q$ as
well, so the learned coordinates are fixed only up to an arbitrary rotation, as proven for LeJEPA and for action-conditioned world models
\citep{klindt2026lejepa,zhang2026identifiability}, and each coordinate can mix
several physical factors.

This \emph{rotational ambiguity} leaves JEPA representations non-identifiable.
Identifiability, the recovery of the true latent factors up to permutation and
sign, is a basic theoretical requirement in representation learning
\citep{locatello2019challenging,khemakhem2020ivae,zimmermann2021contrastive}.
Without it, the objective cannot distinguish the true factors from their
mixtures. For linear maps, signed permutations $\subset\Ogroup(n)\subset
\mathrm{GL}(n)$. Whitening already reduces the $\mathrm{GL}(n)$ ambiguity of a
regularized JEPA to $\Ogroup(n)$, and AP removes the remaining rotation. The
consequence is also practical. When physical factors are mixed across
coordinates, monitoring or controlling any one of them requires a decoder
trained on labels, which need not transfer between models because the rotation
is arbitrary. A factor with its own coordinate can instead be calibrated from
a handful of labels.

\begin{figure*}[t]
\centering
\includegraphics[width=\textwidth]{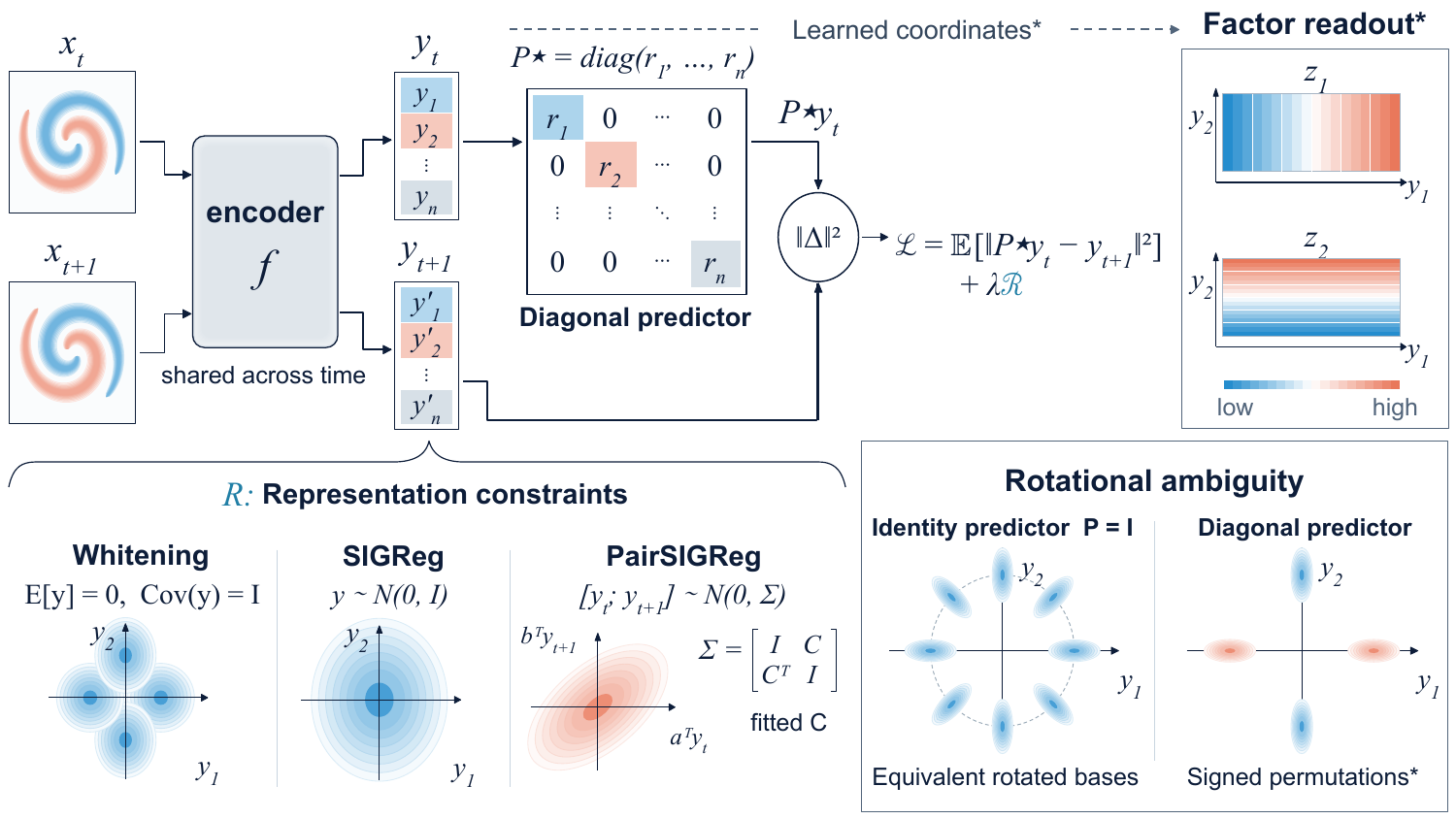}
\caption{\textbf{Anisotropic prediction and representation constraints.}
\method{} fits one coefficient per coordinate. When these coefficients differ,
the cross-talk term selects the basis, while the regularizer constrains which
features can enter the subspace. Starred outcomes require the factor subspace
and distinct temporal correlations under the stated assumptions.}

\label{fig:framework}
\end{figure*}

Recovering one factor per coordinate requires two things. The representation
must contain the factors (the right \emph{subspace}), and each coordinate must
carry a single factor (the right \emph{basis}). With a shoulder and a wrist
angle, the coordinates (shoulder, wrist) and (shoulder$+$wrist,
shoulder$-$wrist) span the same subspace and give the same full linear
readout, but only the first can be read one coordinate at a time, and
rotational ambiguity leaves this choice of basis arbitrary. Fixing the basis
requires an objective that prefers some coordinate systems over others, and
the data already contain such a signal, since physical factors typically
evolve at different rates. A factor with lag-one correlation $\rho_i$ is best
predicted by $\rho_i$ times itself, whereas a coordinate that mixes factors of
different rates must settle for a single compromise coefficient. Slow feature
analysis and temporal source separation build on this cue
\citep{wiskott2002sfa,hyvarinen2017temporallydependent,yao2022temporally}. A
dense predictor, however, sidesteps the compromise through its
cross-coordinate weights. We resolve this ambiguity with a minimal change that
removes them. \method{} replaces the dense predictor by an anisotropic one
(Figure~\ref{fig:framework}), a diagonal matrix with one coefficient per
coordinate,
\begin{equation}
L_{\mathrm{AP}}=\min_{P=\mathrm{diag}(p_1,\ldots,p_n)}\E\|y'-Py\|^2,
\label{eq:intro-ap}
\end{equation}
where each optimal $p_j$ has a closed-form least-squares solution from minibatch
moments, requiring neither labels nor extra parameters. Since $QPQ^\top$ is in
general not diagonal, a rotation can no longer be absorbed. Under whitening
and reversible dynamics, we prove that $L_{\mathrm{AP}}$ splits exactly into
two terms,
\begin{equation}
L_{\mathrm{AP}}
=\underbrace{L_{\mathrm{dense}}}_{\text{dense-predictor term}}
+\underbrace{\textstyle\sum_{j\ne l}\E[y_jy_l']^2}_{\text{cross-talk term}} .
\label{eq:intro-decomp}
\end{equation}
The \textbf{\textit{dense-predictor term}} is $L_{\mathrm{dense}}$ from
\eqref{eq:intro-rotation}, the loss of the best dense linear predictor. It is
rotation invariant and depends only on the subspace. The
\textbf{\textit{cross-talk term}} measures how much each coordinate predicts
the future of another, and depends on the basis. For two factors with lag-one
correlations $\rho_1,\rho_2$ and coordinates rotated by $\theta$ from the
factor axes,
\begin{equation}
\textstyle\sum_{j\ne l}\E[y_jy_l']^2=\tfrac12(\rho_1-\rho_2)^2\sin^2(2\theta),
\label{eq:rotation-penalty}
\end{equation}
which vanishes only at the factor axes, and everywhere when the timescales
coincide. AP thus
selects the basis whenever factors evolve on distinct timescales.
The two terms do not compete. A rotation within the subspace removes the
cross-talk without changing the dense-predictor term, so AP attains the same
minimum predictive risk as a dense linear predictor.

However, the encoder can produce features more predictable than genuine
factors. The square of a slow factor with $\rho_1=0.9$ has lag correlation
$0.81$, above a fast factor with $\rho_2=0.5$, and can replace it in the
selected subspace, a known failure of nonlinear slow features
\citep{wiskott2003theoretical,sprekeler2011relation}. We show that whitening
recovers the factor subspace exactly when $\rho_{\max}^2<\rho_{\min}$, and
SIGReg in a larger but still bounded regime of second-order stability. We then
propose PairSIGReg, which requires consecutive representations to be jointly
Gaussian with a fitted cross-time covariance. With AP, it recovers the factors
for every spectrum of distinct timescales when the constraints hold exactly and
the encoder preserves information, and degrades gracefully otherwise.

The split gives three ways to use \method{}. It can be trained from scratch
with PairSIGReg. On a frozen representation, a linear change of coordinates
leaves the dense-predictor term unchanged, so minimizing the cross-talk term
alone has a closed form. Inside a world model such as LeWM
\citep{maes2026leworldmodel}, the expressive predictor is kept for planning
and the AP terms are added to its loss (Figure~\ref{fig:lewm-body}).

Our contributions are as follows.
\begin{itemize}[leftmargin=1.2em,topsep=2pt,itemsep=1pt,parsep=0pt]
    \item We resolve the rotational ambiguity in JEPAs with \method{}, a
    closed-form anisotropic predictor with no extra parameters whose loss
    splits exactly into a dense-predictor and a cross-talk term, restoring
    identifiability up to permutation and sign at the same minimum predictive
    risk as a dense linear predictor.
    \item We characterize when whitening and SIGReg recover the factor
    subspace, and propose PairSIGReg, which recovers it for every spectrum of
    distinct timescales.
    \item Across six dynamical and image benchmarks, \method{} with PairSIGReg
    raises the average mean correlation coefficient (MCC) from $.636$ to
    $.778$ at the highest linear readout. Its closed form raises the
    single-coordinate $R^2$ of released I-JEPA and V-JEPA models
    \citep{assran2023ijepa,bardes2024vjepa} from $.10$ to $.81$, and in LeWM
    it raises goal-image planning success from $85\%$ to $100\%$ on Two-Room
    and from $72.7\%$ to $78.0\%$ on Cube.
\end{itemize}

\section{Related Work}
\label{sec:related}

\paragraph{JEPAs and latent world models.}
JEPAs learn by predicting the representation of one view from another
instead of reconstructing observations \citep{lecun2022path}, and they scale to
images and video \citep{assran2023ijepa,bardes2024vjepa}. The same principle
underlies world models that plan in latent space
\citep{assran2025vjepa2,zhou2025dino,sobal2025learning,maes2026leworldmodel}.
Collapse is avoided with a stop-gradient predictor \citep{grill2020byol},
variance and covariance penalties \citep{bardes2022vicreg}, whitening
\citep{ermolov2021whitening} or an isotropic Gaussian target
\citep{balestriero2025lejepa}. All of these mechanisms are invariant to
rotations of the representation. Existing analyses accordingly characterize
which features a JEPA retains, namely predictive and slowly varying ones
\citep{littwin2024jepa,sobal2022joint}, and not the coordinates in which they
are expressed.

\paragraph{Identifiability.}
Without inductive biases, latent factors cannot be identified from
observations \citep{locatello2019challenging}. Temporal structure is a common
remedy. Nonlinear ICA identifies sources from nonstationarity or temporal
dependence, but requires them to be non-Gaussian or nonstationary
\citep{hyvarinen2016timecontrastive,hyvarinen2017temporallydependent,yao2022temporally}.
Contrastive objectives recover the latents up to a linear or orthogonal map
\citep{zimmermann2021contrastive,roeder2021linear}, unless positive pairs vary
the factors by different amounts \citep{rusak2025infonce}. For JEPAs,
\citet{klindt2026lejepa} show that LeJEPA recovers Gaussian latents up to an
orthogonal map, and \citet{zhang2026identifiability} extend this result to
action-conditioned world models. Our work closes this remaining orthogonal
gap. Recent JEPA variants obtain additional structure by prescribing it,
through a Hamiltonian geometry \citep{alvarez2026hamjepa}, a progression
subspace \citep{thil2026subspace} or one Gaussian-process kernel per channel
\citep{wei2026lejepafgp}. \method{} prescribes none of these and learns the
timescales from data.

\paragraph{Slow features and spectral methods.}
Slow feature analysis extracts slowly varying features
\citep{wiskott2002sfa}, but a harmonic of a slow factor can outrank a faster
factor \citep{wiskott2003theoretical,sprekeler2011relation}, and we
characterize when a regularizer rules this out. Neural spectral methods break
the same rotational symmetry with masked gradients, a sequential game or fixed
per-dimension weights
\citep{pfau2020spectral,gemp2021eigengame,wang2021towards}, whereas \method{}
learns the asymmetry from data. On frozen features, the closed-form minimizer
of our cross-talk term coincides with the rotation of AMUSE, a classical
method for blind source separation \citep{tong1991indeterminacy}. AMUSE
presupposes features that already contain the sources linearly, and our
contribution is to establish when a learned JEPA representation meets this
premise. Appendix~\ref{app:related-work} gives a longer discussion, including
LIFS, Koopman embeddings, SlowVAE and linear identifiability in meta-learning
\citep{belloulata2026lifs,lusch2018deep,klindt2021temporalsparse,blanke2024interpretable,nzoyem2025neural}.

\section{Preliminaries}
\label{sec:prelim}

A latent state $z\in\R^n$ evolves to $z'$ and is observed through an unknown
injective map $g$. The JEPA encoder $f$ yields $y=f(g(z))$ and
$y'=f(g(z'))$. We analyze the induced map $h:=f\circ g$ from states to
representations, while training optimizes $f$.

\paragraph{Dynamics.} Following \citet{klindt2026lejepa}, we analyze independent
stationary Gaussian factors,
\begin{equation}
z_i'=\rho_i z_i+\sqrt{1-\rho_i^2}\,\eta_i,\quad
z,\eta\sim\Ncal(0,I_n),\ \eta\perp z.
\label{eq:ou}
\end{equation}
Each factor has a standard Gaussian marginal, and a larger lag-one correlation
$\rho_i\in(0,1)$ means slower variation. We order
$\rho_1\ge\cdots\ge\rho_n$ only for notation, not as input to the learner.

\paragraph{Anti-collapse constraints.} At the population level we compare three
nested constraint sets,
\begin{equation}
\begin{gathered}
\Hcal_{\mathrm{pair}}\subseteq\Hcal\subseteq\mathcal C_2,\\
\Hcal=\bigl\{h:h_\#\Ncal(0,I_n)=\Ncal(0,I_n)\bigr\},\\
\mathcal C_2=\bigl\{h:\E[h(z)]=0,\ \Cov(h(z))=I_n\bigr\},
\end{gathered}
\label{eq:constraint}
\end{equation}
where $h_\#$ denotes the law of $h(z)$. They are the exact zero sets of three
regularizers, namely whitening ($\mathcal C_2$, the second-moment relaxation
of $\Hcal$), LeJEPA's SIGReg ($\Hcal$, \citealp{balestriero2025lejepa}) and
PairSIGReg (\S\ref{sub:pairsigreg}), whose zero set
$\Hcal_{\mathrm{pair}}$ additionally requires $(h(z),h(z'))$ to be jointly
Gaussian. The three sets agree on linear maps, which are exactly
$h(z)=Qz$ with $Q\in\Ogroup(n)$, but a nonlinear feature can be whitened without
being Gaussian, and Gaussian at each time without being jointly Gaussian across
time. We call $h$ \emph{information preserving} if $z$ is a.s.\ a measurable
function of $h(z)$.

Coordinate-level recovery means $h(z)=D\Pi z$, with permutation $\Pi$ and
$D=\mathrm{diag}(\pm1)$, and we call such an $h$ an \emph{axis map}. No
objective that treats coordinates alike can do better, and equal-correlation
factors are identifiable only up to rotations within their joint subspace.

\section{Anisotropic Predictor JEPA}
\label{sec:method}

\subsection{An anisotropic predictor}
\label{sub:predictor}

\method{} keeps the JEPA encoder and replaces the dense predictor $W$ by a
diagonal one, $P=\mathrm{diag}(p_1,\ldots,p_n)$, which predicts each coordinate
from its own past value instead of from a mixture of all coordinates. The
prediction loss of \eqref{eq:intro-ap} then splits into $n$ one-dimensional
least-squares problems, $\min_{p_j}\E[(y_j'-p_jy_j)^2]$, each solved in closed
form by the regression coefficient $r_j$. Needing only $\E[y_j^2]>0$, the
optimal predictor is exact at every training step. Substituting it gives
\begin{equation}
\begin{aligned}
L_{\mathrm{AP}}(h)&=\sum_{j=1}^n\E\bigl[(y_j'-r_jy_j)^2\bigr],\quad
r_j=\frac{\E[y_jy_j']}{\E[y_j^2]},\\
&=\sum_{j=1}^n\Bigl(\E[y_j'^2]-\frac{\E[y_jy_j']^2}{\E[y_j^2]}\Bigr).
\end{aligned}
\label{eq:closed-form-r}
\end{equation}
Each minibatch estimates every $r_j$ from its moments at cost $O(Bn)$. Since
$r_j$ minimizes the minibatch loss, the gradient through it vanishes (envelope
theorem), so backpropagating through the closed form is the same as holding
$P$ fixed. The prediction loss alone admits collapsed solutions such as a
constant $y$, so the encoder minimizes $L_{\mathrm{AP}}+\lambda\mathcal R$ for
an anti-collapse regularizer $\mathcal R$ whose zero set is one of the classes
in \eqref{eq:constraint}. The next subsections ask which one is needed. On all
three classes $y$ and $y'$ have zero mean and identity covariance, so
$r_j=\E[y_jy_j']$ and $L_{\mathrm{AP}}=\sum_j(1-r_j^2)$. The coefficients break
the rotation symmetry only when they differ. A shared scalar or the identity
is also diagonal and, like a dense predictor, absorbs any rotation,
$(h,P)\mapsto(Qh,QPQ^\top)$. Our analysis replaces $\lambda\mathcal R$
by its exact zero set and studies $\min_{h\in\mathcal C}L_{\mathrm{AP}}(h)$
(Appendix~\ref{app:theory}).

\subsection{Subspace and basis: an exact decomposition}
\label{sub:axis}

For such $h$, let $K:=\E[y\,y'^\top]$, with entries $K_{jl}=\E[y_jy_l']$. It is
symmetric because \eqref{eq:ou} is reversible. The diagonal predictor leaves
$1-K_{jj}^2$ per coordinate and the dense predictor, $W=K^\top$, leaves
$n-\|K\|_F^2$ in total, so subtracting gives \eqref{eq:intro-decomp},
\begin{equation}
L_{\mathrm{AP}}
=\underbrace{n-\|K\|_F^2}_{\text{dense-predictor term}}
+\underbrace{\textstyle\sum_{j\ne l}K_{jl}^2}_{\text{cross-talk term}} .
\label{eq:decomp}
\end{equation}
The dense-predictor term measures how predictable the span of $y$ is and is
rotation invariant, since $y\mapsto Qy$ maps $K$ to $QKQ^\top$. The cross-talk
term measures how much of it crosses between coordinates, which a diagonal
predictor cannot use, and it vanishes exactly when $K$ is diagonal.

\begin{theorem}[Subspace--basis decomposition]
\label{thm:decomp}
Let $\mathcal C\subseteq\mathcal C_2$ be closed under $h\mapsto Qh$, as
$\mathcal C_2$, $\Hcal$ and $\Hcal_{\mathrm{pair}}$ are. Then $h$ minimizes
$L_{\mathrm{AP}}$ over $\mathcal C$ iff (a) $h$ minimizes the
dense-predictor term over $\mathcal C$ (the \emph{subspace condition}) and
(b) $K(h)$ is diagonal (the \emph{basis condition}). Moreover,
$\inf_{\mathcal C}L_{\mathrm{AP}}=\inf_{\mathcal C}L_{\mathrm{dense}}$, and if $K$
has distinct eigenvalues, (b) fixes the coordinates within the span up to
signed permutation.
\end{theorem}

The subspace condition is decided by the regularizer, and the basis condition
by the predictor, which meets it whenever the factors have distinct lag
correlations.

\begin{proposition}[Linear maps: the basis step]
\label{prop:learned}
Under \eqref{eq:ou}, minimize \eqref{eq:closed-form-r} over linear induced maps
$h_Q(z)=Qz$, $Q\in\Ogroup(n)$, and diagonal predictors. For pairwise distinct
$\rho_i$, the global minimizers are exactly $Q=D\Pi$, where $D$ is a diagonal
sign matrix and $\Pi$ a permutation, with $p_j^\star=r_j=\rho_{\pi(j)}$, so the
coefficients recover the lag-one correlation spectrum. Tied correlations leave
orthogonal freedom within the tied subspaces.
\end{proposition}

In the factor basis $K=\Lambda$ is diagonal, while any other basis mixes the
$\rho_i$ into off-diagonal entries, as in \eqref{eq:rotation-penalty}. The same
step also realigns a learned representation. Whitening it and rotating it into
the eigenbasis of its symmetrized lag-one covariance minimizes
$L_{\mathrm{AP}}$ over its whitening linear maps without changing its span or
linear readout (Proposition~\ref{prop:posthoc},
Appendix~\ref{app:posthoc-theory}), and \S\ref{sec:transformer-extension}
applies it to released JEPAs.

\begin{table}[t]
\centering
\caption{\textbf{Regularizer hierarchy under a shared anisotropic predictor.}
``Second-order'' means stability along all curves in $\Hcal$ through the axis
map, not global optimality.}
\label{tab:ladder}
\footnotesize
\setlength{\tabcolsep}{3pt}
\begin{tabular*}{\linewidth}{@{\extracolsep{\fill}}lll@{}}
\toprule
Regularizer & Global & Beyond that \\
(constrains) & recovery & regime \\
\midrule
Whitening $\mathcal C_2$ & iff $\rho_1^2<\rho_n$ & a harmonic \\
\quad (second moments) & & replaces $z_n$ \\
SIGReg $\Hcal$ & if $\rho_1^2<\rho_n$ & second-order iff \\
\quad (law of $y$) & & $\rho_2/\rho_1<\tau_*$ ($n{=}2$) \\
PairSIGReg $\Hcal_{\mathrm{pair}}$ & every spectrum & --- \\
\quad (joint law of $(y,y')$) & & \\
\bottomrule
\end{tabular*}
\end{table}

\subsection{Which regularizer selects the subspace}
\label{sub:dangerous}

When training from scratch, the predictor handles the basis condition, and
recovery hinges on the subspace condition. It fails when a nonlinear encoder
produces features more predictable than the factors, because the regularizer
decides which functions of $z$ are admissible and the loss keeps the most
predictable ones. Predictability is measured by the transition operator
$(T\varphi)(z):=\E[\varphi(z')\mid z]$. The dense-predictor term equals
$n-\sum_i\mu_i^2$, where $\mu_i$ are the eigenvalues of $T$ compressed to the
span of $h$. By interlacing, $\mu_i\le\kappa_i$, the eigenvalues of $T$ on
mean-zero functions, so the best span is the top admissible eigenspace. Under
\eqref{eq:ou} the eigenfunctions are the Hermite polynomials $\He_k$, with
eigenvalues $\lambda_k=\prod_i\rho_i^{k_i}$ (Mehler's formula). The factors are
the degree-one modes, with eigenvalues $\rho_i$, and the strongest competitor
is the harmonic $\He_2(z_1)=(z_1^2-1)/\sqrt2$, with eigenvalue $\rho_1^2$.
Stronger constraints remove more competitors
\mbox{(Table~\ref{tab:ladder})}, but whitening and SIGReg do so only for some
spectra.

\paragraph{Whitening: a narrow regime.} It admits all whitened features, and
the subspace condition is $\rho_1^2<\rho_n$.

\begin{proposition}[Whitening: recovery iff the factors win outright]
\label{prop:nonlinear-axis}
Assume \eqref{eq:ou} and pairwise distinct correlations. Over $h\in\mathcal C_2$,
signed permutations are the unique global minimizers of $L_{\mathrm{AP}}$ if
and only if $\rho_1^2<\rho_n$, i.e.\ every factor outranks the strongest
nonlinear harmonic.
\end{proposition}

In the \emph{dangerous} regime $\rho_1^2\ge\rho_n$ the harmonic can enter the
best span in place of the fastest factor. With $\rho_1=0.95$, avoiding it
already requires $\rho_i>0.9025$ for all $i$.

\paragraph{SIGReg: the same global regime, a larger local one.} Marginal
matching excludes the bare harmonic (excess kurtosis $12$), and since
$\Hcal\subset\mathcal C_2$ it inherits the global guarantee when
$\rho_1^2<\rho_n$. It cannot exclude measure-preserving \emph{deformations} of
the harmonic, which keep every marginal Gaussian while turning the fast
coordinate toward $\He_m(z_1)$, $m\ge2$. Theorem~\ref{thm:block}
(Appendix~\ref{app:global}) gives the second variation along all such curves in
every dimension. For $n=2$ the axis map is stable iff
$\rho_2/\rho_1<\tau_*(\rho)$, an explicit threshold. This window contains the
whitening regime but is finite and shrinks at fine stride. For
$\rho_i=e^{-\mu_i\delta}$, $\delta\to0$, stability is lost once
$\mu_2>4\mu_1$. Neither covers every spectrum.

\subsection{PairSIGReg: joint Gaussianity across time}
\label{sub:pairsigreg}

SIGReg requires each embedding $y$ to be Gaussian. PairSIGReg additionally
requires the consecutive pair $(y,y')$ to be jointly Gaussian, applying the
sliced test to the stacked pair $u=[y;y']\in\R^{2n}$,
\begin{equation}
\begin{aligned}
\mathcal R_{\mathrm{Pair}}(f)
={}&\sum_{w\in\{y,y'\}}\bigl(\|\E w\|_2^2+\|\Cov(w)-I_n\|_F^2\bigr)\\
&+\eta\,\E_{v,t}\bigl|\phi_v(t)-\phi_{\mathrm G,v}(t)\bigr|^2,
\end{aligned}
\label{eq:pairsig}
\end{equation}
where $\phi_v(t)=\E\exp(itv^\top(u-\E u))$ and $\phi_{\mathrm G,v}$ is the
characteristic function of $\Ncal(0,v^\top\Cov(u)v)$. With $\eta>0$ and direction and
frequency measures of full support, the exact zero set is
$\Hcal_{\mathrm{pair}}$. The cross-time covariance is fitted, not prescribed,
so the basis still comes only from the predictor. Minibatch moments and random
slices implement the regularizer at SIGReg's cost.

\begin{theorem}[Global identification with PairSIGReg]
\label{thm:pair}
Under \eqref{eq:ou}, let $h=f\circ g$ be information preserving with
$\mathcal R_{\mathrm{Pair}}(f)=0$. Then $h(z)=Qz$ a.s.\ for some
$Q\in\Ogroup(n)$. For pairwise distinct $\rho_i$, the minimizers of
\eqref{eq:closed-form-r} over such maps are exactly $h(z)=D\Pi z$, with
$p_j^\star=\rho_{\pi(j)}$.
\end{theorem}

Joint Gaussianity confines every admissible feature to the degree-one span.
It makes $\E[h(z')\mid h(z)]$ linear in $h(z)$, so for an information-preserving
$h$ the span of $h$ is invariant under $T$ and consists of Hermite polynomials,
and a polynomial of a Gaussian vector is itself Gaussian only if it is linear.
The subspace condition therefore holds for every spectrum, and the basis
condition follows from Proposition~\ref{prop:learned}. When the constraints
hold only approximately, recovery degrades gracefully
(Proposition~\ref{prop:approx}, Appendix~\ref{app:approx}). The error of each
coordinate is bounded by the linear-readout deficit, the cross-talk and the gap
between its lag correlation and the rest of the lag spectrum.

\section{Experiments}
\label{sec:experiments}
\begingroup
% Local flexibility: no hard page breaks or subsection float barriers.
\renewcommand{\topfraction}{0.9}
\renewcommand{\dbltopfraction}{0.9}
\renewcommand{\bottomfraction}{0.8}
\renewcommand{\textfraction}{0.1}
\renewcommand{\floatpagefraction}{0.85}
\renewcommand{\dblfloatpagefraction}{0.85}

\begin{figure*}[t]
\centering
\includegraphics[width=0.85\linewidth]{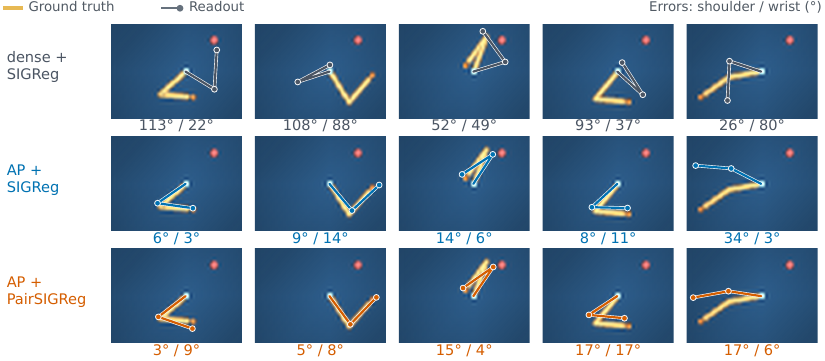}
\caption{\textbf{Low-dimensional Reacher-hard factor readout.} On five
held-out frames, frozen readouts decode shoulder and wrist angles, with errors
below each frame and the rendered arm as ground truth.}
\label{fig:reacher-joint-readout}
\end{figure*}

We test whether AP gives each factor its own coordinate without losing linear
readout (\S\ref{sec:exp-main}), realigns released JEPAs
(\S\ref{sec:transformer-extension}), carries over to world-model planning
(\S\ref{sec:exp-planning}), and depends on the regularizer and on distinct
timescales as predicted (\S\ref{sec:exp-mechanism}--\ref{sec:exp-ablation}).

\textbf{Metrics.} On held-out data, MCC averages the absolute Pearson
correlations between factors and coordinates after one-to-one Hungarian
matching, testing whether each factor has its own coordinate. Full $R^2$
averages over factors the $R^2$ of a ridge probe on all coordinates, testing
linear readability in any basis. High full $R^2$ with low MCC thus marks
rotational ambiguity.
\textbf{Datasets.} We train on OU-Spiral, a two-factor Ornstein--Uhlenbeck
process seen through an invertible spiral map, on Reacher-hard and Cartpole
from DeepMind Control \citep{tassa2018deepmindcontrol}, paired by a fixed
frame stride, and on MPI3D \citep{gondal2019transfer}, Falcor3D and Isaac3D
\citep{nie2020semisupervised}, static image sets whose transitions we
construct by stepping the factors. For released I-JEPA \citep{assran2023ijepa} and V-JEPA
\citep{bardes2024vjepa}, we also report top-1 accuracy on Kinetics-400 (K400)
\citep{kay2017kinetics} and Something-Something-v2 (SSv2)
\citep{goyal2017something}.
\textbf{Baselines.} We compare \apsig{} and \appair{} with LeJEPA
\citep{balestriero2025lejepa} and dense+SIGReg, which differ from AP only in
the predictor (identity and dense linear), and with VICReg
\citep{bardes2022vicreg}, BYOL \citep{grill2020byol}, Barlow Twins
\citep{zbontar2021barlow} and SimDINO \citep{wu2025simdino}, whose two views
are the temporal pair. Within a benchmark all methods share the encoder and
pairs. Results are over five seeds on held-out splits. The AP terms add no
parameters and modest time ($3.07$\,s per Reacher-hard epoch, or $3.76$\,s
with PairSIGReg, against $2.89$\,s for LeJEPA).
Appendix~\ref{app:experiments} gives the protocols, and
Appendix~\ref{app:additional-results} full results and cost.

\begin{table*}[t]
\centering
\caption{\textbf{Factor recovery on benchmarks with native transitions.} MCC
and full $R^2$, mean $\pm$ SD over five seeds. The average weights benchmarks
equally. Bold and underline mark the best and second-best method in each
column.}
\label{tab:main}
% [0,1] scale; bold = best, underline = second best per column.
\setlength{\tabcolsep}{2pt}
\renewcommand{\arraystretch}{1.04}
\footnotesize
\begin{tabular*}{\linewidth}{@{\extracolsep{\fill}}l*{8}{c}@{}}
\toprule
 & \multicolumn{2}{c}{OU-Spiral} & \multicolumn{2}{c}{Reacher-hard} & \multicolumn{2}{c}{Cartpole} & \multicolumn{2}{c}{Average} \\
\cmidrule(lr){2-3}\cmidrule(lr){4-5}\cmidrule(lr){6-7}\cmidrule(l){8-9}
Method & MCC & $R^2$ & MCC & $R^2$ & MCC & $R^2$ & MCC & $R^2$ \\
\midrule
BYOL & $.819{\scriptstyle\pm.110}$ & $.808{\scriptstyle\pm.098}$ & $.606{\scriptstyle\pm.035}$ & $.675{\scriptstyle\pm.040}$ & $.483{\scriptstyle\pm.023}$ & $.643{\scriptstyle\pm.028}$ & $.636$ & $.709$ \\
Barlow Twins & $.944{\scriptstyle\pm.024}$ & $.945{\scriptstyle\pm.007}$ & $.362{\scriptstyle\pm.018}$ & $.458{\scriptstyle\pm.039}$ & $.405{\scriptstyle\pm.068}$ & $.672{\scriptstyle\pm.017}$ & $.570$ & $.692$ \\
VICReg & $.944{\scriptstyle\pm.022}$ & $.928{\scriptstyle\pm.027}$ & $.541{\scriptstyle\pm.028}$ & $.648{\scriptstyle\pm.010}$ & $.407{\scriptstyle\pm.040}$ & $.662{\scriptstyle\pm.027}$ & $.631$ & $.746$ \\
SimDINO & $.767{\scriptstyle\pm.103}$ & $.853{\scriptstyle\pm.150}$ & $.489{\scriptstyle\pm.072}$ & $.604{\scriptstyle\pm.070}$ & $.492{\scriptstyle\pm.049}$ & $.775{\scriptstyle\pm.048}$ & $.582$ & $.744$ \\
LeJEPA & $.520{\scriptstyle\pm.055}$ & $.450{\scriptstyle\pm.012}$ & $.347{\scriptstyle\pm.030}$ & $.583{\scriptstyle\pm.007}$ & $.356{\scriptstyle\pm.031}$ & $.772{\scriptstyle\pm.013}$ & $.408$ & $.602$ \\
dense+SIGReg & $.913{\scriptstyle\pm.037}$ & $\underline{.949}{\scriptstyle\pm.014}$ & $.562{\scriptstyle\pm.054}$ & $\mathbf{.959}{\scriptstyle\pm.001}$ & $.563{\scriptstyle\pm.046}$ & $\mathbf{.867}{\scriptstyle\pm.004}$ & $.679$ & $\mathbf{.925}$ \\
\rowcolor[gray]{0.94}
\apsig{} & $\underline{.966}{\scriptstyle\pm.008}$ & $.941{\scriptstyle\pm.017}$ & $\underline{.888}{\scriptstyle\pm.083}$ & $.928{\scriptstyle\pm.041}$ & $\underline{.668}{\scriptstyle\pm.057}$ & $\underline{.862}{\scriptstyle\pm.007}$ & $\underline{.841}$ & $.910$ \\
\rowcolor[gray]{0.94}
\appair{} & $\mathbf{.975}{\scriptstyle\pm.004}$ & $\mathbf{.962}{\scriptstyle\pm.003}$ & $\mathbf{.947}{\scriptstyle\pm.019}$ & $\underline{.957}{\scriptstyle\pm.003}$ & $\mathbf{.699}{\scriptstyle\pm.034}$ & $.854{\scriptstyle\pm.002}$ & $\mathbf{.874}$ & $\underline{.924}$ \\
\bottomrule
\end{tabular*}
\end{table*}

\begin{table*}[t]
\centering
\caption{\textbf{Factor recovery on image datasets with constructed
transitions.} Format as in Table~\ref{tab:main}. MPI3D averages its real, toy
and realistic versions.}
\label{tab:factor-grid}
% [0,1] scale; bold = best, underline = second best per column.
\setlength{\tabcolsep}{2pt}
\renewcommand{\arraystretch}{1.04}
\footnotesize
\begin{tabular*}{\linewidth}{@{\extracolsep{\fill}}l*{8}{c}@{}}
\toprule
 & \multicolumn{2}{c}{MPI3D (3-var.\ avg.)} & \multicolumn{2}{c}{Falcor3D} & \multicolumn{2}{c}{Isaac3D} & \multicolumn{2}{c}{Average} \\
\cmidrule(lr){2-3}\cmidrule(lr){4-5}\cmidrule(lr){6-7}\cmidrule(l){8-9}
Method & MCC & $R^2$ & MCC & $R^2$ & MCC & $R^2$ & MCC & $R^2$ \\
\midrule
BYOL & $.349{\scriptstyle\pm.016}$ & $.650{\scriptstyle\pm.027}$ & $.858{\scriptstyle\pm.039}$ & $.871{\scriptstyle\pm.002}$ & $\underline{.701}{\scriptstyle\pm.044}$ & $.751{\scriptstyle\pm.016}$ & $\underline{.636}$ & $.757$ \\
Barlow Twins & $.294{\scriptstyle\pm.026}$ & $.511{\scriptstyle\pm.043}$ & $.768{\scriptstyle\pm.028}$ & $.861{\scriptstyle\pm.002}$ & $.608{\scriptstyle\pm.046}$ & $.693{\scriptstyle\pm.058}$ & $.556$ & $.688$ \\
VICReg & $.064{\scriptstyle\pm.004}$ & $.015{\scriptstyle\pm.005}$ & $.821{\scriptstyle\pm.034}$ & $.857{\scriptstyle\pm.002}$ & $.666{\scriptstyle\pm.021}$ & $.729{\scriptstyle\pm.008}$ & $.517$ & $.534$ \\
SimDINO & $.274{\scriptstyle\pm.022}$ & $.327{\scriptstyle\pm.035}$ & $.612{\scriptstyle\pm.064}$ & $.773{\scriptstyle\pm.031}$ & $.626{\scriptstyle\pm.065}$ & $\underline{.814}{\scriptstyle\pm.028}$ & $.504$ & $.638$ \\
LeJEPA & $\underline{.364}{\scriptstyle\pm.023}$ & $\underline{.826}{\scriptstyle\pm.020}$ & $.456{\scriptstyle\pm.033}$ & $.890{\scriptstyle\pm.001}$ & $.306{\scriptstyle\pm.013}$ & $.526{\scriptstyle\pm.023}$ & $.375$ & $.748$ \\
dense+SIGReg & $.314{\scriptstyle\pm.026}$ & $.660{\scriptstyle\pm.089}$ & $.837{\scriptstyle\pm.021}$ & $.931{\scriptstyle\pm.004}$ & $.473{\scriptstyle\pm.039}$ & $\mathbf{.836}{\scriptstyle\pm.054}$ & $.541$ & $\underline{.809}$ \\
\rowcolor[gray]{0.94}
\apsig{} & $.225{\scriptstyle\pm.049}$ & $.408{\scriptstyle\pm.113}$ & $\mathbf{.915}{\scriptstyle\pm.074}$ & $\mathbf{.943}{\scriptstyle\pm.002}$ & $.691{\scriptstyle\pm.048}$ & $.800{\scriptstyle\pm.005}$ & $.610$ & $.717$ \\
\rowcolor[gray]{0.94}
\appair{} & $\mathbf{.404}{\scriptstyle\pm.019}$ & $\mathbf{.899}{\scriptstyle\pm.004}$ & $\underline{.912}{\scriptstyle\pm.044}$ & $\underline{.938}{\scriptstyle\pm.002}$ & $\mathbf{.729}{\scriptstyle\pm.063}$ & $.802{\scriptstyle\pm.011}$ & $\mathbf{.681}$ & $\mathbf{.880}$ \\
\bottomrule
\end{tabular*}
\end{table*}

\subsection{Factor recovery from scratch}
\label{sec:exp-main}

Figure~\ref{fig:reacher-joint-readout} shows what is at stake. On a held-out
Reacher-hard episode, dense+SIGReg decodes the joints from all coordinates as well
as \method{}, yet its low-dimensional readouts miss them.
Tables~\ref{tab:main} and~\ref{tab:factor-grid} show that this gap is general.
On Reacher-hard, Cartpole and Isaac3D, dense+SIGReg attains the highest full $R^2$
but only $.47$--$.56$ MCC, so the factors are present but spread over rotated
coordinates. The anisotropic predictor removes this rotation. On the
native-transition benchmarks, \appair{} attains the highest MCC at essentially
the same full $R^2$ as dense+SIGReg (e.g., $.947$ versus $.562$ MCC on
Reacher-hard), so the gain lies in how the information is arranged rather than in
how much of it is kept. On the image datasets, it leads in both metrics on
average. \apsig{} comes close on most benchmarks, but since SIGReg excludes
non-factor features only in a limited regime (\S\ref{sec:method}), it can lose
a factor, as it does on MPI3D. There the scene is fixed within each pair
($\rho=1$), so $\rho_{\max}^2>\rho_{\min}$, and redrawing the scene within
pairs lets SIGReg keep both arm factors. MPI3D is hard for every method,
because its two arm axes decorrelate at nearly the same rate and MCC stays at
about $.40$ or below. Even so, \appair{} leads both metrics on each of the
three MPI3D versions and keeps every factor reliably readable.

\subsection{Post-hoc recovery in pretrained JEPAs}
\label{sec:transformer-extension}

By Theorem~\ref{thm:decomp}, the AP loss selects subspace and basis through
separate terms, so a frozen representation can be realigned without
retraining. Minimizing the cross-talk term alone has a closed form, which
whitens the features and rotates them into the eigenbasis of their symmetrized
lag-one covariance. We
fit this post-hoc AP map on MPI3D walk pairs whose two arm axes move under
different step laws ($\rho=.896$ and $.716$, unlike the tied training pairs of
Table~\ref{tab:factor-grid}) and apply it to
released I-JEPA and V-JEPA features (Table~\ref{tab:transformer-extension}).
Native features exhibit this rotational ambiguity. Full $R^2$ is near $.90$,
yet MCC is about $.30$ and single-coordinate $R^2$, the $R^2$ of an affine fit
of each factor on its matched coordinate, is only about $.10$. Post-hoc AP
raises MCC to about $.90$ and single-coordinate $R^2$ to about $.80$. The map
is invertible, so linear decodability is preserved. Full $R^2$ changes by at
most $.002$, and top-1 by $-1.9$ to $+0.1$ points, as the L2-regularized probe
is not invariant to the whitening step of the map.

\begin{table}[t]
\centering
\caption{\textbf{Post-hoc coordinate recovery in released JEPAs.} Frozen
ViT-H/14 (I-JEPA) and ViT-L/16 (V-JEPA) features. AP rows apply the post-hoc
AP map, with the change from native in small type. Top-1 uses a linear probe
on pooled features.}
\label{tab:transformer-extension}
% Measured on official released checkpoints with zero additional training;
% absolute top-1 is protocol-specific
% and is not comparable to published multi-view or attentive-head numbers.
% Single-column layout: the AP-minus-native change is printed only for the two
% coordinate metrics, the claimed effect; full R^2 and top-1 barely move.
\setlength{\tabcolsep}{2pt}
\renewcommand{\arraystretch}{1.04}
\footnotesize
\newcommand{\dgain}[1]{{\scriptsize\color{APgain}$\mathbf{#1}$}}
\begin{tabular*}{\linewidth}{@{\extracolsep{\fill}}ll r@{\,}l r@{\,}l c cc@{}}
\toprule
& & \multicolumn{5}{c}{MPI3D} & \multicolumn{2}{c}{Top-1 (\%)} \\
\cmidrule(lr){3-7}\cmidrule(l){8-9}
& & \multicolumn{2}{c}{MCC} & \multicolumn{2}{c}{single $R^2$} & full $R^2$
  & K400 & SSv2 \\
\midrule
\multirow{2}{*}{I-JEPA} & native & $.283$ & & $.084$ & & $.915$ & $49.9$ & $20.0$ \\
         & AP & $\mathbf{.909}$ & \dgain{+.626} & $\mathbf{.826}$ & \dgain{+.742}
              & $.913$ & $48.2$ & $18.6$ \\
\addlinespace[3pt]
\multirow{2}{*}{V-JEPA} & native & $.323$ & & $.107$ & & $.892$ & $54.3$ & $48.4$ \\
         & AP & $\mathbf{.893}$ & \dgain{+.570} & $\mathbf{.798}$ & \dgain{+.691}
              & $.890$ & $54.4$ & $46.5$ \\
\bottomrule
\end{tabular*}
\let\dgain\undefined

\end{table}

\subsection{Planning with a JEPA world model}
\label{sec:exp-planning}

\begin{figure*}[t]
\centering
\includegraphics[width=0.92\linewidth]{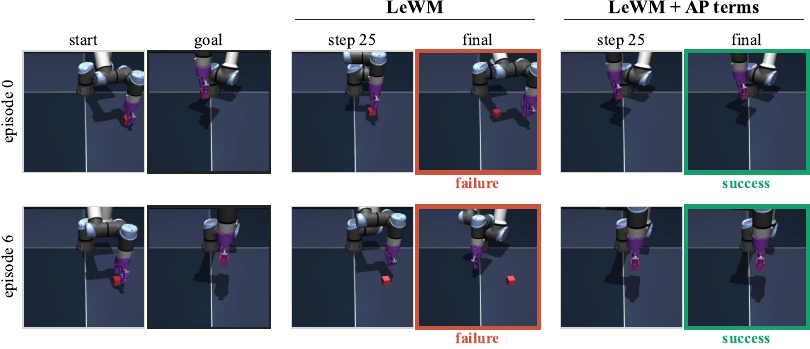}
\caption{\textbf{Goal-image planning on OGBench Cube} (LeWM's official
evaluation, seed $42$, training seed $42$, $50$-step budget). Rows show the
first two episodes in official order on which only the AP model succeeds
(there are $5$, and the reverse occurs on $3$). LeWM leaves the cube on the
table, whereas the AP model reaches the goal.}
\label{fig:lewm-body}
\end{figure*}

\begin{figure*}[t]
\centering
\includegraphics[width=\linewidth]{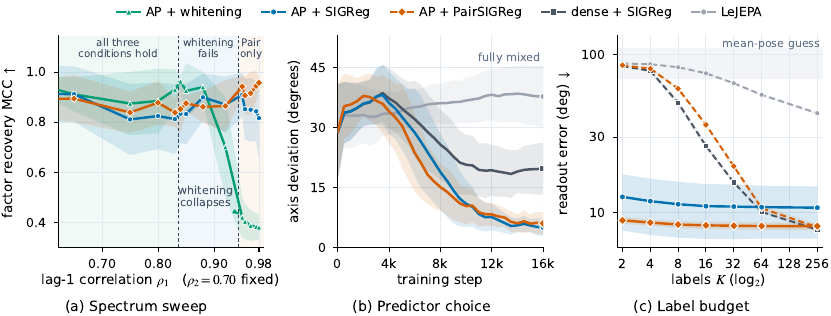}
\caption{\textbf{Mechanism diagnostics.} \textbf{(a)} MCC on controlled OU
data as $\rho_1$ grows at $\rho_2=0.70$. Shading marks, from left, where all
three regularizers recover the factors, where whitening fails, and where only
PairSIGReg's guarantee holds (SIGReg's extension is second-order).
\textbf{(b)} Axis deviation on OU-Spiral, from $0^\circ$ at the factor axes to
$45^\circ$ when fully mixed. Only the AP variants rotate onto the factor axes.
\textbf{(c)} Reacher-hard shoulder error with $K$ labels, for label-free pair
selection and calibration (solid) and for a full linear decoder (dashed).
\appair{} reaches $8.9^\circ$ with $K=2$.}
\label{fig:mechanism-body}
\end{figure*}

AP need not replace the predictor of a world model.
LeWM \citep{maes2026leworldmodel} plans with the cross-entropy method in the
embedding space of a JEPA, rolling out an action-conditioned transformer
predictor toward the goal embedding. We keep this predictor, the planner and
LeWM's recipe, and add the two AP terms to its loss on embedding pairs
$(y_t,y_{t+g})$ a fixed gap $g$ apart,
\begin{equation}
L=L_{\mathrm{pred}}+\beta\,L_{\mathrm{AP}}
+\lambda\bigl(L_{\mathrm{SIG}}+\eta\,L_{\mathrm{joint}}\bigr),
\label{eq:lewm}
\end{equation}
where $L_{\mathrm{pred}}$ and $\lambda L_{\mathrm{SIG}}$ are LeWM's own
prediction loss and SIGReg, $L_{\mathrm{AP}}$ is \eqref{eq:closed-form-r}, and
$L_{\mathrm{joint}}$ is the joint term of \eqref{eq:pairsig}.

\begin{table}[t]
\centering
\caption{\textbf{LeWM with and without the AP terms.} Goal-image planning
success with LeWM's official evaluation ($50$ episodes, mean over two
training seeds for Reacher and Two-Room and three for Cube) and native MCC.}
\label{tab:lewm}
\footnotesize
\setlength{\tabcolsep}{1pt}
\begin{tabular*}{\linewidth}{@{\extracolsep{\fill}}lcccccc@{}}
\toprule
& \multicolumn{3}{c}{Planning success (\%)} & \multicolumn{3}{c}{Native MCC} \\
\cmidrule(lr){2-4}\cmidrule(l){5-7}
& Reacher & Two-Room & Cube & Reacher & Two-Room & Cube \\
\midrule
LeWM & $82$ & $85$ & $72.7$ & $.443$ & $.399$ & $.352$ \\
+ AP terms & $86$ & $100$ & $78.0$ & $.772$ & $.795$ & $.448$ \\
\bottomrule
\end{tabular*}
\end{table}

On Reacher, Two-Room and Cube, the AP terms raise native MCC and planning
success (Table~\ref{tab:lewm}). Two-Room succeeds in every episode, and on Cube, a
pick-and-place task, success rises for every training seed
(Figure~\ref{fig:lewm-body}). On Reacher the difference is within noise.
Since the Euclidean planning cost is rotation invariant, rotating a frozen
representation cannot change planning, so these gains come from how training
with the AP terms reshapes it (details in
Appendix~\ref{app:lewm-planning}).

\begin{table*}[t]
\centering
\caption{\textbf{Predictor ablation} with distinct timescales.
Mean$\pm$SD. Small numbers give the anisotropic minus the dense predictor
under the same regularizer. Bold and underline as in Table~\ref{tab:main}, and $\star$ marks
the full method.}
\label{tab:ablation}
% Predictor ablation on the two benchmarks with distinct timescales.
% Reacher-hard: stage_l_densepair_20260917/ablation_report.json, stage_m_ablation_20260917 (scalar + SIGReg);
% identity/scalar + PairSIGReg rows: B200 rerun (ap-jepa/results/b200_rerun_20260925).
% OU-Spiral: results/paper/e1_ladder/c9_ou_five_arms_confirm; scalar and identity + PairSIGReg cells from
% the B200 re-implementation (b200_rerun_20260925/ou_spiral), which reproduces the five c9 arms within 0.3 points. Full R^2 = mean over physical factors.
% Small numbers: anisotropic minus dense predictor under the same regularizer.
\setlength{\tabcolsep}{4pt}
\renewcommand{\arraystretch}{1.0}
\footnotesize
\newcommand{\sd}[1]{{\scriptsize$\pm$#1}}
\newcommand{\dlt}[2]{{\scriptsize\color{#1}$#2$}}
\begin{tabular*}{\linewidth}{@{\extracolsep{\fill}}ll llll@{}}
\toprule
& & \multicolumn{2}{c}{Reacher-hard} & \multicolumn{2}{c}{OU-Spiral} \\
\cmidrule(lr){3-4}\cmidrule(l){5-6}
Regularizer & Predictor & \multicolumn{1}{c}{MCC} & \multicolumn{1}{c}{full $R^2$} & \multicolumn{1}{c}{MCC} & \multicolumn{1}{c}{full $R^2$} \\
\midrule
SIGReg & identity (LeJEPA) & .347\sd{.030} & .583\sd{.007} & .520\sd{.055} & .450\sd{.012} \\
 & shared scalar & .493\sd{.048} & .934\sd{.010} & .907\sd{.037} & .941\sd{.018} \\
 & dense & .562\sd{.054} & \textbf{.959}\sd{.001} & .913\sd{.037} & .949\sd{.014} \\
 & anisotropic & \underline{.888}\sd{.083}\,\dlt{APgain}{+.326} & .928\sd{.041}\,\dlt{APloss}{-.031} & \underline{.966}\sd{.008}\,\dlt{APgain}{+.053} & .941\sd{.017}\,\dlt{APloss}{-.008} \\
\midrule
PairSIGReg & identity & .312\sd{.034} & .542\sd{.003} & .764\sd{.100} & .821\sd{.031} \\
 & shared scalar & .503\sd{.043} & .924\sd{.005} & .881\sd{.056} & \underline{.962}\sd{.010} \\
 & dense & .555\sd{.030} & \underline{.958}\sd{.003} & .891\sd{.057} & \textbf{.967}\sd{.004} \\
 & anisotropic $\star$ & \textbf{.947}\sd{.019}\,\dlt{APgain}{+.392} & .957\sd{.003}\,\dlt{APloss}{-.001} & \textbf{.975}\sd{.004}\,\dlt{APgain}{+.084} & \underline{.962}\sd{.003}\,\dlt{APloss}{-.005} \\
\bottomrule
\end{tabular*}
\let\sd\undefined\let\dlt\undefined

\end{table*}

\begin{figure*}[t]
\centering
\includegraphics[width=\linewidth]{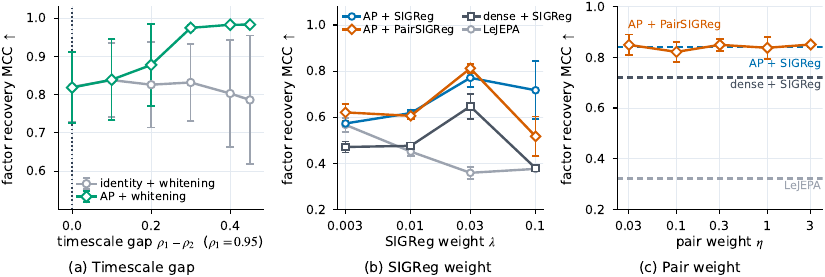}
\caption{\textbf{Ablation trends.} \textbf{(a)} Timescale gap under
whitening on vector OU data ($\rho_1=0.95$, $12$k steps), where the AP gain
grows with $\rho_1-\rho_2$. \textbf{(b)} SIGReg weight $\lambda$ at
$\rho=(0.97,0.50)$ and \textbf{(c)} pair weight $\eta$ at
$\rho=(0.95,0.60)$, both on synthetic OU pixels.}
\label{fig:ablation-body}
\end{figure*}

\subsection{Mechanism analysis}
\label{sec:exp-mechanism}

Figure~\ref{fig:mechanism-body}(a) tests the regularizer's role in
Theorem~\ref{thm:decomp}, keeping non-factor features out of the learned
subspace. With the predictor fixed to AP, the slow factor's correlation
$\rho_1$ grows until its square, a non-factor feature, becomes more predictable
than the fast factor. The three regularizers behave as the theory predicts in
each region. All recover the factors while the whitening condition holds.
Beyond it, whitening admits this harmonic and collapses to about $.40$ MCC,
while SIGReg and PairSIGReg stay above $.80$, and where only the PairSIGReg
guarantee holds, PairSIGReg is best. The theorems characterize optima, and
Appendix~\ref{app:additional-results} further examines where training lands
and how recovery degrades when the assumptions are relaxed.

Figure~\ref{fig:mechanism-body}(b) follows the predictor's role, fixing the
basis within the subspace, over training on OU-Spiral. All models start about
$30^\circ$ from the factor axes. The AP variants rotate onto them, ending
within $6^\circ$, whereas dense+SIGReg, which reaches the same full $R^2$
(Table~\ref{tab:main}) but pays nothing for a rotation, stalls near $20^\circ$,
and LeJEPA drifts toward the fully mixed basis.

\label{sec:exp-readout}
Figure~\ref{fig:mechanism-body}(c) turns to few-label calibration of the
Reacher-hard shoulder angle. AP places the angle on its own coordinate pair, which
is found without labels as the pair whose whitened radius varies least, since
an angle traces a circle. The $K$ labels then only calibrate its direction and
zero. In all ten AP runs, this label-free choice is the pair that all $4096$
labels would select. With $K=2$, \appair{} reads the shoulder to within
$8.9^\circ$. Other models spread the angle over many coordinates and need a
full decoder, which reaches $8^\circ$ for dense+SIGReg at $K=256$ but needs
more than $64$ labels to match two-label calibration, and LeJEPA stays above
$40^\circ$.

\subsection{Ablation study}
\label{sec:exp-ablation}

Table~\ref{tab:ablation} isolates the anisotropic predictor on the two
benchmarks with distinct timescales. Predictors with shared or cross-coordinate
coefficients already make the factors linearly readable (full $R^2$ of
$.92$--$.96$ on Reacher-hard, against $.583$ for LeJEPA), but they absorb any
rotation and leave MCC at $.49$--$.56$. Unequal coefficients are what recover
the coordinates. They raise MCC by $.326$ and $.392$ on Reacher-hard and
by $.053$ and $.084$ on OU-Spiral under SIGReg and PairSIGReg, while full $R^2$
moves by at most $.031$. Block-diagonal predictors fall in between ($.772$ and
$.825$ MCC with $4\times4$ and $2\times2$ blocks), so MCC follows the size of
the predictor's invariance group rather than its parameter count. PairSIGReg
cannot replace this step. With any other predictor it reaches only
$.31$--$.56$ MCC on Reacher-hard and $.76$--$.89$ on OU-Spiral. Conversely, it
lifts AP from $.888$ to $.947$ MCC on Reacher-hard (SD $.083\to.019$) but no
other predictor there by over $.01$, and on OU-Spiral it lifts the identity
predictor from $.520$ to $.764$, still below $.975$ for \appair{}. Over six
matched settings, the predictor gain under SIGReg appears in five. The
exception is MPI3D-real, with tied timescales, where PairSIGReg restores a
lost factor. Across Reacher-hard pair strides, the predictor gain stays
positive up to $\Delta t=56$ ($+.166$ to $+.367$) and turns negative only once
the shoulder decorrelates.

Figure~\ref{fig:ablation-body} tests the predictor's condition and the two
regularization weights on controlled OU data. Panel~(a) fixes the regularizer
(whitening) and $\rho_1=0.95$ and lowers $\rho_2$. Without a timescale gap the
two predictors tie at about $.82$ MCC. As the gap widens, AP climbs to $.98$
while the identity predictor stays near $.80$, as
\eqref{eq:rotation-penalty} predicts. These runs stop at $12$k steps, before
whitening drifts to the harmonic of Figure~\ref{fig:mechanism-body}(a).
Panels~(b) and~(c) sweep $\lambda$ at $\rho=(0.97,0.50)$, where whitening
fails, and the pair weight $\eta$ of \eqref{eq:pairsig} at $\rho=(0.95,0.60)$.
Every arm varies with $\lambda$, yet both AP variants stay above dense+SIGReg
and LeJEPA at every $\lambda$. Over a $100$-fold $\eta$ range, \appair{} stays
within $.82$--$.85$ MCC, on par with \apsig{} and above dense+SIGReg ($.72$)
and LeJEPA ($.32$).

\endgroup

% All body floats are already placed; skip placeins' section barrier here,
% which would otherwise force a page break before the conclusion.
\begingroup\let\FloatBarrier\relax
\section{Conclusion}
\label{sec:conclusion}
\endgroup

JEPA objectives fix which information a representation keeps but, being
rotation invariant, not how it is laid out across coordinates. An anisotropic
predictor resolves this rotational ambiguity. Its loss splits exactly into a
dense-predictor term, which selects the subspace, and a cross-talk term, which
selects the basis, while PairSIGReg keeps more predictable non-factor
features out of the subspace. \method{}
recovers factors in individual coordinates without losing linear readout,
realigns released JEPAs in closed form, and improves goal-image planning in a
JEPA world model. Our guarantees are population-level and need distinct timescales. Recovery
degrades gradually when other assumptions are relaxed, and action-conditioned,
non-reversible dynamics remain future work.

% --------------------------------------------------------------------------
% Bibliography
% --------------------------------------------------------------------------
\APFloatBarrier
\bibliography{main}
\bibliographystyle{icml2026}

% --------------------------------------------------------------------------
% Appendix (one column, as the ICML template allows)
% --------------------------------------------------------------------------
\clearpage
\let\FloatBarrier\APFloatBarrier
\appendix
\onecolumn
\let\addcontentsline\APaddcontentsline
% Appendix floats sit on text pages; half-empty float-only pages are avoided.
\renewcommand{\floatpagefraction}{0.85}
\renewcommand{\topfraction}{0.9}
\renewcommand{\bottomfraction}{0.8}
\renewcommand{\textfraction}{0.08}
\setcounter{topnumber}{3}
\setcounter{bottomnumber}{2}
\setcounter{totalnumber}{5}
\setlength{\floatsep}{10pt plus 2pt minus 2pt}
\setlength{\textfloatsep}{14pt plus 2pt minus 4pt}
\setlength{\intextsep}{10pt plus 2pt minus 2pt}
\renewcommand{\theHfigure}{appendix.\arabic{figure}}
\renewcommand{\theHtable}{appendix.\arabic{table}}
\addtocontents{toc}{\protect\setcounter{tocdepth}{2}}
\renewcommand{\contentsname}{Appendix Contents}
\tableofcontents

\section{Extended Related Work}
\label{app:related-work}

This section expands Section~\ref{sec:related}, using the distinction of
Theorem~\ref{thm:decomp} between the \emph{subspace} a representation spans and
the \emph{basis} in which it is expressed.

\paragraph{JEPA world models fix the subspace, not the basis.}
JEPA world models plan in embedding space. V-JEPA~2 post-trains an
action-conditioned predictor on a pretrained video encoder
\citep{assran2025vjepa2}, DINO-WM learns dynamics on frozen DINOv2 features
\citep{zhou2025dino}, \citet{sobal2025learning} plan from reward-free offline
data, and LeWorldModel trains end to end from pixels with SIGReg
\citep{maes2026leworldmodel}, an alternative to reconstruction-based agents
such as DreamerV3 \citep{hafner2025mastering}. Their anti-collapse mechanisms
\citep{grill2020byol,zbontar2021barlow,bardes2022vicreg,ermolov2021whitening,balestriero2025lejepa}
and their usual evaluations by planning success and linear probes are
invariant to rotations of the representation. Analyses of JEPAs therefore
concern which features are kept. Deep linear JEPAs prioritize features with
large regression coefficients \citep{littwin2024jepa}, JEPA world models
favour slow features \citep{sobal2022joint}, and MotionJEPA and temporally
centered SIGReg counteract this bias
\citep{karmann2026motionjepa,liu2026temporally}. These works shape the
subspace, and \method{} is complementary to them, since it fixes the basis
within it. In non-contrastive learning, the predictor's eigenbasis aligns with
that of the representation correlation \citep{tian2021understanding}, and its
off-diagonal entries transfer features between neurons
\citep{wen2022mechanism}. Theorem~\ref{thm:decomp} shows that these entries
are exactly what absorbs the cross-talk term.

\paragraph{Identifiability.}
\citet{klindt2026lejepa} prove that LeJEPA recovers the latent state of a
world with stationary additive-noise dynamics up to an orthogonal map, and
\citet{zhang2026identifiability} extend this to action-conditioned world
models. We adopt their Gaussian setting and close the orthogonal gap, with
recovery up to signed permutation (Proposition~\ref{prop:learned},
Theorem~\ref{thm:pair}) and an approximate version
(Proposition~\ref{prop:approx}) that parallels robustness results for
nonlinear representation learning \citep{buchholz2025robustness}. LeJEPA-FGP
\citep{wei2026lejepafgp} pursues the same guarantee by replacing SIGReg's
target with a factorized Gaussian-process law, so the kernels, and with them
the timescales of the factors and their assignment to channels, must be
specified before training. In \method{} the basis comes from the predictor,
whose coefficients are fitted from data, and the same step applies to JEPAs
already trained with dense predictors. HamJEPA prescribes a symplectic
leapfrog map and does not address factor recovery \citep{alvarez2026hamjepa},
and SD-JEPA reserves a subspace for task progression while its content
subspace keeps SIGReg's rotation invariance \citep{thil2026subspace}. Beyond
JEPAs, nonlinear ICA identifies factors up to permutation but requires
non-Gaussian or nonstationary sources
\citep{hyvarinen2017temporallydependent,yao2022temporally}, which excludes the
stationary Gaussian factors studied here. Contrastive objectives recover
factors up to an orthogonal or linear map
\citep{zimmermann2021contrastive,roeder2021linear}, or a block of content
variables \citep{vonkugelgen2021self}, and supervised cross-entropy training
yields linear identifiability \citep{reizinger2025cross}. AnInfoNCE breaks the
rotation when augmentations perturb factors by different amounts
\citep{rusak2025infonce}, whereas \method{} relies on the timescales of
temporal pairs and uses a non-contrastive predictive loss.

\paragraph{Slow features, spectral methods and temporal models.}
Nonlinear slow feature analysis fails when a harmonic of a slow source
outranks a fast source
\citep{wiskott2002sfa,wiskott2003theoretical,sprekeler2011relation}, and
Section~\ref{sub:dangerous} shows that the same competitor threatens any
predictive objective with a flexible encoder. AMUSE, SOBI and tICA separate
sources with distinct autocorrelations by diagonalizing lagged covariances of
fixed observations or features
\citep{tong1991indeterminacy,molgedey1994separation,belouchrani1997sobi,
perezhernandez2013identification}, and our closed-form map for frozen JEPAs
coincides with the AMUSE rotation (Appendix~\ref{app:posthoc-theory}). Our
framework contains this step, but beyond it a learned encoder must first
retain the factors (Theorem~\ref{thm:pair}). Training with the AP terms also
changes the representation itself, and it improves planning in LeWM
(Section~\ref{sec:exp-planning}), whose Euclidean cost a rotation of frozen
features leaves unchanged. VAMPnets learn slow coordinates with neural
networks \citep{mardt2018vampnets}, and neural eigenfunction methods break the
rotational symmetry with a mechanism designed for a known operator
\citep{pfau2020spectral,gemp2021eigengame,wang2021towards,gomez2024proper}. In
\method{} the asymmetry is learned, and the same loss must also select the
span of a nonlinear encoder, which is the question the regularizer hierarchy
of Section~\ref{sub:dangerous} answers. Among temporal models, Koopman
autoencoders with block-diagonal dynamics \citep{lusch2018deep} do not exclude
harmonics of slow modes under a flexible encoder, time-contrastive learning
relies on nonstationarity \citep{hyvarinen2016timecontrastive}, and SlowVAE on
sparse transitions \citep{klindt2021temporalsparse}. Meta-learning of physical
systems identifies representations up to $\mathrm{GL}(n)$
\citep{blanke2024interpretable,nzoyem2025neural}, which is complementary to
coordinate identifiability. LIFS predicts with recursive contractive affine
maps \citep{belloulata2026lifs,belloulata2026contractive}, a family that is
unchanged by rotations and so retains the rotational ambiguity.

\section{Theoretical Results and Proofs}
\label{app:theory}
% Proof order and mathematical environments are preserved.
\subsection{Setting, Notation, and the Population Problems}
\label{app:theory-setting}

Throughout this appendix $Z\sim\gamma_n:=\Ncal(0,I_n)$ and
$Z'=\Lambda Z+(I_n-\Lambda^2)^{1/2}\eta$, where $\Lambda=\mathrm{diag}(\rho)$
with $\rho_i\in(0,1)$ and $\eta\sim\gamma_n$ is independent of $Z$, as in
\eqref{eq:ou}. The pair $(Z,Z')$ is stationary and exchangeable,
$(Z,Z')\overset{d}{=}(Z',Z)$. We write $\rho_{\max}$ and $\rho_{\min}$ for the
largest and smallest correlation and, when the correlations are pairwise
distinct, label them so that $\rho_1>\cdots>\rho_n$.

Most of the analysis rests on the spectral structure of the transition operator
$(T\varphi)(z):=\E[\varphi(Z')\mid Z=z]$ on $L^2(\gamma_n)$. Let $\He_k$,
$k\in\mathbb N_0^n$, be the normalized probabilists' Hermite polynomials, an
orthonormal basis of $L^2(\gamma_n)$, and let $|k|=\sum_ik_i$. Mehler's formula
states that
\begin{equation}
T\He_k=\lambda_k\He_k,\qquad \lambda_k=\prod_{i=1}^n\rho_i^{k_i}\le\rho_{\max}^{|k|}.
\label{eq:mehler}
\end{equation}
Hence $\langle\varphi,T\psi\rangle=\E[\varphi(Z)\psi(Z')]$, and $T$ is
self-adjoint, positive and Hilbert--Schmidt, since
$\sum_k\lambda_k^2=\prod_i(1-\rho_i^2)^{-1}<\infty$. On the mean-zero subspace
$L^2_0(\gamma_n)$ its eigenvalues are the $\lambda_k$ with $k\ne0$. Every
eigenspace with eigenvalue $\kappa>0$ is finite-dimensional and spanned by
Hermite polynomials, because $\lambda_k=\kappa$ forces
$|k|\le\log\kappa/\log\rho_{\max}$. We list these eigenvalues with multiplicity
as $\kappa_1\ge\kappa_2\ge\cdots$. The factors $z_i=\He_{e_i}$ are the
degree-one eigenfunctions, with eigenvalues $\rho_i$, whereas every mode of
degree $|k|\ge2$ has eigenvalue at most $\rho_{\max}^2$, with equality for
$\He_{2e_{i^\ast}}$ when $\rho_{i^\ast}=\rho_{\max}$.

An \emph{induced map} is a map $h=f\circ g:\R^n\to\R^n$ with components in
$L^2(\gamma_n)$, and its lag-one scores are
$R_j(h):=\langle h_j,Th_j\rangle=\E[h_j(Z)h_j(Z')]$. The three constraint
classes of the paper are nested,
\[
\begin{aligned}
\mathcal C_2&=\{h:\E h(Z)=0,\ \Cov(h(Z))=I_n\}
\ \supseteq\
\Hcal=\{h:h_\#\gamma_n=\gamma_n\}\\
&\supseteq\
\Hcal_{\mathrm{pair}}=\{h\in\Hcal:(h(Z),h(Z'))\text{ jointly Gaussian}\},
\end{aligned}
\]
and for $h\in\mathcal C_2$ the components form an orthonormal family in
$L^2_0(\gamma_n)$. We call $h$ \emph{information preserving} if
$\sigma(h(Z))=\sigma(Z)$ up to $\gamma_n$-null sets, that is, $Z=\psi(h(Z))$
a.s.\ for some measurable $\psi$. Since $g$ is injective, this holds whenever
$f$ is injective on the image of $g$ with a measurable inverse.

For $h\in\mathcal C_2$ the coordinates of $h(Z)$ and of $h(Z')$ have unit
variance, so the least-squares coefficient of coordinate $j$ is
$r_j(h)=R_j(h)$, and the optimized predictive term of \eqref{eq:closed-form-r}
becomes
\begin{equation}
L_{\mathrm{AP}}(h):=\min_{P\ \mathrm{diagonal}}\E\|h(Z')-Ph(Z)\|^2
=\sum_{j=1}^n\bigl(1-R_j(h)^2\bigr),
\label{eq:Lpred}
\end{equation}
Our results concern the
hard-constrained problem
\[
(\mathrm P_{\mathcal C})\qquad \min_{h\in\mathcal C}L_{\mathrm{AP}}(h),
\qquad \mathcal C\in\{\mathcal C_2,\Hcal,\Hcal_{\mathrm{pair}}\},
\]
in which the regularizer is replaced by its exact zero set. A signed
permutation $h(z)=D\Pi z$ lies in $\Hcal_{\mathrm{pair}}$, is information
preserving and has $R_j=\rho_{\pi(j)}$, and we say that $(\mathrm P_{\mathcal C})$
\emph{recovers the factors} if its global minimizers are exactly the signed
permutations. All statements in this appendix are about population objectives.

For the local analysis it is convenient to also consider, for fixed weights
$w_1,\ldots,w_n>0$, the linear functional $J_w(h):=\sum_jw_jR_j(h)$. On
$\mathcal C_2$, maximizing $J_w$ is the same as minimizing the weighted slowness
$L_w(h):=\sum_jw_j\E[(h_j(Z')-h_j(Z))^2]=2\sum_jw_j(1-R_j(h))$. The deployed
objective \eqref{eq:Lpred} is not of this form, but at the axis map its second
variation equals $-2$ times that of $J_\rho$ (Corollary~\ref{cor:deployed}), so
results for $J_w$ transfer to it.

\subsection{The Subspace--Basis Decomposition (Theorem~\ref{thm:decomp})}
\label{app:decomp}

For $h\in\mathcal C_2$ let $K(h):=\E[h(Z)h(Z')^\top]$, so that
$K_{jl}=\langle h_j,Th_l\rangle$. Exchangeability of $(Z,Z')$ makes $K$
symmetric, and since the $h_j$ are orthonormal, $K$ is the matrix of the
compression $P_VTP_V$ of $T$ to $V=\mathrm{span}\{h_1,\ldots,h_n\}$ in the basis
$(h_j)$.

\begin{proof}[Proof of Theorem~\ref{thm:decomp}]
Since $R_j=K_{jj}$, \eqref{eq:Lpred} gives
$L_{\mathrm{AP}}=n-\sum_jK_{jj}^2=n-\|K\|_F^2+\sum_{j\ne l}K_{jl}^2$. For a
dense predictor $W$, both time points are whitened, so
$\E\|h(Z')-Wh(Z)\|^2=n-2\Tr(WK)+\Tr(WW^\top)$. This is minimized by
$W=K^\top$ ($=K$ by symmetry), with minimum $n-\|K\|_F^2$. Replacing $h$ by $Qh$ with $Q\in\Ogroup(n)$ replaces $K$
by $QKQ^\top$ and leaves $\|K\|_F$ unchanged. Indeed, $\|K\|_F^2=\Tr((P_VTP_V)^2)$
depends only on $V$.

Now let $\mathcal C$ be closed under rotations and put
$m:=\inf_{\mathcal C}(n-\|K\|_F^2)$. For every $h\in\mathcal C$ we have
$L_{\mathrm{AP}}(h)\ge n-\|K(h)\|_F^2\ge m$, and choosing $Q$ that
diagonalizes $K(h)$ gives $Qh\in\mathcal C$ with
$L_{\mathrm{AP}}(Qh)=n-\|K(h)\|_F^2$. Hence $\inf_{\mathcal C}L_{\mathrm{AP}}=m$.
A map satisfying (a) and (b) attains $m$. Conversely, if
$L_{\mathrm{AP}}(h)=m$, the chain $m\le n-\|K\|_F^2\le L_{\mathrm{AP}}(h)=m$
forces both equalities, which are (a) and a vanishing cross-talk term, that is,
(b). Finally, if $K(h)$ and $K(Qh)=QK(h)Q^\top$ are both diagonal and $K(h)$ has
distinct eigenvalues, then the rows of $Q$ are eigenvectors of the diagonal
matrix $K(h)$, hence signed unit vectors, and $Q=D\Pi$.
\end{proof}

Condition (a) compares spans, and the comparison reduces to the spectrum of
$T$. We use two classical facts about compact self-adjoint operators.

\begin{lemma}[Ky Fan bounds]
\label{lem:kyfan}
For every orthonormal family $\varphi_1,\ldots,\varphi_l$ in $L^2_0(\gamma_n)$,
\[
\sum_{j=1}^l\langle\varphi_j,T\varphi_j\rangle\le\sum_{i=1}^l\kappa_i,
\qquad
\sum_{j=1}^l\langle\varphi_j,T\varphi_j\rangle^2\le\sum_{i=1}^l\kappa_i^2 .
\]
If $\kappa_l>\kappa_{l+1}$, equality in the first bound holds if and only if
$\mathrm{span}\{\varphi_j\}$ is the eigenspace of $\kappa_1,\ldots,\kappa_l$,
and equality in the second holds if and only if, in addition, every
$\varphi_j$ is an eigenfunction of $T$.
\end{lemma}

\begin{proof}
With $V=\mathrm{span}\{\varphi_j\}$, the first sum is $\Tr(P_VTP_V)$, and the
first bound together with its equality case under the gap is Ky Fan's maximum
principle. For the second, Cauchy--Schwarz gives
$\langle\varphi,T\varphi\rangle^2\le\|T\varphi\|^2=\langle\varphi,T^2\varphi\rangle$
for a unit vector $\varphi$, with equality if and only if $T\varphi\parallel\varphi$.
Since all $\kappa_i$ are positive, $T^2$ has eigenvalues $\kappa_i^2$ in the same
order and the same eigenspaces, and Ky Fan's principle for $T^2$ gives the
bound and its equality case.
\end{proof}

\begin{lemma}[Interlacing]
\label{lem:interlace}
Let $V\subset L^2_0(\gamma_n)$ have dimension $n$ and let
$\mu_1\ge\cdots\ge\mu_n$ be the eigenvalues of $P_VTP_V$ on $V$. Then
$0\le\mu_i\le\kappa_i$ for every $i$, so the dense-predictor term satisfies
$n-\sum_i\mu_i^2\ge n-\sum_{i\le n}\kappa_i^2$. If $\kappa_n>\kappa_{n+1}$,
equality holds if and only if $V$ is the eigenspace of
$\kappa_1,\ldots,\kappa_n$.
\end{lemma}

\begin{proof}
Positivity of $T$ gives $P_VTP_V\succeq0$, and the Courant--Fischer
characterization
$\mu_i=\max_{U\subseteq V,\dim U=i}\min_{u\in U,\|u\|=1}\langle u,Tu\rangle$
gives $\mu_i\le\kappa_i$. Equality in the sum of squares therefore forces
$\mu_i=\kappa_i$ for every $i$, so $\Tr(P_VTP_V)=\sum_{i\le n}\kappa_i$, and
Lemma~\ref{lem:kyfan} identifies $V$ under the gap. Conversely, the top
eigenspace has $\mu_i=\kappa_i$.
\end{proof}

Theorem~\ref{thm:decomp} thus reduces factor recovery to two questions, namely whether
the factor span is the unique optimal span over $\mathcal C$, and whether its
lag spectrum is simple. The second holds whenever the $\rho_i$ are distinct. The
first depends on the constraint class. Over $\mathcal C_2$ it is decided by
Lemma~\ref{lem:interlace} (Appendix~\ref{app:whitening}). Over $\Hcal$ we give
a global sufficient condition and a complete second-order analysis
(Appendix~\ref{app:global}). For information-preserving maps in
$\Hcal_{\mathrm{pair}}$ it follows from a rigidity property of the joint
Gaussian law (Appendix~\ref{app:pair-proof}).

\subsection{Linear Axis Recovery (Proposition~\ref{prop:learned})}
\label{app:proofs}

We first record what the constraints mean for linear maps.

\begin{lemma}[Linear maps]
\label{lem:linear}
A linear map $h(z)=Az$ lies in $\mathcal C_2$ if and only if $A\in\Ogroup(n)$.
In that case $h\in\Hcal_{\mathrm{pair}}$, $h$ is information preserving,
$\E[h(Z)h(Z')^\top]=A\Lambda A^\top$, and $R_j(h)=\sum_i\rho_iA_{ji}^2$.
\end{lemma}

\begin{proof}
$\Cov(AZ)=AA^\top$, which equals $I_n$ if and only if $A$ is orthogonal. Then
$(AZ,AZ')$ is a linear image of the Gaussian vector $(Z,Z')$, $A$ is invertible,
and $\E[AZ(AZ')^\top]=A\,\E[ZZ'^\top]A^\top=A\Lambda A^\top$, whose diagonal
gives $R_j$.
\end{proof}

\begin{proof}[Proof of Proposition~\ref{prop:learned}]
The class $\{h_Q:Q\in\Ogroup(n)\}$ is closed under rotations, every
regularizer of \S\ref{sub:predictor} vanishes on it, and all its members
span the factors (Lemma~\ref{lem:linear}). Requirement (a) of
Theorem~\ref{thm:decomp} therefore holds for every $Q$, and the minimizers are
exactly the $Q$ for which $K(h_Q)=Q\Lambda Q^\top$ is diagonal. When the $\rho_i$
are pairwise distinct, the eigenvectors of $\Lambda$ are $\pm e_i$, so $Q=D\Pi$
and $R_j=K_{jj}=\rho_{\pi(j)}$, which is also the optimal coefficient $p_j^\star$.
When correlations are tied, $Q\Lambda Q^\top$ is diagonal exactly when $Q$
permutes the eigenspaces of $\Lambda$ and acts orthogonally within each tied
one.

The same conclusion can be reached without the decomposition. The matrix
$S_{ji}=Q_{ji}^2$ is doubly stochastic, so Jensen's inequality gives
$\sum_jR_j^2=\sum_j(\sum_iS_{ji}\rho_i)^2\le\sum_{j,i}S_{ji}\rho_i^2
=\sum_i\rho_i^2$, with equality if and only if every row of $S$ is supported on
a block of equal correlations.
\end{proof}

In two dimensions the off-diagonal entry of $Q\Lambda Q^\top$ for a rotation by
$\theta$ is $\tfrac12(\rho_1-\rho_2)\sin2\theta$, and summing its square over
the two off-diagonal positions gives \eqref{eq:rotation-penalty}.

The deployed loss treats all coordinates symmetrically and recovers the factors
only up to permutation. A fixed weighted objective also fixes the order.

\begin{theorem}[Axis selection for a fixed weighted objective]
\label{thm:axis}
Let $\rho_1>\cdots>\rho_n$ and $w_1>\cdots>w_n>0$. Over $h(z)=Qz$,
$Q\in\Ogroup(n)$, the minimizers of $L_w$ are exactly $Q=D$, that is, the map
that sends the $j$-th slowest factor to coordinate $j$, up to signs. In two
dimensions, with $Q(\theta)$ the rotation by $\theta$,
$L_w(\theta)=2\bigl(w_1(1-\rho_1)+w_2(1-\rho_2)+G\sin^2\theta\bigr)$ with
$G=(\rho_1-\rho_2)(w_1-w_2)$.
\end{theorem}

\begin{proof}
With $S_{ji}=Q_{ji}^2$ as above,
$\tfrac12L_w=\sum_jw_j(1-R_j)=\sum_{j,i}w_j(1-\rho_i)S_{ji}$ is a linear function
of $S$. Over the Birkhoff polytope, which contains every such $S$, its minimum
is attained on the face spanned by the minimizing permutation matrices. Since
both $(w_j)$ and $(1-\rho_i)$ are strictly monotone, the strict rearrangement
inequality shows that the only minimizing permutation pairs the largest weight
with the smallest $1-\rho_i$, and so on, which is the identity. The minimizing
face is therefore the single vertex $S=I$, which forces $Q=D$. In two
dimensions,
$\tfrac12L_w=w_1[\cos^2\theta(1-\rho_1)+\sin^2\theta(1-\rho_2)]
+w_2[\sin^2\theta(1-\rho_1)+\cos^2\theta(1-\rho_2)]$, which rearranges to the
stated expression.
\end{proof}

\subsection{Whitening and Nonlinear Modes (Proposition~\ref{prop:nonlinear-axis})}
\label{app:whitening}

Over $\mathcal C_2$ the encoder may use any whitened nonlinear feature, and the
score of such a feature is an average of Hermite eigenvalues.

\begin{lemma}[Scores of nonlinear features]
\label{lem:puremode}
Let $\varphi\in L^2_0(\gamma_n)$ have unit variance and Hermite expansion
$\varphi=\sum_{k\ne0}c_k\He_k$. Then $\sum_kc_k^2=1$ and
$\langle\varphi,T\varphi\rangle=\sum_kc_k^2\lambda_k$ is a convex combination of
Hermite eigenvalues. Among modes of degree one the eigenvalues are the $\rho_i$,
and among modes of degree at least two the largest eigenvalue is
$\rho_{\max}^2$.
\end{lemma}

\begin{proof}
This follows from orthonormality and \eqref{eq:mehler}. For $|k|\ge2$,
$\lambda_k\le\rho_{\max}^{|k|}\le\rho_{\max}^2$, with equality at
$k=2e_{i^\ast}$.
\end{proof}

\begin{proof}[Proof of Proposition~\ref{prop:nonlinear-axis}]
Let $h\in\mathcal C_2$, so that $h_1,\ldots,h_n$ are orthonormal in
$L^2_0(\gamma_n)$. Suppose first that $\rho_1^2<\rho_n$. By
Lemma~\ref{lem:puremode} every mode of degree at least two has eigenvalue at
most $\rho_1^2<\rho_n$, so $\kappa_i=\rho_i$ for $i\le n$, the top-$n$
eigenspace is $\mathrm{span}\{z_1,\ldots,z_n\}$, and
$\kappa_n=\rho_n>\kappa_{n+1}=\rho_1^2$. Lemma~\ref{lem:interlace} then shows
that the dense-predictor term is minimized over $\mathcal C_2$ exactly by the
families that span the factors, namely the orthogonal maps $z\mapsto Qz$, which
is requirement (a). Theorem~\ref{thm:decomp} and
Proposition~\ref{prop:learned} leave exactly the signed permutations.

Conversely, suppose that $\rho_1^2\ge\rho_n$. The family
$(z_1,\ldots,z_{n-1},\He_2(z_1))$ lies in $\mathcal C_2$ and has
$\sum_jR_j^2=\sum_{i<n}\rho_i^2+\rho_1^4\ge\sum_i\rho_i^2$, so its loss is at
most that of any signed permutation. If $\rho_1^2>\rho_n$ the inequality is
strict and signed permutations are not minimizers. If $\rho_1^2=\rho_n$ this
nonlinear map attains the same value, so signed permutations cannot be the
unique minimizers.
\end{proof}

The competing family is not available to SIGReg, because its last coordinate is
not Gaussian.

\begin{lemma}[The bare harmonic is whitened but not Gaussian]
\label{lem:bare-harmonic}
$\He_2(z_1)=(z_1^2-1)/\sqrt2$ has mean zero, unit variance, score $\rho_1^2$ and
excess kurtosis $12$. Hence the competing family above lies in
$\mathcal C_2\setminus\Hcal$.
\end{lemma}

\begin{proof}
$\E[(z^2-1)^4]=105-4\cdot15+6\cdot3-4\cdot1+1=60$ and $\Var(z^2-1)=2$, so the
kurtosis is $60/4=15$, that is, excess kurtosis $12$.
\end{proof}

\subsection{Marginal Gaussian Matching: Global Regime and Local Stability}
\label{app:global}

This subsection studies $(\mathrm P_{\Hcal})$ and the weighted problems
$\max_{\Hcal}J_w$. Inside the whitening regime the global statements follow
from the inclusion $\Hcal\subseteq\mathcal C_2$. Beyond it we characterize, in
every dimension, when the axis map is a second-order local optimum.

\begin{corollary}[Global recovery in the whitening regime]
\label{cor:sigreg-global}
If the $\rho_i$ are pairwise distinct and $\rho_1^2<\rho_n$, then
$(\mathrm P_{\Hcal})$ recovers the factors. For weights
$w_1>\cdots>w_n>0$ the maximizers of $J_w$ over $\mathcal C_2$, and hence over
$\Hcal$, are exactly the maps $z\mapsto Dz$.
\end{corollary}

\begin{proof}
$\Hcal\subseteq\mathcal C_2$ contains every signed permutation, so the first
claim is Proposition~\ref{prop:nonlinear-axis}. For the second, the first bound
of Lemma~\ref{lem:kyfan} gives $S_l:=\sum_{j\le l}R_j\le\sum_{i\le l}\rho_i=:P_l$
for every $l$, because $\kappa_i=\rho_i$ for $i\le n$. Abel summation with
$u_l=w_l-w_{l+1}>0$ ($w_{n+1}:=0$) gives
$J_w(h)=\sum_lu_lS_l\le\sum_lu_lP_l=\sum_jw_j\rho_j$. Equality forces
$S_l=P_l$ for all $l$. At $l=n$ and under the gap $\rho_n>\rho_1^2$ this places
$h$ in the degree-one span, where Theorem~\ref{thm:axis} applies.
\end{proof}

The Abel-summation argument also shows what global optimality over $\Hcal$
would require in general. For a fixed $h$, $J_w(h)\le\sum_jw_j\rho_j$ holds for every
strictly decreasing $w$ if and only if $S_l\le P_l$ for every $l$. The case
$l=n$ is the transport inequality $\E\|h(Z')-h(Z)\|^2\ge\E\|Z'-Z\|^2$. Over
$\mathcal C_2$ the family $(z_1,\He_2(z_1))$ violates it at $l=2$ as soon as
$\rho_1^2>\rho_2$. Over $\Hcal$ the results below show that it fails whenever
the axis map is second-order unstable.

\subsubsection{Curves in \texorpdfstring{$\Hcal$}{H} and the second variation}

For a vector field $b$ write
$\delta b:=\sum_i(z_ib_i-\partial_ib_i)$, so that
$\E[b\cdot\nabla\varphi]=\E[\varphi\,\delta b]$ for smooth compactly supported
$\varphi$. In the Hermite basis $\delta=\sum_ia_i^\dagger$ with
$a_i^\dagger\He_k=\sqrt{k_i+1}\,\He_{k+e_i}$, because
$(z_i-\partial_i)\He_k=\sqrt{k_i+1}\,\He_{k+e_i}$.

\begin{lemma}[Flows of divergence-free fields]
\label{lem:regularity}
Let $b$ be a $C^1$ field with $\delta b=0$ whose flow $\Psi_s$ is
defined for all $s$ outside a $\gamma_n$-null invariant set. Then every $\Psi_s$
preserves $\gamma_n$, so $h_s:=\Psi_s\in\Hcal$, and $U_s\varphi:=\varphi\circ\Psi_s$
is a strongly continuous unitary group on $L^2(\gamma_n)$. If $b_j$ and
$b\cdot\nabla b_j$ lie in $L^2(\gamma_n)$ for all $j$, then
$s\mapsto h_s=(U_sz_j)_j$ is $C^2$ into $L^2(\gamma_n)^n$ with
$\dot h_0=b$.
\end{lemma}

\begin{proof}
$\delta b=0$ is equivalent to $\mathrm{div}(\gamma_nb)=0$, so Liouville's
theorem gives $(\Psi_s)_\#\gamma_n=\gamma_n$. Measure preservation gives
$\|U_s\varphi\|=\|\varphi\|$ and $U_sU_t=U_{s+t}$, and strong continuity follows
from continuity of the flow and density of continuous bounded functions. For
$\varphi=z_j$, $U_{s+\epsilon}z_j-U_sz_j=\int_s^{s+\epsilon}U_r b_j\,dr$ as an
$L^2$-valued Bochner integral whose integrand is continuous in $r$, so the curve
is $C^1$ with derivative $U_sb_j$. Applying the same identity to $b_j$, whose
derivative along the flow is $b\cdot\nabla b_j\in L^2$, gives $C^2$.
\end{proof}

\begin{proposition}[First and second variation]
\label{prop:second-variation}
Let $s\mapsto h_s$ be a curve in $\Hcal$ that is $C^1$ into
$L^2(\gamma_n)^n$ with $h_0=\mathrm{id}$, and let $v:=\dot h_0$. Then
(i) $\langle z_j,v_j\rangle=0$ for every $j$;
(ii) $\E[\nabla\varphi\cdot v]=0$ for every $\varphi$ in the Gaussian Sobolev
space $W^{1,2}(\gamma_n)$, in particular for every polynomial;
(iii) $\frac{d}{ds}J_w(h_s)|_{0}=0$; and (iv) if the curve is $C^2$,
\[
\tfrac12\,\tfrac{d^2}{ds^2}J_w(h_s)\big|_{0}=Q_w(v)
:=\sum_{j=1}^nw_j\bigl(\langle v_j,Tv_j\rangle-\rho_j\|v_j\|^2\bigr).
\]
\end{proposition}

\begin{proof}
(i) $\|h_{s,j}\|^2=1$ for all $s$, and we differentiate at $0$. (ii) For
$\varphi\in C_c^\infty$, $\E[\varphi(h_s)]=\E[\varphi]$ for all $s$, and a
second-order Taylor bound with bounded Hessian gives
$\E[\varphi(h_s)]-\E[\varphi]=\E[\nabla\varphi\cdot(h_s-h_0)]+O(\|h_s-h_0\|^2)$.
Dividing by $s$ yields $\E[\nabla\varphi\cdot v]=0$. The functional
$\varphi\mapsto\E[\nabla\varphi\cdot v]$ is continuous on $W^{1,2}(\gamma_n)$,
in which $C_c^\infty$ is dense, and polynomials belong to $W^{1,2}(\gamma_n)$.
(iii) $\frac{d}{ds}\langle h_{s,j},Th_{s,j}\rangle|_0=2\langle v_j,Tz_j\rangle
=2\rho_j\langle v_j,z_j\rangle=0$ by (i). (iv) Since $T$ is bounded and
self-adjoint,
$\tfrac12\frac{d^2}{ds^2}\langle h_{s,j},Th_{s,j}\rangle|_0
=\langle v_j,Tv_j\rangle+\rho_j\langle a_j,z_j\rangle$ with $a:=\ddot h_0$, and
differentiating $\|h_{s,j}\|^2=1$ twice gives
$\langle z_j,a_j\rangle=-\|v_j\|^2$.
\end{proof}

We call $v\in L^2(\gamma_n)^n$ \emph{admissible} if it satisfies (i) and (ii),
so the velocity of every $C^1$ curve in $\Hcal$ through the axis map is
admissible. The second variation $Q_w$ decouples over Hermite degrees, which
reduces its sign to a family of finite-dimensional problems.

\subsubsection{Block decomposition and the second-order criterion}

Write $\beta^{(j)}_k:=\langle v_j,\He_k\rangle$. The map
$(j,k)\mapsto(t,i)=(k+e_j,j)$ is a bijection from index pairs onto
$\{(t,i):t\in\mathbb N_0^n,\ i\in I_t\}$ with $I_t:=\mathrm{supp}(t)$. For each
$t$ collect $c^t_i:=\beta^{(i)}_{t-e_i}$, $i\in I_t$, and set
\[
s_i(t):=w_i\Bigl(\frac{\lambda_t}{\rho_i}-\rho_i\Bigr),\qquad
V_t:=\Bigl\{c\in\R^{I_t}:\sum_{i\in I_t}\sqrt{t_i}\,c_i=0\Bigr\},\qquad
Q_{w,t}(c):=\sum_{i\in I_t}s_i(t)\,c_i^2 .
\]

\begin{lemma}[Block decomposition]
\label{lem:blocks}
$v$ satisfies (ii) of Proposition~\ref{prop:second-variation} if and only if
$c^t\in V_t$ for every $t$, and then $Q_w(v)=\sum_tQ_{w,t}(c^t)$, the series
converging absolutely. If $|I_t|=1$, then $V_t=\{0\}$. In particular, (ii)
already implies (i), and every nonzero admissible $v$ has $c^t\ne0$ for some
$t$ with $|I_t|\ge2$.
\end{lemma}

\begin{proof}
Testing (ii) with $\varphi=\He_t$ and using $\partial_i\He_t=\sqrt{t_i}\He_{t-e_i}$
gives $\sum_{i\in I_t}\sqrt{t_i}\,\beta^{(i)}_{t-e_i}=0$. Conversely, these
identities give (ii) for all polynomials and hence, by density, for all of
$W^{1,2}(\gamma_n)$. Since $\lambda_{t-e_i}=\lambda_t/\rho_i$, the $j$-th term
of $Q_w$ equals
$w_j\sum_k(\beta^{(j)}_k)^2(\lambda_k-\rho_j)$, and regrouping the absolutely
convergent double series by $t$ gives the block sum. For $t=me_i$ the only
constraint is $\sqrt m\,c_i=0$, and the case $m=2$ is
$\beta^{(i)}_{e_i}=\langle v_i,z_i\rangle=0$.
\end{proof}

\begin{lemma}[At most one positive coefficient]
\label{lem:one-positive}
Let the $\rho_i$ be pairwise distinct and $|I_t|\ge2$. At most one $i\in I_t$
has $s_i(t)\ge0$, and $s_i(t)<0$ for all $i$ once $\lambda_t<\rho_{\min}^2$. If
all coefficients are negative, or if one is zero and the others negative,
$Q_{w,t}$ is negative on $V_t\setminus\{0\}$. If exactly one is positive, then
$Q_{w,t}$ takes a positive value on $V_t$ iff $\sum_{i\in I_t}t_i/s_i(t)<0$, is
negative on $V_t\setminus\{0\}$ iff $\sum_{i\in I_t}t_i/s_i(t)>0$, and is
negative semidefinite with a null direction if the sum vanishes.
\end{lemma}

\begin{proof}
With $r_i=-\log\rho_i>0$, $s_i(t)\ge0$ iff $\sum_lt_lr_l\le2r_i$. If this held
for two indices $i\ne i'$ in $I_t$, then
$\sum_lt_lr_l\le2\min(r_i,r_{i'})\le r_i+r_{i'}\le\sum_lt_lr_l$, forcing
$r_i=r_{i'}$, which distinctness excludes. The second claim is immediate. If
$s_q=0$ and all other coefficients are negative, then
$Q_{w,t}(c)=\sum_{i\ne q}s_ic_i^2<0$ unless $c_i=0$ for all $i\ne q$, in which
case the constraint forces $c_q=0$. For the test, let $s_p>0>s_i$ ($i\ne p$) and
$a_i=\sqrt{t_i}$. Eliminating $c_p$ on $V_t$ gives
$Q_{w,t}=s_p(\sum_{i\ne p}a_ic_i)^2/a_p^2-\sum_{i\ne p}|s_i|c_i^2$, whose
supremum over $c$ with $\sum_{i\ne p}|s_i|c_i^2=1$ is attained and equals
$s_pa_p^{-2}\sum_{i\ne p}a_i^2/|s_i|-1$ by Cauchy--Schwarz. This is positive,
negative or zero exactly when $\sum_ia_i^2/s_i$ is negative, positive or zero.
\end{proof}

\begin{lemma}[Every block direction is the velocity of a curve in $\Hcal$]
\label{lem:realize}
Let $|I_t|\ge2$, $c\in V_t$, and let $v^{t,c}$ be the polynomial field with
$v_i=c_i\He_{t-e_i}$ for $i\in I_t$ and $v_i=0$ otherwise. For every
$\epsilon>0$ there is a smooth compactly supported field $b$ with $\delta b=0$
and $\|b-v^{t,c}\|_{L^2(\gamma_n)}<\epsilon$. Its flow is global, lies in
$\Hcal$, and is a $C^2$ curve with velocity $b$.
\end{lemma}

\begin{proof}
Fix $p\in I_t$ and define an antisymmetric polynomial matrix by
$\pi_{ip}:=t_p^{-1/2}c_i\He_{t-e_i-e_p}=-\pi_{pi}$ for $i\in I_t\setminus\{p\}$,
with all other entries zero. Note that $t-e_i-e_p\ge0$ because $i,p\in I_t$. For $i\ne p$,
$\sum_ja_j^\dagger\pi_{ij}=a_p^\dagger\pi_{ip}=c_i\He_{t-e_i}$, and
$\sum_ja_j^\dagger\pi_{pj}
=-t_p^{-1/2}\sum_{j\ne p}\sqrt{t_j}\,c_j\He_{t-e_p}=c_p\He_{t-e_p}$ because
$c\in V_t$. Hence $v_i=\sum_ja_j^\dagger\pi_{ij}$ for all $i$. Since
$\gamma_n(z_j-\partial_j)\pi=-\partial_j(\gamma_n\pi)$, the matrix
$A:=-\gamma_n\pi$ is antisymmetric and satisfies
$\gamma_nv_i=\sum_j\partial_jA_{ij}$. Let $\chi\in C_c^\infty$ equal $1$ on the
unit ball, $\chi_R(z)=\chi(z/R)$, and
$b^R_i:=\gamma_n^{-1}\sum_j\partial_j(\chi_RA_{ij})
=\chi_Rv_i-\sum_j(\partial_j\chi_R)\pi_{ij}$. Antisymmetry gives
$\mathrm{div}(\gamma_nb^R)=\sum_{i,j}\partial_i\partial_j(\chi_RA_{ij})=0$, i.e.\
$\delta b^R=0$, and $b^R$ is smooth with compact support, so its flow is global
and Lemma~\ref{lem:regularity} applies. Finally
$\|b^R-v\|\le\|(1-\chi_R)v\|+R^{-1}\|\nabla\chi\|_\infty\sum_{i,j}\|\pi_{ij}\|\to0$.
\end{proof}

\begin{theorem}[Second-order characterization of the axis map over $\Hcal$]
\label{thm:block}
Let $\rho_1>\cdots>\rho_n$ and $w_1,\ldots,w_n>0$, in any dimension $n$. Say
that the \emph{block condition} $(\mathrm B_w)$ holds if $Q_{w,t}(c)<0$ for every
$t$ with $|I_t|\ge2$ and every $c\in V_t\setminus\{0\}$.
\begin{enumerate}[label=(\alph*),leftmargin=*,itemsep=1pt,topsep=2pt]
\item If $(\mathrm B_w)$ holds, then for every $C^2$ curve $h_s$ in $\Hcal$ with
$h_0=\mathrm{id}$ and $\dot h_0\ne0$, $J_w(h_s)<J_w(\mathrm{id})$ for all
sufficiently small $s\ne0$.
\item If $Q_{w,t}(c)>0$ for some $t$ and $c\in V_t$, there is a smooth compactly
supported field with $\delta b=0$ whose flow $h_s\in\Hcal$ satisfies
$J_w(h_s)>J_w(\mathrm{id})$ for all sufficiently small $s\ne0$. The axis map is
then neither a local nor a global maximizer of $J_w$ over $\Hcal$.
\item Only finitely many blocks can violate $(\mathrm B_w)$, and each is decided
by Lemma~\ref{lem:one-positive}.
\end{enumerate}
\end{theorem}

\begin{proof}
(a) By Proposition~\ref{prop:second-variation},
$J_w(h_s)=J_w(\mathrm{id})+Q_w(v)s^2+o(s^2)$ with $v=\dot h_0$ admissible, and by
Lemma~\ref{lem:blocks} $Q_w(v)=\sum_tQ_{w,t}(c^t)<0$, since every term is
nonpositive and at least one block with $|I_t|\ge2$ is nonzero. (b) By
Lemma~\ref{lem:realize} choose $b$ with $\|b-v^{t,c}\|$ small. As $Q_w$ is a
bounded quadratic form, $Q_w(b)>0$ because $Q_w(v^{t,c})=Q_{w,t}(c)>0$.
Along the flow of $b$, $J_w(h_s)=J_w(\mathrm{id})+Q_w(b)s^2+o(s^2)$. (c) follows from
Lemma~\ref{lem:one-positive}, since blocks with $\lambda_t<\rho_{\min}^2$ are
negative definite, and $\lambda_t\le\rho_{\max}^{|t|}$.
\end{proof}

If $(\mathrm B_w)$ fails but no block has a strictly positive direction, the
second variation is degenerate and the theorem makes no claim. The result is
local. Outside the whitening regime, $(\mathrm B_w)$ does not exclude a distant
map with a larger value of $J_w$.

\begin{corollary}[Deployed objective]
\label{cor:deployed}
Along every $C^2$ curve $h_s$ in $\Hcal$ through the axis map with velocity
$v$, $L_{\mathrm{AP}}(h_s)=L_{\mathrm{AP}}(\mathrm{id})-2Q_\rho(v)s^2+o(s^2)$.
Hence Theorem~\ref{thm:block} applies to $(\mathrm P_{\Hcal})$ with $w=\rho$,
block coefficients $s_i(t)=\lambda_t-\rho_i^2$, and ``maximizer of $J_w$''
replaced by ``minimizer of $L_{\mathrm{AP}}$''.
\end{corollary}

\begin{proof}
By Proposition~\ref{prop:second-variation}, $R_j(h_s)=\rho_j+\tfrac12R_j''(0)s^2+o(s^2)$
with $\tfrac12R_j''(0)=\langle v_j,Tv_j\rangle-\rho_j\|v_j\|^2$, so
$1-R_j^2=1-\rho_j^2-\rho_jR_j''(0)s^2+o(s^2)$, and summing over $j$ gives
$-2Q_\rho(v)s^2$. With $w_i=\rho_i$, $s_i(t)=\lambda_t-\rho_i^2$.
\end{proof}

Rotation blocks $t=e_i+e_l$ have $s_i=w_i(\rho_l-\rho_i)$ and
$s_l=w_l(\rho_i-\rho_l)$ on $c_i+c_l=0$, so
$Q_{w,t}=c_i^2(\rho_i-\rho_l)(w_l-w_i)$. They are negative iff the heavier weight
sits on the slower factor, which recovers Theorem~\ref{thm:axis}, and for the
deployed objective ($w=\rho$) they are always negative, which recovers
Proposition~\ref{prop:learned}.

\subsubsection{The obstruction tower in two dimensions}
\label{app:tower}

For $n=2$ the criterion is explicit. Blocks with $t_1,t_2\ge1$ have
$\lambda_t\le\rho_1\rho_2<\rho_1^2$, so $s_1(t)<0$, while $s_2(t)>0$ iff $t_2=1$
and $\rho_1^{t_1}>\rho_2$. The only blocks that can fail are therefore
$t=(m,1)$ with $\rho_1^m>\rho_2$. Here $m=1$ is the rotation block, and $m\ge2$
occurs only in the dangerous regime $\rho_1^2>\rho_2$. Their positive directions
are realized exactly, without truncation, by explicit flows.

\begin{lemma}[Tower fields]
\label{lem:tower-fields}
For $m\ge2$ let $b^{(m)}=(b_1,b_2)$ with
$b_1=-m^{-1/2}\He_{(m-1,1)}$ and $b_2=\He_{(m,0)}$. Then $\delta b^{(m)}=0$ and
$\gamma_2b^{(m)}=(\partial_2\Phi_m,-\partial_1\Phi_m)$ with stream function
$\Phi_m=m^{-1/2}\gamma_2\He_{m-1}(z_1)$. The flow conserves $\Phi_m$, is global
off the null set $\{\He_{m-1}(z_1)=0\}$, and $h_s=\Psi_s$ is a $C^2$ curve in
$\Hcal$ with velocity $b^{(m)}$.
\end{lemma}

\begin{proof}
$a_1^\dagger b_1=-\He_{(m,1)}$ and $a_2^\dagger b_2=\He_{(m,1)}$. The identity
$(\gamma\He_k)'=-\sqrt{k+1}\,\gamma\He_{k+1}$ gives the stream function. On a
level set $\Phi_m=\ell\ne0$, $|\He_{m-1}(z_1)|e^{-|z|^2/2}$ is bounded below,
which bounds $z_1$ and then $z_2$, so trajectories stay in this compact set and
exist for all time. Lemma~\ref{lem:regularity} applies because $b^{(m)}$ is
polynomial.
\end{proof}

\begin{proposition}[The tower thresholds]
\label{prop:tower}
Let $n=2$ and $\rho_1>\rho_2$. For $m\ge2$ with $\rho_1^m>\rho_2$,
\[
Q_w\!\left(b^{(m)}\right)=\frac{w_1}{m}\bigl(\rho_1^{m-1}\rho_2-\rho_1\bigr)
+w_2\bigl(\rho_1^m-\rho_2\bigr)>0
\iff
\frac{w_2}{w_1}>\tau_m(\rho):=
\frac{\rho_1\bigl(1-\rho_1^{m-2}\rho_2\bigr)}{m\bigl(\rho_1^m-\rho_2\bigr)} .
\]
Let $M:=\max\{m:\rho_1^m>\rho_2\}$ and
$\tau_*(\rho):=\min_{2\le m\le M}\tau_m(\rho)$, with $\tau_*:=+\infty$ if
$\rho_1^2\le\rho_2$. Then $(\mathrm B_w)$ holds iff $w_1>w_2$ and
$w_2/w_1<\tau_*(\rho)$, and a strictly positive direction exists iff $w_2>w_1$
or $w_2/w_1>\tau_*(\rho)$. For the deployed objective, $(\mathrm B_\rho)$ holds
iff $\rho_2/\rho_1<\tau_*(\rho)$, and the axis map is second-order unstable iff
$\rho_2/\rho_1>\tau_*(\rho)$.
\end{proposition}

\begin{proof}
$b_1$ is the single mode $\He_{(m-1,1)}$ with squared norm $1/m$ and
eigenvalue $\rho_1^{m-1}\rho_2$, and $b_2$ is $\He_{(m,0)}$ with norm one and
eigenvalue $\rho_1^m$, which gives $Q_w(b^{(m)})$. The block $t=(m,1)$ has
$V_t=\{\sqrt m\,c_1+c_2=0\}$, a line spanned by the coefficients of $b^{(m)}$,
so its sign is that of $Q_w(b^{(m)})$. When $\rho_1^m=\rho_2$ the block is
negative definite because $s_2=0>s_1$. The rotation block is negative iff
$w_1>w_2$. Combining with the list of candidate blocks gives both claims, and
$w=\rho$ gives the deployed case, whose rotation block is always negative.
\end{proof}

The field $b^{(2)}$ moves the second coordinate towards the harmonic
$\He_2(z_1)$ of Lemma~\ref{lem:bare-harmonic}, while a compensating change of the
first coordinate keeps the law exactly Gaussian. SIGReg therefore excludes the
harmonic itself but not this deformation of the axis map. The binding threshold
need not come from the lowest degree. At $\rho=(0.97,0.50)$, for example,
$\tau_2=0.550$, $\tau_3=0.404$ and $\tau_*=\tau_9=0.247$. The deployed ratio
$\rho_2/\rho_1=0.515$ passes the degree-two test but not the degree-three test,
so the axis map of the deployed objective is second-order unstable there. At the
OU--Spiral spectrum $\rho=(0.95,0.70)$ of \S\ref{sec:experiments},
$\rho_2/\rho_1=0.737>\tau_*=\tau_3=0.674$. With $\rho_2=0.70$ fixed, the
condition $\rho_2/\rho_1<\tau_*$ fails once $\rho_1$ exceeds about $0.944$.

\begin{proposition}[Fine-stride limit]
\label{prop:collapse}
Write $\rho_i=e^{-\mu_i\delta}$ with $\mu_2>\mu_1>0$ and $L:=\mu_2/\mu_1$,
independent of $\delta$. The dangerous regime $\rho_1^2\ge\rho_2$ is $L\ge2$,
and the admissible rungs are the integers $2\le m<L$, which exist iff $L>2$. As
$\delta\to0$ at fixed $L$,
\[
\tau_m(\rho)\to f_L(m):=\frac{L+m-2}{m(L-m)},\qquad
\tau_*(\rho)\to F(L):=\min_{2\le m<L}f_L(m)\quad(F:=+\infty\text{ if }L\le2),
\]
where $F$ is nonincreasing, $F(L)\ge4/L$, and
$F(L)=(3+2\sqrt2+o(1))/L$ as $L\to\infty$ (real minimizer
$m^\ast=\sqrt{2(L-1)(L-2)}-(L-2)$). Consequently:
(i) for fixed weights with $w_2/w_1=\kappa<1$, if $F(L)<\kappa$ the axis map of
$J_w$ is second-order unstable for all sufficiently small $\delta$, which holds
for every $L$ above some $L^\ast(\kappa)\ge4/\kappa$, with
$L^\ast(\kappa)\le(3+2\sqrt2+o(1))/\kappa$ as $\kappa\downarrow0$;
(ii) for the deployed objective, whose ratio $\rho_2/\rho_1\to1$, the axis map is
second-order stable for all small $\delta$ if $L\le4$ (for every $\delta$ if
$L=4$) and unstable for all small $\delta$ if $L>4$.
\end{proposition}

\begin{proof}
$\rho_1^m>\rho_2$ iff $m\mu_1<\mu_2$. Expanding numerator and denominator of
$\tau_m$ to first order in $\delta$ gives $f_L(m)$, and convergence is uniform on
the finite rung set. Each $f_L(m)$ decreases in $L$ and the rung set grows, so
$F$ is nonincreasing. The bounds use $L+m-2\ge L$ and $m(L-m)\le L^2/4$. The
stationarity condition of $f_L$ in real $m$ is $m^2+2m(L-2)-L(L-2)=0$, and
$m=\alpha L$ with $\alpha=\sqrt2-1$ gives the constant $3+2\sqrt2$. (i) follows
from $\tau_*\to F(L)<\kappa$. For (ii), if $L>4$ then
$F(L)\le f_L(2)=L/(2(L-2))<1$, so eventually $\rho_2/\rho_1>\tau_*$. If $L<4$,
either no rung exists ($L\le2$), or only $m=2$ with $f_L(2)\ge3/2$
($2<L\le3$), or $m\in\{2,3\}$ with $f_L(2)>1$ and
$f_L(3)=(L+1)/(3(L-3))\ge5/3$ ($3<L<4$). Hence $F(L)>1$ and eventually
$\rho_2/\rho_1<\tau_*$. At $L=4$, with $r=\rho_1$ and $\rho_2=r^4$, directly
$\tau_2=(1+r^2)/(2r)>1$ and $\tau_3=(1+r^2+r^4+r+r^3)/(3r^2)>1>r^3=\rho_2/\rho_1$
for every $r\in(0,1)$.
\end{proof}

At coarse stride the picture reverses. If $\rho_1\le\tfrac12$, then
$\tau_m>1$ for every admissible $m$. For $m=2$ this is equivalent to
$\rho_1(1-2\rho_1)+\rho_2(2-\rho_1)>0$, and for $m\ge3$ it follows from
$\tau_m\ge(1-\rho_1^{m-2}\rho_2)/(m\rho_1^{m-1})\ge\tfrac78\cdot\tfrac43$,
since $\rho_2<\rho_1^2\le\tfrac14$ and $m\rho_1^{m-1}\le\tfrac34$. Every
strictly decreasing weighting, and the deployed objective, then satisfies the
block condition however large $L$ is. For instance, $\rho=(0.5,0.5^{20})$ has
$L=20$ and $\tau_*=\tau_2=1.000003$. Because $\tau_m$ and $\tau_*$ depend only
on the spectrum, the regime of a trained model can be read off its fitted
coefficients $\widehat r_j$.

\subsection{Global Identification with PairSIGReg
(Theorem~\ref{thm:pair})}
\label{app:pair-proof}

We keep the notation of \S\ref{app:theory-setting} and write $h=f\circ g$,
$Y=h(Z)$, $Y'=h(Z')$ and $U=[Y;Y']\in\R^{2n}$. The proof has three steps. First, the
exact zero set of the pair penalty is $\Hcal_{\mathrm{pair}}$. Second, joint Gaussianity
together with information preservation forces $h$ to be linear. Third, on linear
maps Proposition~\ref{prop:learned} applies.

\begin{lemma}[Zero set]
\label{lem:pair-zero}
Suppose the direction and frequency measures in \eqref{eq:pairsig} have full
support on $\mathbb S^{2n-1}\times\R$. Then $\mathcal R_{\mathrm{Pair}}(f)=0$ if
and only if $h\in\Hcal_{\mathrm{pair}}$.
\end{lemma}

\begin{proof}
Characteristic functions are continuous in $(v,t)$, so a vanishing integral of
the squared discrepancy forces
$\E\exp(itv^\top(U-\E U))=\exp(-\tfrac12t^2v^\top\Cov(U)v)$ for every $(v,t)$.
Every one-dimensional projection of $U-\E U$ is then Gaussian, and by the
Cram\'er--Wold theorem $U$ is jointly Gaussian. The moment terms vanish iff
$\E Y=\E Y'=0$ and $\Cov(Y)=\Cov(Y')=I_n$, so $Y\sim\gamma_n$ and $h\in\Hcal$.
Conversely, every $h\in\Hcal_{\mathrm{pair}}$ makes each term zero.
\end{proof}

The cross-time block $\E[Y'Y^\top]$ is not prescribed but fitted, so the
penalty itself prefers no coordinate system. In practice finitely many random
slices and quadrature frequencies approximate this zero set, whereas
Theorem~\ref{thm:pair} concerns the exact zero set.

The key consequence of joint Gaussianity is that the span of $h$ becomes an
invariant subspace of $T$.

\begin{lemma}[Invariant-subspace identity]
\label{lem:pair-invariant}
Let $h\in\Hcal_{\mathrm{pair}}$ be information preserving and
$K=\E[Y'Y^\top]$. Then $K$ is symmetric positive definite and $Th=Kh$ a.s.
\end{lemma}

\begin{proof}
$(Z,Z')$ is exchangeable, hence so is $(Y,Y')$, and $K=K^\top$. For $a\ne0$ the
feature $\varphi=a^\top h$ is centered with variance $\|a\|^2>0$, and by
\eqref{eq:mehler} $a^\top Ka=\langle\varphi,T\varphi\rangle
=\sum_{k\ne0}\widehat\varphi_k^2\lambda_k>0$. Joint Gaussianity and
$\Cov(Y)=I_n$ give $\E[Y'\mid Y]=KY$. Information preservation makes
$\sigma(Y)=\sigma(Z)$ up to null sets, so
$(Th)(Z)=\E[h(Z')\mid Z]=\E[Y'\mid Y]=Kh(Z)$.
\end{proof}

Invariant subspaces of $T$ with positive eigenvalues consist of polynomials, and
a polynomial of a Gaussian vector can itself be Gaussian only if it is affine.

\begin{lemma}[Gaussian polynomial rigidity]
\label{lem:pair-polynomial}
If $p:\R^n\to\R$ is a polynomial and $p(Z)$ has a nondegenerate Gaussian law,
then $p$ is affine.
\end{lemma}

\begin{proof}
Suppose $\deg p=d\ge2$ with leading homogeneous part $p_d\ne0$, pick $u$ with
$p_d(u)\ne0$ and let $\sigma=\mathrm{sign}\,p_d(u)$. On a narrow cone around $u$,
$\sigma p(x)\ge c\|x\|^d$ for $\|x\|$ large and some $c>0$, so
$\E e^{s\sigma p(Z)}=\infty$ for every $s>0$ if $d>2$ and for every $s>1/(2c)$ if
$d=2$. A Gaussian variable has finite exponential moments of every order.
\end{proof}

\begin{proposition}[Pair Gaussianity forces an orthogonal induced map]
\label{prop:pair-rigidity}
If $h\in\Hcal_{\mathrm{pair}}$ is information preserving, then $h(Z)=QZ$ a.s.\
for some $Q\in\Ogroup(n)$.
\end{proposition}

\begin{proof}
Diagonalize $K=V\mathrm{diag}(\kappa_1,\ldots,\kappa_n)V^\top$ and set
$q=V^\top h$. Lemma~\ref{lem:pair-invariant} gives $Tq_j=\kappa_jq_j$ with
$\kappa_j>0$, so $q_j$ lies in a finite-dimensional Hermite eigenspace
(\S\ref{app:theory-setting}) and is a polynomial. Since $q(Z)\sim\gamma_n$,
Lemma~\ref{lem:pair-polynomial} makes every $q_j$ affine, so $q(Z)=AZ+c$. The mean
gives $c=0$ and the covariance gives $AA^\top=I_n$, so $h(Z)=VAZ$ with $VA$
orthogonal.
\end{proof}

\begin{proof}[Proof of Theorem~\ref{thm:pair}]
By Lemma~\ref{lem:pair-zero} and Proposition~\ref{prop:pair-rigidity}, every
information-preserving feasible induced map is $h(z)=Qz$ with
$Q\in\Ogroup(n)$, and conversely every orthogonal map is feasible and
information preserving (Lemma~\ref{lem:linear}). On this class the optimized
predictive term is $n-\sum_jR_j^2$, and Proposition~\ref{prop:learned} shows
that for pairwise distinct $\rho_i$ its minimizers are exactly $Q=D\Pi$, with
optimal coefficients $p_j^\star=R_j=\rho_{\pi(j)}$. With tied correlations the
minimizers additionally include orthogonal transformations within tied blocks.
\end{proof}

\emph{Information preservation} enters the proof at one point, where it upgrades
the Gaussian-regression identity $\E[(Th)(Z)\mid h(Z)]=Kh(Z)$ to $Th=Kh$. Like
the other results of this section, the theorem characterizes the population
minimizers over induced maps, with an encoder class that contains
$f=D\Pi\circ g^{-1}$ on the image of $g$.

\subsection{Basis Selection in a Fixed Representation}
\label{app:posthoc-theory}

Proposition~\ref{prop:learned} optimizes a coordinate system and never uses how
the representation was produced. Here the admissible class is the set of
whitening linear maps of a fixed representation. Let $e\in\R^d$ be a frozen
representation observed on stationary pairs $(e,e')$ with mean $\mu$ and
covariance $\Sigma\succ0$ (in practice, the covariance restricted to its stable
subspace), and let
\[
C_s:=\tfrac12\,\Sigma^{-1/2}\bigl(\E[(e-\mu)(e'-\mu)^\top]
+\E[(e'-\mu)(e-\mu)^\top]\bigr)\Sigma^{-1/2}.
\]
A map $y=A(e-\mu)$ satisfies $\Cov(y)=I_d$ iff $A=Q\Sigma^{-1/2}$ with
$Q\in\Ogroup(d)$. We write $q_j$ for the rows of $Q$.

\begin{proposition}[Closed form, identifiability, and information invariance]
\leavevmode % Keep the theorem hyperlink anchor before the opening list.
\label{prop:posthoc}
\begin{enumerate}[label=(\roman*),leftmargin=*,itemsep=1pt,topsep=2pt,beginpenalty=10000]
\item Over whitening maps, $L_{\mathrm{AP}}(A)=\sum_j\bigl(1-(q_j^\top C_sq_j)^2\bigr)
\ge d-\Tr(C_s^2)$, with equality iff every $q_j$ is an eigenvector of $C_s$.
The minimizers are therefore the eigenbases of $C_s$, unique up to signed permutation when $C_s$ has distinct eigenvalues.
\item If $d=n$, $e=Mz+\mu$ with $M$ invertible, and $z$ follows \eqref{eq:ou}
with pairwise distinct $\rho_i$, every minimizer gives $y=D\Pi z$.
\item For every invertible $A$ and every target $u$ with $0<\Var(u)<\infty$, the
population least-squares $R^2$ of $u$ on $y=A(e-\mu)$ equals that on $e$.
Consequently, for every coordinate $j$,
$R^2(u\mid y_j)\le R^2(u\mid e)$.
\end{enumerate}
\end{proposition}

\begin{proof}
(i) $\E[y_jy_j']=q_j^\top\Sigma^{-1/2}\E[(e-\mu)(e'-\mu)^\top]\Sigma^{-1/2}q_j
=q_j^\top C_sq_j$, because a quadratic form only sees the symmetric part of its
matrix, and $y_j$ has unit variance at both times, so the
coordinate-wise optimum leaves $1-(q_j^\top C_sq_j)^2$. By Cauchy--Schwarz
$(q_j^\top C_sq_j)^2\le\|C_sq_j\|^2=q_j^\top C_s^2q_j$, with equality iff
$C_sq_j\parallel q_j$, and $\sum_jq_j^\top C_s^2q_j=\Tr(C_s^2)$. (ii)
$\Sigma=MM^\top$, so $W:=\Sigma^{-1/2}M$ is orthogonal and
$C_s=W\Lambda W^\top$, whose eigenvectors are the columns of $W$ because the
$\rho_i$ are distinct. Hence $Q=D\Pi W^\top$ and $y=QWz=D\Pi z$. (iii) The linear
spans of $\{1,y_1,\ldots,y_d\}$ and $\{1,e_1,\ldots,e_d\}$ coincide, so the
$L^2$ projections of $u$ onto them coincide, and regressing on the single coordinate
$y_j$ projects onto a subspace of that span.
\end{proof}

Part (ii) extends Proposition~\ref{prop:learned} from orthogonal to arbitrary
invertible linear mixing, since whitening turns any such mixing into a rotation.
Part (iii) is the precondition used in \S\ref{sec:transformer-extension}. The
map cannot raise the single-coordinate readout of a factor above its
full-dimensional readout, which can be measured before the map is fitted. A
high full-dimensional readout is thus necessary for recovery, and the lag
spectrum of $C_s$ decides the rest. Factors with distinct autocorrelations
occupy distinct eigenvectors, whereas factors with equal autocorrelations share
an eigenspace, within which the basis is free. During training the same
criterion also determines which information the encoder retains, which a map
of a fixed representation cannot change.

The closed form in Part (i) coincides with the rotation computed by AMUSE, a
classical second-order blind source separation method that diagonalizes a
whitened, symmetrized lagged covariance \citep{tong1991indeterminacy,
molgedey1994separation}, and linear slow feature analysis leads to the same
eigenproblem \citep{blaschke2006relation}. We do not start from this criterion.
Here the rotation follows from the cross-talk term of Theorem~\ref{thm:decomp},
as the minimizer of the AP loss over whitening maps. The agreement is doubly
useful. The long and successful use of AMUSE in signal processing supports the
post-hoc map in practice, and our derivation adds guarantees that the
separation criterion does not state by itself. The map minimizes the same
predictive loss that is used for training, it identifies the factors
(Part (ii)), and it cannot lose linearly decodable information (Part (iii)),
which yields the measurable precondition used in
\S\ref{sec:transformer-extension} for released JEPAs.

\subsection{Approximate Identifiability}
\label{app:approx}

The preceding results assume that the constraints hold exactly. In practice the
regularizer is satisfied only approximately and the encoder need not be exactly
information preserving. In the spirit of the approximate-identifiability result
of \citet{klindt2026lejepa}, we show that coordinate recovery degrades
gracefully in terms of one measurable quantity, the linear-readout deficit. The
bound holds for every whitened encoder, whatever the regularizer. The
regularizer matters only through how small it makes the deficit and how far it
keeps the lag spectrum of the remaining directions from the factor
correlations.

Let $(Z,Z')$ follow \eqref{eq:ou} with
$\rho_1>\cdots>\rho_n$, and let $h:\R^n\to\R^d$, $d\ge n$, have components in
$L^2(\gamma_n)$ with $\E h(Z)=0$ and $\Cov(h(Z))=I_d$. Write $Y=h(Z)$,
$Y'=h(Z')$, $K=\E[YY'^\top]$, which is symmetric by exchangeability, and
$B=\E[YZ^\top]\in\R^{d\times n}$. Since $\Cov(Y)=I_d$, the population $R^2$ of
$Z_i$ regressed on all of $Y$ is $\|Be_i\|^2$, and
\[
\delta:=\textstyle\sum_{i=1}^n\bigl(1-R^2(Z_i\mid Y)\bigr)=n-\|B\|_F^2
\]
is the full-dimensional linear-readout deficit, the quantity that the probe
$R^2$ of \S\ref{sec:experiments} estimates. It is invariant under invertible
linear maps of $Y$ (Proposition~\ref{prop:posthoc}(iii)). Assume $\delta<1$.
Let $B=RS$ be the polar decomposition, with $R^\top R=I_n$ and
$S=(B^\top B)^{1/2}$, let $U=\mathrm{range}(R)$ and $P_\perp=I_d-RR^\top$, and set
\[
K_0:=R\Lambda R^\top+P_\perp KP_\perp .
\]
The spectrum of $K_0$ consists of $\rho_1,\ldots,\rho_n$, with unit eigenvectors
$q_i:=Re_i$, together with the spectrum of $N:=P_\perp KP_\perp$ on $U^\perp$,
which is the lag matrix of the directions that carry no linear information about
the factors. Let $g_i$ be the distance from $\rho_i$ to the rest of the spectrum
of $K_0$, that is, the smaller of $\min_{k\ne i}|\rho_i-\rho_k|$ and the
distance from $\rho_i$ to the spectrum of $N$. For orthonormal directions
$v_1,\ldots,v_d$, the coordinates are $u_j=v_j^\top Y$, the fitted coefficients
are $r_j=v_j^\top Kv_j$ (\eqref{eq:closed-form-r}), and the cross-talk is
$\eta=\sum_{j\ne l}(v_j^\top Kv_l)^2$. By Theorem~\ref{thm:decomp}, $\eta=0$
exactly when the $v_j$ are eigenvectors of $K$, which is the optimal basis for
this span (Proposition~\ref{prop:posthoc}(i)).

\begin{proposition}[Approximate recovery]
\label{prop:approx}
In this setting:
\begin{enumerate}[label=(\roman*),leftmargin=*,itemsep=1pt,topsep=2pt]
\item $\|K-K_0\|_{\mathrm{op}}\le\varepsilon(\delta):=(2\rho_1+\rho_1^2)\,\delta
+\rho_1^2\sqrt\delta\,\mathbb 1[d>n]$.
\item Suppose $g_i>0$. Let $j(i)$ index the coordinate whose coefficient $r_j$
has the same rank among $r_1,\ldots,r_d$ as $\rho_i$ has in the spectrum of
$K_0$, and let $s_i:=2(\|K-K_0\|_{\mathrm{op}}+\sqrt\eta)/g_i$. Then
\[
\bigl|\mathrm{corr}(u_{j(i)},Z_i)\bigr|\ \ge\ \sqrt{1-\min(1,s_i^2)}-\delta,
\qquad
|r_{j(i)}-\rho_i|\le\|K-K_0\|_{\mathrm{op}}+\sqrt\eta .
\]
\end{enumerate}
In particular, if $d=n$ and $\delta=\eta=0$, then every coordinate is $\pm$ one
factor and $r_{j(i)}=\rho_i$, as in Theorem~\ref{thm:pair}.
\end{proposition}

\begin{proof}
Let $\epsilon:=Y-BZ$. Because $\Cov(Z)=I_n$, $BZ$ is the
$L^2$ projection of $Y$ onto the factors, so $\E\epsilon=0$ and
$\E[\epsilon Z^\top]=0$. Every component of $\epsilon$ therefore lies in the
closed span of $\{\He_k:|k|\ge2\}$, where $T$ has norm at most $\rho_1^2$ by
\eqref{eq:mehler}. Since $\E[Z'\mid Z]=\Lambda Z$ and $(Z,Z')$ is exchangeable,
$\E[\epsilon Z'^\top]=\E[\epsilon Z^\top]\Lambda=0$ and similarly
$\E[Z\epsilon'^\top]=0$, which gives
\[
K=B\Lambda B^\top+K_\epsilon,\quad K_\epsilon:=\E[\epsilon\epsilon'^\top],
\qquad I_d=\Cov(Y)=BB^\top+\Cov(\epsilon),
\]
with $a^\top K_\epsilon b=\langle a^\top\epsilon,T\,b^\top\epsilon\rangle$ for
fixed $a,b\in\R^d$.

We now bound the two parts. Let $\sigma_1,\ldots,\sigma_n$ be the singular
values of $B$. Since $\Cov(\epsilon)\succeq0$ we have $\sigma_i\le1$, and
$\sum_i(1-\sigma_i^2)=\delta$, so $\sigma_i\ge\sqrt{1-\delta}$ and
$\|I-S\|\le1-\sqrt{1-\delta}\le\delta$. Next,
$P_U\Cov(\epsilon)P_U=R(I-S^2)R^\top$ has norm at most $\delta$, and
$P_\perp\Cov(\epsilon)P_\perp=P_\perp$. For unit $a,b$ the Cauchy--Schwarz
inequality gives $|a^\top P_UK_\epsilon P_Ub|\le\rho_1^2\delta$ and
$|a^\top P_UK_\epsilon P_\perp b|\le\rho_1^2\sqrt\delta$. Because
$P_\perp B=0$, in the decomposition $U\oplus U^\perp$
\[
K-K_0=\begin{pmatrix}R(S\Lambda S-\Lambda)R^\top+P_UK_\epsilon P_U & P_UK_\epsilon P_\perp\\
P_\perp K_\epsilon P_U & 0\end{pmatrix}.
\]
Here $S\Lambda S-\Lambda=(S-I)\Lambda S+\Lambda(S-I)$ has norm at most
$2\rho_1\delta$. A symmetric block matrix with a zero lower-right block has norm
at most the norm of its upper-left block plus the norm of its off-diagonal block,
which proves (i). The off-diagonal block is absent when $d=n$.

For (ii), let $\widehat\Sigma:=\sum_jr_jv_jv_j^\top$. Then
$\|K-\widehat\Sigma\|_{\mathrm{op}}\le\|K-\widehat\Sigma\|_F=\sqrt\eta$, so
$\|\widehat\Sigma-K_0\|_{\mathrm{op}}\le\|K-K_0\|_{\mathrm{op}}+\sqrt\eta$. The
matrix $\widehat\Sigma$ has eigenvectors $v_j$ and eigenvalues $r_j$, and $q_i$
is an eigenvector of $K_0$ whose eigenvalue $\rho_i$ is separated from the rest
of its spectrum by $g_i$. The Davis--Kahan theorem in the form of
\citet[Cor.~1]{yu2015useful} gives
$\sin\angle(v_{j(i)},q_i)\le s_i$, and Weyl's inequality gives the bound on
$r_{j(i)}$. Finally, $u_{j(i)}$ and $Z_i$ have unit variance, so
$\mathrm{corr}(u_{j(i)},Z_i)=v_{j(i)}^\top Be_i=v_{j(i)}^\top q_i
-v_{j(i)}^\top R(I-S)e_i$. The first term has absolute value
$\cos\angle(v_{j(i)},q_i)$, and the second is at most $\|I-S\|\le\delta$.
\end{proof}

Under the assumptions of Theorem~\ref{thm:pair},
$\delta=0$, and at its minimizers $\eta=0$, so the proposition recovers its
conclusion. The bound needs neither PairSIGReg nor information preservation. For $d=n$ it
degrades linearly in $\delta$, and with extra dimensions the leakage between $U$
and $U^\perp$ adds a $\sqrt\delta$ term. The gap $g_i$ has two parts. The first
is the spacing of the factor correlations. The second is the distance to the lag
spectrum $N$ of the retained non-factor directions, and this is where the
regularizer hierarchy reappears as a margin. A retained harmonic
$\He_2(z_1)$ enters $N$ at $\rho_1^2$, so the fastest factor keeps a gap only if
$|\rho_n-\rho_1^2|$ is large (Proposition~\ref{prop:nonlinear-axis}).

The bound extends in three routine directions. If a block $I$ of factors
shares one correlation, for example the $(\cos,\sin)$ pair of a circular angle,
the block form of the Davis--Kahan theorem \citep{davis1970rotation} bounds the
largest principal angle between the corresponding coordinate span and
$\mathrm{span}\{q_i:i\in I\}$ by $2(\|K-K_0\|_{\mathrm{op}}+\sqrt\eta)/g_I$,
where $g_I$ is the distance from the block to the rest of the spectrum. The
basis inside the block remains free. This residual $\mathrm{O}(2)$ freedom is
the sign and offset that the Reacher shoulder calibration fits
(Appendix~\ref{app:calibration-protocol}). With $K$ estimated from $m$ pairs, add
$\|\widehat K-K\|_{\mathrm{op}}=O_P(m^{-1/2})$ to the numerator. If
$\Cov(Y)=I+E_w$ with $\|E_w\|\le\gamma<1$, apply the proposition to
$\Cov(Y)^{-1/2}Y$. Then $\delta$ is unchanged and each coordinate moves by
$O(\gamma)$.

Part (ii) is stated in terms of $\|K-K_0\|_{\mathrm{op}}$ itself, which can be
computed on labelled evaluation data, and this step uses only the Davis--Kahan
and Weyl inequalities, not \eqref{eq:ou}. The worst-case bound
$\varepsilon(\delta)$ of Part (i) is needed only when $K_0$ is not available.
Appendix~\ref{app:assumptions} evaluates the bound on Reacher-hard. An exact
population check on Hermite-feature encoders (degrees one to three, $n\le3$,
$d\le n+4$, several thousand random and adversarially optimized maps) found no
violation of (i), (ii) or the tied-block bound.

% Shared protocols are separated from the experimental evidence.
\section{Experimental Setup}
\label{app:experiments}

\subsection{Benchmarks and Pair Construction}
\label{app:setup}

Every benchmark has known ground-truth factors, which are used only to score
the frozen representation. Images are fed at $64\times64$, and angular factors
are scored as $(\cos,\sin)$ pairs whose two columns are averaged into one factor
(Appendix~\ref{app:evaluation}). Table~\ref{tab:benchmarks} lists the
benchmarks.

\begin{table}[htbp]
\centering
\caption{\textbf{Benchmarks.} Angles are scored as one factor from their
$(\cos,\sin)$ columns. Labels are used only for scoring.}
\label{tab:benchmarks}
\footnotesize
\setlength{\tabcolsep}{8pt}
\begin{tabular}{@{}lll@{}}
\toprule
Dataset & Pairs & Scored factors \\
\midrule
OU-Spiral (synthetic) & native, $\Delta t=1$ & 2 latent factors \\
Reacher-hard (DMC pixels) & native, $\Delta t=56$ & wrist, shoulder \\
Cartpole (DMC pixels) & native, $\Delta t=16$ & cart, pole \\
MPI3D (3 versions) & constructed & 2 arm axes \\
Falcor3D & constructed & 3 camera axes \\
Isaac3D & constructed & 6 (robot, camera, object, lighting) \\
\bottomrule
\end{tabular}
\end{table}

\paragraph{OU-Spiral.} The latent $z_t\in\R^2$ is an Ornstein--Uhlenbeck
process with $(\rho_1,\rho_2)=(0.95,0.70)$, observed through the fixed
invertible spiral map $x=(r\cos\theta,r\sin\theta)$ with $r=\|z\|$ and
$\theta=\operatorname{atan2}(z_2,z_1)+1.5r$. It is a vector-observation
benchmark with native pairs $(x_t,x_{t+1})$, scored on $10{,}000$ held-out
samples.

\paragraph{Synthetic OU pixels.} The three synthetic pixel settings of
Table~\ref{tab:full} render the two-joint Reacher arm from a fixed camera, with
its shoulder and wrist angles set to a two-factor OU latent with standard normal
marginals and the stated lag-one autocorrelations. The target is pinned, so
each frame is a deterministic function of the two factors. Each setting has
$100{,}000$ training pairs $(x_t,x_{t+1})$. The first,
$\rho=(0.70,0.60)$, satisfies the whitening condition $\rho_1^2<\rho_2$, while the other two violate it.

\paragraph{DeepMind Control.} Reacher-hard and Cartpole swing-up
\citep{tassa2018deepmindcontrol} are rendered from a fixed camera while an
Ornstein--Uhlenbeck exploration policy drives the actions. On Reacher-hard the
policy has $\rho=0.9$, $\sigma=0.6$ and a burn-in of $100$ steps, and the target
is pinned. A positive pair is two frames of one trajectory $\delta$ steps
apart, with $\delta=56$ on Reacher-hard and $\delta=16$ on Cartpole. Reacher-hard uses
$850$ training episodes ($90{,}100$ pairs), a development split of $32$
episodes ($1{,}824$ frames) for model selection, and a separately generated
test split on which Table~\ref{tab:main} is scored. The calibration study of
Appendix~\ref{app:few-label} and the stride sweep of
Appendix~\ref{app:gap-real} use $48$ further test episodes ($2{,}736$ frames),
generated after their readout code was frozen. Cartpole uses $240/30/30$
training, development and test trajectories. Test episodes never appear in
training. Reacher-hard is scored on the shoulder angle and
the wrist angle, Cartpole on the cart position and the pole angle. Velocities
are not visible in a single frame and are not scored. Finger-spin, used only
in Appendix~\ref{app:gap-real}, follows the same protocol at stride $8$.

\paragraph{Image datasets.} MPI3D \citep{gondal2019transfer}, Falcor3D and
Isaac3D have no time axis, so a pair consists of two images whose scored
factors differ by a small random step. For each of the real, toy and realistic
versions of MPI3D we step the two $40$-cell arm axes independently by a uniform
draw in $\{-3,\dots,+3\}$, reflect at the boundaries, and redraw zero net
motion. The five categorical scene factors are held fixed within a pair. The
two arm axes are scored, and each version is split by scene into $458$
training, $88$ development and $102$ test scenes ($50{,}380$ training pairs).
MPI3D-real is photographed and the other two are rendered, so the body averages
them as one dataset family rather than three independent sources. Falcor3D and
Isaac3D were both released by \citet{nie2020semisupervised}, and we use the
$128\times128$ archives of Zenodo record 3669344, downsampled to $64\times64$.
On Falcor3D each pair steps each camera-position axis by $\pm1$ cell with
reflection and redraws the target's lighting tuple uniformly from the training
tuples. The three camera coordinates are scored, and the data are split by
lighting tuple into $756/162/162$ groups. On Isaac3D each scored factor (robot
$x$ and $y$, camera height, object scale, light intensity and light
$y$-direction) steps independently in $\{-1,0,+1\}$, with the all-zero step
redrawn and reflection at the boundaries, while the target's categorical scene
(shape, object colour, wall colour) is redrawn from the training tuples. The data are split by categorical tuple into $34/7/7$ groups. Both use $100{,}000$
training pairs.

\subsection{Models and Training}
\label{app:ou-spiral}

\subsubsection{Pixel-based benchmarks}

The pixel models trained from scratch share the CNN encoder of \citet{klindt2026lejepa}
($\approx$1.1M parameters, BatchNorm) on raw frames and are trained without
labels, and simulator state is used only to score the frozen representation. The
four internal arms differ only in the predictor (identity, dense, or diagonal)
and the regularizer (SIGReg or PairSIGReg). The identity+SIGReg arm is the
alignment-plus-SIGReg core of LeJEPA applied to our pairs without a projection
head, and we label it LeJEPA throughout. The dense predictor is the
closed-form ridge least-squares matrix from $y$ to $y'$ on each batch,
with ridge strength $10^{-6}\times(\text{mean diagonal of }\overline{yy^\top}+1)$, and the
anisotropic predictor uses the closed-form coefficients
$r_j=\overline{y_jy_j'}/\overline{y_j^2}$. Neither has learned parameters. The
ablations of Tables~\ref{tab:ablation} and~\ref{tab:ablation-mpi3d} add a
shared-scalar predictor $P=aI$, whose single closed-form coefficient
$a=\sum_j\overline{y_jy_j'}/\sum_j\overline{y_j^2}$ is shared by all
coordinates, and pair every predictor with either regularizer. All
pixel models use a $32$-dimensional representation and are trained with AdamW
(learning rate $3\times10^{-3}$, weight decay $10^{-4}$, cosine schedule) at
batch size $256$ for $100$ epochs, with $256$ SIGReg slices.

\paragraph{External baselines.} VICReg, BYOL and Barlow Twins are trained on
the same pairs with the same encoder, optimizer and schedule, and are scored
on the same encoder output. Their method-specific heads are discarded before
scoring. VICReg uses a three-layer projector of width $256$ with invariance,
variance and covariance weights $(25,25,1)$. Barlow Twins uses the same
projector shape with off-diagonal weight $0.0051$. BYOL uses projector and
predictor MLPs of width $256$ and an EMA target network whose momentum rises
from $0.99$ to $1$ on a cosine schedule. SimDINO \citep{wu2025simdino} uses its
published coding-rate objective (two views, $\varepsilon=0.5$, no local crops),
a DINO head $32\to2048\to2048\to256$ with $\ell_2$-normalized output, and an
EMA teacher whose momentum rises from $0.996$ to $1$ on a cosine schedule. As in its reference implementation, the scored representation is the teacher
encoder's output before the head. On OU-Spiral the same four losses replace the
JEPA objective on the MLP encoder of that benchmark, with head input width
$2$.

Within a setting, all internal arms share one regularization weight. It is $\lambda=0.03$ on the $(0.95,0.60)$ and $(0.97,0.50)$ synthetic settings and
Cartpole, $\lambda=0.01$ on the $(0.70,0.60)$ synthetic setting, Reacher-hard, MPI3D
and Falcor3D, and $\lambda=0.1$ on Isaac3D.
Reacher-hard uses $\mathcal L_{\rm pred}+\lambda R$ and the synthetic settings use
$(1-\lambda)\mathcal L_{\rm pred}+\lambda R$. The pair weight is $\eta=1$ on
every pixel benchmark, the default, which was not searched there, and
$\eta=0.1$ on the $(0.95,0.60)$ synthetic setting. The SIGReg weights and the
synthetic $\eta$ were chosen on development seeds (Appendix~\ref{app:eta}). External baselines use their published loss
weights with the shared $256$-wide projector, whereas our regularizer weight
was selected once per setting on development runs. The
reported runs use five fresh confirmation seeds (for example $41$--$45$ on
Reacher-hard and $25$--$29$ on MPI3D-real) and a held-out test split.

\subsubsection{OU--Spiral confirmation runs}

OU--Spiral uses an MLP encoder $2\!\to\!128\!\to\!128\!\to\!2$ with GELU,
trained for $16$k steps at batch size $1024$, with SIGReg weight $0.1$, joint
PairSIGReg weight $0.2$, and no explicit covariance penalty. Its confirmation
seeds are $41$--$45$, and development seeds $0$--$2$ are not pooled with them.

\subsubsection{Controlled mechanism studies}
\label{app:controlled-training}

The controlled studies in Appendices~\ref{app:basis-studies}
and~\ref{app:mechanism} use a lighter setup.
Observations are $x=g(z)$ for a frozen random MLP
$g:\R^n\to\R^{d_{\mathrm{obs}}}$, and the encoder is an MLP
$\R^{d_{\mathrm{obs}}}\to64\to64\to n$ with ReLU. Unless stated otherwise the
objective is the rotation-invariant whitening loss
$\mathrm{MSE}(\hat y,y')+25\|\mathrm{Cov}(y)-I\|_F^2/n$, and the anisotropic
predictor uses the closed-form coefficient
$r_j=\overline{y_jy_j'}/\overline{y_j^2}$, with gradients flowing through
$y$ and $y'$. We train with Adam at learning rate $10^{-3}$ and batch size $512$,
drawing fresh OU pairs at every step.

These controlled studies use three development seeds unless stated otherwise, and they are kept separate from the five-seed benchmark confirmation results.

\subsection{Metrics and Probe Evaluation}
\label{app:evaluation}

Linear probes are fitted on training frames and scored on the held-out split.
MCC is computed on held-out frames without any fitted map. We form the matrix of absolute Pearson correlations between the $d$
coordinates and the scored factor columns, match each column to a distinct
coordinate with the Hungarian algorithm, and average the matched entries, so a
representation scores well only when each factor sits on its own coordinate.
Full $R^2$ regresses each factor on all coordinates with a ridge probe
(penalty $10$ on coordinates standardized with training statistics). The optimal population linear readout is invariant to invertible
linear reparameterizations, but fitted probes also depend on the fitting procedure. We average it
over physical factors, first averaging the $(\cos,\sin)$ columns of each angle so
that a circular factor is not counted twice, and also report the worst factor.
Worst-factor $R^2$ is the lowest per-factor full $R^2$ and exposes a lost
factor. Single-coordinate $R^2$ fits each factor affinely on its MCC-matched
coordinate only. On OU-Spiral, the axis deviation of
Figure~\ref{fig:mechanism-body}(b) is the angle between the learned coordinate
axes and the factor axes, from $0^\circ$ (aligned) to $45^\circ$ (fully mixed
in two dimensions). In the controlled studies, the $\He_2$ content is the
squared correlation between the coordinate matched to the fast factor $z_2$ and
the harmonic $\He_2(z_1)\propto z_1^2-1$ of the slow factor. Dispersion is the
sample standard deviation over seeds ($\mathrm{ddof}=1$). Both AP regularizers
are reported, and neither is selected on test performance.

\subsection{Frozen-Representation Transformation}
\label{app:posthoc-protocol}

Appendix~\ref{app:posthoc-theory} derives the post-hoc mode used in
Table~\ref{tab:transformer-extension}. For a fixed representation, the optimum
of the criterion over whitening linear maps is the eigenbasis of the
symmetrized lag-one covariance (Proposition~\ref{prop:posthoc}). Our implementation whitens the stable
subspace exactly and rescales the low-variance complement. On the released
backbones the pooled covariance has full rank ($1280$ for I-JEPA, $1024$ for
V-JEPA), and the implementation agrees with the closed form to six decimals on
every column of Table~\ref{tab:transformer-extension}.
The controlled readout comparisons are in Appendix~\ref{app:posthoc}.

\paragraph{MPI3D pairs for Table~\ref{tab:transformer-extension}.} Step (b)
needs distinct lag correlations, and the MPI3D pairs used to \emph{train} the
encoders of Table~\ref{tab:factor-grid} do not provide them. One uniform step in
$\{-3,\dots,3\}$ on each axis, under the same law, gives $\rho=.985$ for both
arm axes, and the scene is frozen (Table~\ref{tab:timescales}). The
transformation of Table~\ref{tab:transformer-extension} is therefore fitted on a
different unlabelled pair construction, a frozen walk manifest shared by both
backbones. Each pair consists of the two ends of a $32$-step walk on the arm
grid, frames $15$ and $31$ for I-JEPA and the clips $0{:}16$ and $16{:}32$ for
V-JEPA. Features are the spatial mean of the EMA target encoder's output
before its final layer normalization.
The two axes move independently under different laws. The horizontal axis moves
with probability $.8$ by $\pm1$--$2$ cells, the vertical axis with probability
$.85$ by $\pm1$--$4$, and proposals that leave the grid are not taken. Between
the two halves the scene is redrawn from the same pool with probability $.5$.
The transformation uses $8{,}784$ pairs from $366$ training scenes. The factor
labels of $458$ training scenes serve only for the MCC matching, and scores are
computed on the $102$ test scenes, which were encoded only after the map was
frozen. On these pairs the arm axes have
$\rho=.896$ and $.716$.

\paragraph{Action recognition on K400 and SSv2.} The top-1 columns of
Table~\ref{tab:transformer-extension} check that the transformation removes no
information useful beyond MPI3D. We use the official I-JEPA ViT-H/14
(ImageNet-1K, $300$ epochs) and V-JEPA ViT-L/16 checkpoints with no further
training, and the same pooled pre-normalization EMA-target features as above.
Each video contributes one deterministic center-cropped clip of $16$ frames
(frame step $4$ on K400 and $1$ on SSv2). I-JEPA encodes four of its frames
separately and averages their spatial means, and V-JEPA takes the spatial mean
of its last temporal tubelet. For the native features and for their AP
transform, obtained with the MPI3D map above applied unchanged, we fit separate
but identically specified linear softmax heads with bias on features
standardized with training statistics, minimizing the mean cross-entropy plus
$\tfrac{\lambda}{2}\|W\|_F^2$ with full-batch L-BFGS. The weight
$\lambda\in\{10^{-6},10^{-5},\dots,10^{-1}\}$ is selected by top-1 on a
class-stratified $80/20$ split of the training videos, after which the head is
refitted on all $59{,}629$ K400 or $168{,}913$ SSv2 training videos. Top-1 is
reported on the official validation sets ($19{,}877$ and $24{,}777$ videos),
which are used only for scoring. These linear heads on pooled features measure
linear readability, so their absolute accuracies are not comparable with the
attentive-probe results published for these models.

\subsection{Calibration and Overlay Evaluation}
\label{app:calibration-protocol}

For the few-label readout, $K$ counts the labelled calibration frames used
after the encoder is frozen. The optional post-hoc rotation uses training
pairs, and test labels are used only for scoring. The overlay evaluation uses
development data to fix coordinate identities
(Appendix~\ref{app:few-label}).

\paragraph{Coordinate selection in the $K$-label experiment.} All rules are
those of a frozen readout script, fixed before the independent test
trajectories were generated and applied unchanged to every arm. The shoulder is
Reacher's circular joint, so it is read
from a \emph{pair} of coordinates, as the angle of the whitened pair. The pair
is selected \emph{without labels}. Among all $\binom{32}{2}=496$ pairs we take
the one whose whitened radius has the smallest coefficient of variation on
unlabelled training frames, since a $(\cos,\sin)$ embedding of one angle has
constant radius. The $K$ labelled training frames then fit two parameters, a
sign and an angular offset, which are exactly the $\mathrm{O}(2)$ freedom that
the tied $(\cos,\sin)$ correlations leave (Proposition~\ref{prop:learned}).
The wrist is a bounded scalar, so its coordinate is selected with the same $K$
labels, by $\arg\max_j|\mathrm{corr}(h_j,y)|$, which is undefined at $K=2$.

For a draw, the $K$ labelled frames are the first $K$ of a seeded permutation
of the $4096$-frame label pool, and the same frames serve every $K$ and arm. We
score the median absolute angular error on the $2736$ frames of the $48$
held-out test episodes, and report the median over $100$ draws and the mean
over five seeds.

The overlay in Figure~\ref{fig:reacher-joint-readout} uses a separate readout
evaluation with coordinate identities fixed on development data and $4096$
training labels. 
Calibration-budget results and overlay errors are reported separately in
Appendix~\ref{app:few-label}.

\section{Additional Experimental Results}
\label{app:additional-results}

We first examine basis selection (Appendix~\ref{app:basis-studies}) and
nonlinear feature competition (Appendix~\ref{app:mechanism}) on controlled OU
data. Full benchmark and matched-ablation results follow in
Appendix~\ref{app:full-table}. Appendices~\ref{app:posthoc}
and~\ref{app:few-label} connect frozen coordinate transformations to
calibration, and Appendix~\ref{app:eta} collects sensitivity results. Finally,
Appendix~\ref{app:assumptions} measures the timescales behind the benchmarks,
and Appendix~\ref{app:gap-real} relates the timescale gap to recovery on real
dynamics. Appendix~\ref{app:assumption-diag} tests the assumptions of
the theory, Appendix~\ref{app:lewm-planning} adds the AP terms to the LeWM
world model, and Appendix~\ref{app:overhead} reports the training cost.

\subsection{Basis Selection and Temporal Separation}
\label{app:basis-studies}

These diagnostics examine the coordinate preference induced by the predictor.
Training settings and the distinction between development and confirmation
seeds are given in Appendix~\ref{app:controlled-training}.

\subsubsection{Predictor classes and rotational ambiguity}

\begin{table}[htbp]
\centering
\caption{\textbf{Predictor class and linear identifiability.} Optimal
predictor within each admissible class for $h=Qz$, with
$S(Q):=Q\,\mathrm{diag}(\rho)\,Q^\top$, its invariance group, and what can be
recovered. The anisotropic row is \method{}. The last column gives
native MCC on Reacher-hard under SIGReg.}
\label{tab:identifiability}
\small
\setlength{\tabcolsep}{3.5pt}
\begin{tabular}{@{}lcccc@{}}
\toprule
Predictor & Optimal $P$ for $h=Qz$ & Invariance group & Recovers & MCC \\
\midrule
Identity (LeJEPA) & $I$ & $\Ogroup(n)$ & subspace & $.347$ \\
Shared scalar & $aI$ & $\Ogroup(n)$ & subspace & $.493$ \\
Dense linear & $S(Q)$ & $\Ogroup(n)$ & subspace & $.562$ \\
Dense, trained by SGD & learned & $\Ogroup(n)$ & subspace & $.551$ \\
Unconstrained nonlinear & arbitrary & larger than $\Ogroup(n)$ & nothing & -- \\
$4\times4$ block-diagonal & block part of $S(Q)$ & rotations in blocks & blocks & $.772$ \\
$2\times2$ block-diagonal & block part of $S(Q)$ & rotations in blocks & blocks & $.825$ \\
\rowcolor[gray]{0.94}
Anisotropic (ours) & $\mathrm{diag}\big(S(Q)_{11},\dots,S(Q)_{nn}\big)$ & signed permutations & each coordinate & $.888$ \\
\bottomrule
\end{tabular}
\end{table}

The predictor ladder of Table~\ref{tab:ablation} follows
Table~\ref{tab:identifiability}. Every predictor class shares the same
unconstrained target $S(Q)$. What differs is how much of it the class can
represent. A dense predictor realizes $S(Q)$ exactly for every $Q$, so it
attains the same loss on every rotation and cannot prefer a frame, even though
its optimum is the richest. The diagonal predictor has to discard the
off-diagonal part of $S(Q)$, which \eqref{eq:rotation-penalty} prices at
$\tfrac12(\rho_1-\rho_2)^2\sin^2(2\theta)$ in two dimensions. That price is
zero only at signed permutations when the correlations are distinct, and it
vanishes when $\rho_1=\rho_2$, so the
mechanism is driven by the spread of the spectrum rather than by diagonality as
such. Across the trained predictors, MCC falls as the invariance group grows, whatever
the parameter count. A dense predictor trained by SGD and ridge strengths from
$10^{-6}$ to $1$ (MCC $.536$--$.576$) give the same picture.

\subsubsection{Timescale gap and coordinate access}

\begin{table}[htbp]
\centering
\caption{\textbf{Anisotropy-gap sweep under whitening.} Five seeds at
$\rho_1=0.95$ (the sweep in Figure~\ref{fig:ablation-body}(a)), trained
for $12$k steps. At $12$k steps the anisotropic runs sit at the factor solution, which under whitening is a saddle when $\rho_1^2>\rho_2$ (see the trajectories paragraph below). Aggregate
$R^2(h\to z)\approx0.97$ for both predictors throughout.}
\label{tab:app-whitening-anisotropy}
\small
\begin{tabular}{@{}ccccc@{}}
\toprule
$\rho$ & $\Delta\rho$ & Identity MCC & Anisotropic MCC & Learned $r$ \\
\midrule
$(0.95,0.50)$ & $0.45$ & $0.79$ & $\mathbf{0.983}$ & $(0.94,0.50)$ \\
$(0.95,0.55)$ & $0.40$ & $0.80$ & $\mathbf{0.982}$ & $(0.94,0.55)$ \\
$(0.95,0.65)$ & $0.30$ & $0.83$ & $\mathbf{0.974}$ & $(0.93,0.65)$ \\
$(0.95,0.75)$ & $0.20$ & $0.83$ & $\mathbf{0.877}$ & $(0.90,0.78)$ \\
$(0.95,0.85)$ & $0.10$ & $0.84$ & $0.839$ & $(0.91,0.88)$ \\
$(0.95,0.95)$ & $0.00$ & $0.82$ & $0.818$ & $(0.95,0.94)$ \\
\bottomrule
\end{tabular}
\end{table}

Table~\ref{tab:app-whitening-anisotropy} tests the dependence on the factor
gap with controlled OU data. Full readout remains high for both predictors,
while the anisotropic advantage in MCC disappears as the gap closes. The
coefficients approximate the latent correlations where factor alignment is
strong. This agrees with the within-factor-span penalty in
\eqref{eq:rotation-penalty}. The MPI3D pair construction treats the two arm axes
symmetrically (Appendix~\ref{app:setup}). Both have lag correlation $.985$
(Table~\ref{tab:timescales}), so this temporal criterion is not expected
to separate them, consistent with Table~\ref{tab:factor-grid}.

\begin{figure}[htbp]
\centering
\includegraphics[width=0.75\linewidth]{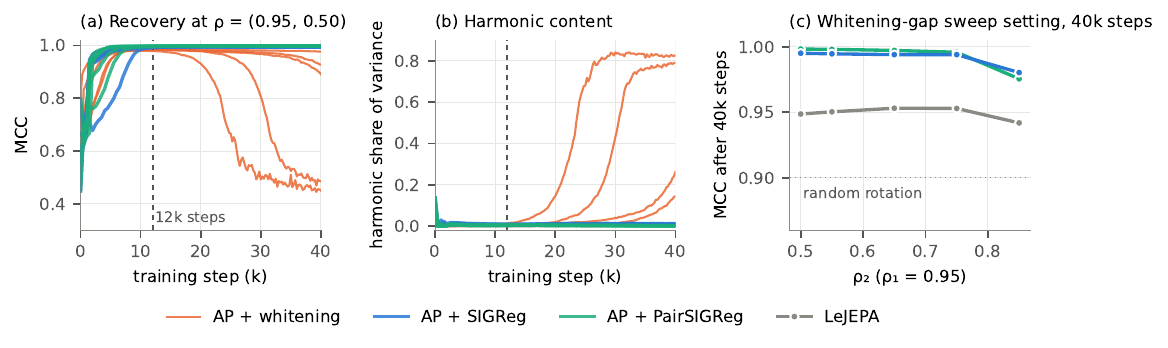}
\caption{\textbf{Training trajectories under whitening,
SIGReg and PairSIGReg.} \textbf{(a)} MCC at $\rho=(0.95,0.50)$ over $40$k
steps, five seeds each. \textbf{(b)} Share of variance of the fast-factor
coordinate taken by the harmonic of the slow factor. \textbf{(c)} MCC after
$40$k steps across the sweep of Table~\ref{tab:app-whitening-anisotropy}.\label{fig:whitening-traj}}
\end{figure}

\paragraph{Training trajectories under whitening.}
\label{app:whitening-traj}
At $\rho=(0.95,0.50)$ the harmonic is the global optimum under whitening
(Proposition~\ref{prop:nonlinear-axis}), and the $.983$ of
Table~\ref{tab:app-whitening-anisotropy} is the factor saddle at $12$k steps.
Longer training escapes to the harmonic (MCC $.746$ at $40$k steps), whereas
SIGReg and PairSIGReg stay at $.995$ and $.998$
(Figure~\ref{fig:whitening-traj}).

Restricting the readout to one coordinate per factor hurts dense+SIGReg much
more than \appair{}, despite their similar full readout. On the five
confirmation seeds of Figure~\ref{fig:mechanism-body}(b), their full probe
scores are $0.949$ and $0.962$, while their single-coordinate scores are
$0.834$ and $0.950$. The alignment gap, defined as full minus single-coordinate
$R^2$, is therefore $0.115$ for dense+SIGReg and $0.012$ for \appair{}.
\apsig{} has a gap of $0.008$ and identity+SIGReg $0.177$.

\subsection{Nonlinear Feature Competition and Regularization}
\label{app:mechanism}
\label{app:supplementary-protocols}

The following studies examine whether improved predictability is accompanied
by substitution of a nonlinear harmonic for a factor. They use the controlled
training setup in Appendix~\ref{app:controlled-training}.

\subsubsection{Harmonic content across the regularizers}

Figure~\ref{fig:mechanism-body}(a) sweeps $\rho_1$ at $\rho_2=0.70$ with five
seeds per point and $20$k training steps, and the three arms share everything
except the regularizer.
Alongside recovery we track the $\He_2$ content
(Appendix~\ref{app:evaluation}) to measure competition with the degree-two
harmonic. PairSIGReg has lower
harmonic content than SIGReg throughout this sweep, while whitening develops
substantial harmonic content as persistence increases. In the safe regime
it is near zero for every arm. Whitening stays below
$0.006$ up to $\rho_1=0.85$, then jumps to $0.43$ at $0.92$ and to $0.52$--$0.57$
beyond. SIGReg stays below $0.136$ across the whole sweep, and PairSIGReg stays
below $0.043$ and under SIGReg at all fourteen spectra. Past $\rho_1\approx0.944$,
where the SIGReg certificate no longer applies, PairSIGReg leads at all five
spectra, with mean MCC $0.906$--$0.957$ against $0.816$--$0.909$ for SIGReg and
$0.381$--$0.421$ for whitening. Over the same range SIGReg's $\He_2$ rises from
$0.059$ to $0.136$, and PairSIGReg beats it on $3/5$ seeds at
$\rho_1\in\{0.95,0.955,0.965\}$, $4/5$ at $0.975$, and $5/5$ at $0.98$.

\subsubsection{How steep the SIGReg instability is}
\label{app:sigreg-steepness}

OU-Spiral lies outside SIGReg's second-order stability region
(Proposition~\ref{prop:tower}), yet \apsig{} reaches $.966$ there. The
quadratic form along the steepest unstable direction ($w=\rho$, normalized by
$\|b\|^2$) shows how flat this instability is, and it orders recovery:
\begin{center}
\small
\begin{tabular}{@{}lccc@{}}
\toprule
Setting & OU-Spiral & $(0.95,0.60)$ & $(0.97,0.50)$ \\
\midrule
Quadratic form & $.007$ & $.020$ & $.068$ \\
\apsig{} MCC & $.966$ & $.856$ & $.798$ \\
\bottomrule
\end{tabular}
\end{center}
On OU-Spiral the learned coordinates keep $94\%$ of their variance on the
factors.

\subsection{Benchmark Results and Matched Ablations}
\label{app:full-table}

\subsubsection{Full benchmark comparisons}

\begin{table}[htbp]
\centering
\caption{\textbf{Four-arm comparison on six settings.} Five-seed mean
$\pm$ sample SD on the held-out split. AP rows are shaded, and bold marks the
best arm in each column of each block.}
\label{tab:full}
% Reformatted from full_table.tex (canonical_numbers.json, ddof=1); MCC and R^2 on the [0,1] scale.
\setlength{\tabcolsep}{3pt}
\renewcommand{\arraystretch}{1.1}
\footnotesize
\begin{tabular*}{\linewidth}{@{\extracolsep{\fill}}l*{6}{c}@{}}
\toprule
& \multicolumn{3}{c}{Synthetic OU pixels, $\rho$} & \multicolumn{2}{c}{Control suite} & Images \\
\cmidrule(lr){2-4}\cmidrule(lr){5-6}\cmidrule(l){7-7}
Method & $(0.70,0.60)$ & $(0.95,0.60)$ & $(0.97,0.50)$ & Reacher-hard & Cartpole & MPI3D-real \\
\midrule
\multicolumn{7}{@{}l}{\emph{MCC}} \\
LeJEPA & $.470_{\pm.044}$ & $.395_{\pm.054}$ & $.368_{\pm.031}$ & $.347_{\pm.030}$ & $.356_{\pm.031}$ & $.360_{\pm.071}$ \\
dense+SIGReg & $.902_{\pm.007}$ & $.713_{\pm.056}$ & $.606_{\pm.013}$ & $.562_{\pm.054}$ & $.563_{\pm.046}$ & $.331_{\pm.076}$ \\
\rowcolor[gray]{0.94}
\apsig{} & $\mathbf{.933}_{\pm.002}$ & $\mathbf{.856}_{\pm.028}$ & $\mathbf{.798}_{\pm.022}$ & $.888_{\pm.083}$ & $.668_{\pm.057}$ & $.190_{\pm.047}$ \\
\rowcolor[gray]{0.94}
\appair{} & $.932_{\pm.001}$ & $.855_{\pm.038}$ & $.760_{\pm.039}$ & $\mathbf{.947}_{\pm.019}$ & $\mathbf{.699}_{\pm.034}$ & $\mathbf{.383}_{\pm.034}$ \\
\midrule
\multicolumn{7}{@{}l}{\emph{Full $R^2$}} \\
LeJEPA & $.677_{\pm.005}$ & $.772_{\pm.006}$ & $.742_{\pm.012}$ & $.583_{\pm.007}$ & $.772_{\pm.013}$ & $.800_{\pm.033}$ \\
dense+SIGReg & $.870_{\pm.005}$ & $\mathbf{.869}_{\pm.005}$ & $.812_{\pm.012}$ & $\mathbf{.959}_{\pm.001}$ & $\mathbf{.867}_{\pm.004}$ & $.712_{\pm.230}$ \\
\rowcolor[gray]{0.94}
\apsig{} & $\mathbf{.871}_{\pm.003}$ & $.863_{\pm.005}$ & $\mathbf{.813}_{\pm.008}$ & $.928_{\pm.041}$ & $.862_{\pm.007}$ & $.319_{\pm.130}$ \\
\rowcolor[gray]{0.94}
\appair{} & $.870_{\pm.003}$ & $.863_{\pm.006}$ & $.799_{\pm.006}$ & $.957_{\pm.003}$ & $.854_{\pm.002}$ & $\mathbf{.898}_{\pm.008}$ \\
\midrule
\multicolumn{7}{@{}l}{\emph{Worst-factor $R^2$}} \\
LeJEPA & $.621_{\pm.007}$ & $.677_{\pm.008}$ & $.599_{\pm.021}$ & $.314_{\pm.012}$ & $.609_{\pm.020}$ & $.747_{\pm.051}$ \\
dense+SIGReg & $\mathbf{.848}_{\pm.005}$ & $\mathbf{.826}_{\pm.009}$ & $\mathbf{.715}_{\pm.022}$ & $\mathbf{.934}_{\pm.001}$ & $\mathbf{.772}_{\pm.004}$ & $.538_{\pm.447}$ \\
\rowcolor[gray]{0.94}
\apsig{} & $.845_{\pm.005}$ & $.820_{\pm.009}$ & $\mathbf{.715}_{\pm.016}$ & $.872_{\pm.081}$ & $.760_{\pm.010}$ & $.070_{\pm.043}$ \\
\rowcolor[gray]{0.94}
\appair{} & $.847_{\pm.004}$ & $.819_{\pm.007}$ & $.690_{\pm.013}$ & $.928_{\pm.005}$ & $.747_{\pm.006}$ & $\mathbf{.893}_{\pm.009}$ \\
\bottomrule
\end{tabular*}

\end{table}

Table~\ref{tab:full} adds three synthetic OU pixel settings, one inside and
two outside the whitening regime, to the benchmarks of the body. An AP variant
has the highest MCC in every setting, and the anisotropic predictor improves on
the dense one under SIGReg in five of the six. The exception is MPI3D-real,
whose arm axes have tied timescales. There \apsig{} loses a factor
(worst-factor $R^2$ of $.070$), and PairSIGReg restores it ($.893$), as the
regularizer analysis of Section~\ref{sub:dangerous} anticipates. On the
synthetic settings the two AP variants are close, and full readout stays within
about $.01$ of the dense control.

\begin{table}[!ht]
\centering
\caption{\textbf{MPI3D versions.} The three versions averaged in
Table~\ref{tab:factor-grid}. Five-seed mean $\pm$ sample SD. Bold and underline mark first and second.}
\label{tab:factor-grid-supplement}
% Reformatted from table2_supplement.tex; SimDINO from results_local/c29_simdino_confirm and c34_simdino_fill; MCC and R^2 on the [0,1] scale.
\setlength{\tabcolsep}{3pt}
\renewcommand{\arraystretch}{1.12}
\footnotesize
\begin{tabular*}{\linewidth}{@{\extracolsep{\fill}}l*{6}{c}@{}}
\toprule
& \multicolumn{2}{c}{MPI3D-real} & \multicolumn{2}{c}{MPI3D-toy} & \multicolumn{2}{c}{MPI3D-realistic} \\
\cmidrule(lr){2-3}\cmidrule(lr){4-5}\cmidrule(l){6-7}
Method & MCC & $R^2$ & MCC & $R^2$ & MCC & $R^2$ \\
\midrule
BYOL & $.337_{\pm.037}$ & $.592_{\pm.072}$ & $.379_{\pm.030}$ & $.733_{\pm.035}$ & $.330_{\pm.027}$ & $.626_{\pm.086}$ \\
Barlow Twins & $.249_{\pm.050}$ & $.373_{\pm.120}$ & $.367_{\pm.040}$ & $.669_{\pm.028}$ & $.265_{\pm.046}$ & $.490_{\pm.050}$ \\
VICReg & $.046_{\pm.009}$ & $.007_{\pm.013}$ & $.085_{\pm.005}$ & $.020_{\pm.010}$ & $.061_{\pm.005}$ & $.017_{\pm.010}$ \\
SimDINO & $.240_{\pm.040}$ & $.235_{\pm.045}$ & $.317_{\pm.053}$ & $.479_{\pm.020}$ & $.266_{\pm.068}$ & $.268_{\pm.101}$ \\
\midrule
LeJEPA & $\underline{.360}_{\pm.071}$ & $\underline{.800}_{\pm.033}$ & $\underline{.384}_{\pm.036}$ & $\underline{.845}_{\pm.050}$ & $\underline{.347}_{\pm.025}$ & $\underline{.834}_{\pm.037}$ \\
dense+SIGReg & $.331_{\pm.076}$ & $.712_{\pm.230}$ & $.363_{\pm.037}$ & $.829_{\pm.078}$ & $.247_{\pm.014}$ & $.437_{\pm.028}$ \\
\rowcolor[gray]{0.94}
\apsig{} & $.190_{\pm.047}$ & $.319_{\pm.130}$ & $.297_{\pm.068}$ & $.580_{\pm.161}$ & $.188_{\pm.076}$ & $.325_{\pm.179}$ \\
\rowcolor[gray]{0.94}
\appair{} & $\mathbf{.383}_{\pm.034}$ & $\mathbf{.898}_{\pm.008}$ & $\mathbf{.388}_{\pm.033}$ & $\mathbf{.899}_{\pm.013}$ & $\mathbf{.440}_{\pm.056}$ & $\mathbf{.901}_{\pm.008}$ \\
\bottomrule
\end{tabular*}

\end{table}

Table~\ref{tab:factor-grid-supplement} lists the MPI3D versions separately.
\appair{} is first on both metrics for every version, so the averaged column of
Table~\ref{tab:factor-grid} is not driven by a single rendering.

\subsubsection{Matched predictor and regularizer comparisons}
\label{app:component}

Table~\ref{tab:ablation-mpi3d} extends the predictor ablation of
Table~\ref{tab:ablation} to MPI3D-real, the setting with tied timescales, and
reports worst-factor $R^2$, the lowest per-factor full $R^2$, which exposes a
lost factor. All rows use the same data splits, encoder and training protocol.

\begin{table}[htbp]
\centering
\caption{\textbf{Predictor and regularizer ablation on Reacher-hard and
MPI3D-real.} Mean$\pm$SD. Small numbers give the change from identity +
SIGReg (the LeJEPA baseline). Bold and underline mark first and second, and $\star$ marks the full method.}
\label{tab:ablation-mpi3d}
% Reacher-hard and MPI3D-real, MCC and worst-factor R^2. Rows identity/scalar + PairSIGReg and
% MPI3D scalar + SIGReg come from the B200 rerun (ap-jepa/results/b200_rerun_20260925).
% Small numbers: change from identity + SIGReg.
\setlength{\tabcolsep}{4pt}
\renewcommand{\arraystretch}{1.06}
\footnotesize
\newcommand{\sd}[1]{{\scriptsize$\pm$#1}}
\newcommand{\dlt}[2]{{\scriptsize\color{#1}$#2$}}
\begin{tabular*}{\linewidth}{@{\extracolsep{\fill}}ll llll@{}}
\toprule
& & \multicolumn{2}{c}{Reacher-hard} & \multicolumn{2}{c}{MPI3D-real} \\
\cmidrule(lr){3-4}\cmidrule(l){5-6}
Predictor & Regularizer & \multicolumn{1}{c}{MCC} & \multicolumn{1}{c}{worst $R^2$} & \multicolumn{1}{c}{MCC} & \multicolumn{1}{c}{worst $R^2$} \\
\midrule
identity & SIGReg & .347\sd{.030} & .314\sd{.012} & .360\sd{.071} & .747\sd{.051} \\
shared scalar & SIGReg & .493\sd{.048}\,\dlt{APgain}{+.146} & .901\sd{.017}\,\dlt{APgain}{+.587} & .153\sd{.085}\,\dlt{APloss}{-.207} & .080\sd{.088}\,\dlt{APloss}{-.667} \\
dense & SIGReg & .562\sd{.054}\,\dlt{APgain}{+.215} & \textbf{.934}\sd{.001}\,\dlt{APgain}{+.620} & .331\sd{.076}\,\dlt{APloss}{-.029} & .538\sd{.447}\,\dlt{APloss}{-.209} \\
anisotropic & SIGReg & \underline{.888}\sd{.083}\,\dlt{APgain}{+.541} & .872\sd{.081}\,\dlt{APgain}{+.558} & .190\sd{.047}\,\dlt{APloss}{-.170} & .070\sd{.043}\,\dlt{APloss}{-.677} \\
\midrule
identity & PairSIGReg & .312\sd{.034}\,\dlt{APloss}{-.035} & .269\sd{.008}\,\dlt{APloss}{-.045} & .338\sd{.026}\,\dlt{APloss}{-.022} & .663\sd{.097}\,\dlt{APloss}{-.084} \\
shared scalar & PairSIGReg & .503\sd{.043}\,\dlt{APgain}{+.156} & .890\sd{.008}\,\dlt{APgain}{+.576} & \textbf{.413}\sd{.015}\,\dlt{APgain}{+.053} & .880\sd{.017}\,\dlt{APgain}{+.133} \\
dense & PairSIGReg & .555\sd{.030}\,\dlt{APgain}{+.208} & \underline{.931}\sd{.005}\,\dlt{APgain}{+.617} & .382\sd{.032}\,\dlt{APgain}{+.022} & \textbf{.905}\sd{.012}\,\dlt{APgain}{+.158} \\
anisotropic $\star$ & PairSIGReg & \textbf{.947}\sd{.019}\,\dlt{APgain}{+.600} & .928\sd{.005}\,\dlt{APgain}{+.614} & \underline{.383}\sd{.034}\,\dlt{APgain}{+.023} & \underline{.893}\sd{.009}\,\dlt{APgain}{+.146} \\
\bottomrule
\end{tabular*}
\let\sd\undefined\let\dlt\undefined

\end{table}
 On Reacher-hard, whose factors have distinct timescales, changing the
predictor under fixed PairSIGReg raises MCC from $.555$ to $.947$ at
essentially the same worst-factor readout. On MPI3D-real, whose arm axes share one timescale,
adding PairSIGReg restores the worst factor under every fitted predictor. The
two settings thus isolate the two components of Theorem~\ref{thm:decomp}, in which the predictor selects the basis and the regularizer secures the subspace.

The seed-level scores explain the large uncertainty of dense+SIGReg on
MPI3D-real. Three runs have high worst-factor readout and two have very low
readout, whereas all five dense+PairSIGReg runs have high readout, so PairSIGReg
makes the factor readout consistent across seeds. The individual worst-factor
scores are:
\begin{center}
\small
\begin{tabular}{@{}lccccc@{}}
\toprule
Representation & Run 1 & Run 2 & Run 3 & Run 4 & Run 5 \\
\midrule
dense+SIGReg & $0.071$ & $0.856$ & $0.885$ & $0.027$ & $0.850$ \\
dense+PairSIGReg & $0.918$ & $0.898$ & $0.904$ & $0.889$ & $0.916$ \\
\bottomrule
\end{tabular}
\end{center}

\subsubsection{Scene variation within MPI3D pairs}
\label{app:mpi3d-scene}

Scene factors are fixed within our MPI3D pairs ($\rho=1$,
Table~\ref{tab:timescales}), so $\rho_{\max}^2>\rho_{\min}$ and the condition
SIGReg inherits from whitening fails. Redrawing the scene of the second frame
with probability $p$ (MPI3D-real, three seeds, worst-arm-factor $R^2$):
\begin{center}
\small
\begin{tabular}{@{}lcccc@{}}
\toprule
Scene change within a pair & never (Table~\ref{tab:ablation-mpi3d}) & $p=.25$ & $p=.5$ & always \\
\midrule
\apsig{} & $.07$ & $.91$ & $.96$ & $.96$ \\
\appair{} & $.89$ & $.84$ & $.73$ & $.78$ \\
\bottomrule
\end{tabular}
\end{center}
With scene changes, SIGReg keeps both arm factors and PairSIGReg is no longer
needed. VICReg likewise puts $98.5\%$ of its variance on the fixed scene. Tuning
its weights and projector width reaches at most $.40$ arm $R^2$, while scene
changes lift it to $.93$.

\subsection{Post-Hoc Alignment of a Fixed Representation}
\label{app:posthoc}

We apply the transformation described in Appendix~\ref{app:posthoc-protocol}
to fixed representations. Table~\ref{tab:posthoc-reacher} compares the resulting
coordinate readout with the full-linear ceiling in
Proposition~\ref{prop:posthoc}(iii).

\begin{table}[htbp]
\centering
\caption{\textbf{Post-hoc coordinate recovery and full linear readout.} Reacher-hard, five seeds
per arm (mean $\pm$ SD). The arms differ only in the training predictor and
regularizer. Full-dimensional $R^2$ is reported once because the map leaves it
unchanged to within $.001$. It averages the three factor columns (wrist,
shoulder $\cos$ and $\sin$), whereas Table~\ref{tab:main} averages the two
physical factors.}
\label{tab:posthoc-reacher}
\small
\begin{tabular}{@{}lccccc@{}}
\toprule
& & \multicolumn{2}{c}{Single-coordinate $R^2$} & \multicolumn{2}{c}{MCC} \\
\cmidrule(lr){3-4}\cmidrule(l){5-6}
Training predictor & Full $R^2$ & native & post-hoc & native & post-hoc \\
\midrule
identity          & $.487_{\pm.008}$ & $.135_{\pm.027}$ & $.321_{\pm.009}$ & $.354_{\pm.034}$ & $.476_{\pm.017}$ \\
dense             & $.952_{\pm.001}$ & $.335_{\pm.072}$ & $.905_{\pm.025}$ & $.558_{\pm.062}$ & $.951_{\pm.013}$ \\
\rowcolor[gray]{0.94}
\apsig{}          & $.905_{\pm.061}$ & $.806_{\pm.113}$ & $.873_{\pm.065}$ & $.886_{\pm.085}$ & $.932_{\pm.038}$ \\
\rowcolor[gray]{0.94}
\appair{}         & $.947_{\pm.003}$ & $.899_{\pm.036}$ & $.917_{\pm.015}$ & $.947_{\pm.019}$ & $.957_{\pm.008}$ \\
\bottomrule
\end{tabular}
\end{table}

Post-hoc alignment changes coordinates within the fixed feature span. Under
an invertible linear transformation, the population full-linear readout is
unchanged and bounds the single-coordinate readout
(Proposition~\ref{prop:posthoc}(iii)). In Table~\ref{tab:posthoc-reacher},
dense-trained features benefit substantially from alignment, whereas the
identity-trained features remain limited by lower full readout. A high full
readout is necessary for high coordinate recovery, but the temporal criterion
also requires suitable lagged structure to find those coordinates.

Training with AP and post-hoc alignment are complementary, as
Theorem~\ref{thm:decomp} suggests. Post-hoc alignment fixes the basis of a given
span and can be applied to an existing encoder, whereas training with AP also shapes
the span, which matters when a non-factor direction competes with a factor
(Table~\ref{tab:certificate}). The released-backbone
results in Table~\ref{tab:transformer-extension} evaluate the former use.
Table~\ref{tab:posthoc-reacher} scores the same five encoders per arm as
Table~\ref{tab:main} (identical checkpoints) on the $1{,}824$-frame
development split, so its native scores differ slightly from the test-split
scores of Table~\ref{tab:main}.

Recovery in Table~\ref{tab:transformer-extension} follows the gaps in the
whitened lag spectrum, as Proposition~\ref{prop:approx} predicts. The
horizontal axis is separated from the rest of the spectrum by $.075$--$.09$,
whereas the vertical axis lies close to a cluster of scene-related
eigenvalues, with a gap of $.042$ for I-JEPA and $.007$ for V-JEPA
(Table~\ref{tab:mpi3d-pairlaw}).

\paragraph{Test protocol and whitening-only control.} The transformation of
Table~\ref{tab:transformer-extension} was fitted and its coordinates matched
before the $102$ test scenes of MPI3D-real were encoded. We then encoded the
$4096$ test windows once, with the same representation, and applied the frozen
maps without refitting, and coordinates stay matched on the $458$ factor-fit
scenes. Table~\ref{tab:table4-test} adds a whitening-only control, the same map
without the temporal rotation. It raises MCC only to $.383$ and $.433$, so
the recovery comes from the rotation step of post-hoc AP.

\begin{table}[htbp]
\centering
\caption{\textbf{Whitening-only control for
Table~\ref{tab:transformer-extension}} (MPI3D test scenes). Maps are fitted
on the unlabelled walk pairs of $366$ training scenes and coordinates are
matched on $458$ factor-fit scenes. Whitening only is post-hoc AP without the
temporal rotation.}
\label{tab:table4-test}
% Test columns of ap-jepa/repro/reviewer_r2_20260924/results/q2/scores/{ijepa,vjepa}/v2.json; MCC and R^2 on the [0,1] scale.
\setlength{\tabcolsep}{6pt}
\footnotesize
\begin{tabular}{@{}ll ccc@{}}
\toprule
Backbone & map & MCC & single $R^2$ & full $R^2$ \\
\midrule
I-JEPA & native & $.283$ & $.084$ & $.915$ \\
 & whitening only & $.383$ & $.147$ & $.913$ \\
 & post-hoc AP & $\mathbf{.909}$ & $\mathbf{.826}$ & $.913$ \\
\addlinespace[3pt]
V-JEPA & native & $.323$ & $.107$ & $.892$ \\
 & whitening only & $.433$ & $.189$ & $.890$ \\
 & post-hoc AP & $\mathbf{.893}$ & $\mathbf{.798}$ & $.890$ \\
\bottomrule
\end{tabular}

\end{table}

\paragraph{Pair construction and the lag spectrum.} The two
pair constructions differ in three ways. The Table~\ref{tab:factor-grid}
training pairs take one step of the same law on both axes (uniform in
$\{-3,\dots,3\}$, reflected, joint zero step redrawn), are one frame apart, and
keep the scene fixed. The Table~\ref{tab:transformer-extension} pairs are the
ends of a $16$-step walk with a different law per axis, and redraw the scene
with probability $.5$. To test the effect directly we built the
Table~\ref{tab:factor-grid} construction in the same manifest format, on the
same scenes and seed, and refitted the map on the same frozen backbones
(first row of Table~\ref{tab:mpi3d-pairlaw}). Every slow direction then has a
lag eigenvalue above $.97$, because the fixed scene contributes directions with
correlation one, and one step of the grid barely moves the arm. The two arm
directions sit at ranks $16$--$17$ (I-JEPA) and $5$ and $14$ (V-JEPA), with
gaps of at most $.004$ to their neighbours, and test MCC falls to $.633$ and
$.410$. This is the tied case of Table~\ref{tab:timescales}, whereas Table~\ref{tab:transformer-extension} uses a pair construction that has the
gap.

\begin{table}[htbp]
\centering
\caption{\textbf{Pair law, eigengap and post-hoc recovery on frozen backbones.}
Each row refits the map of Table~\ref{tab:transformer-extension} on a new
unlabelled manifest ($366$ training scenes, $24$ pairs each, same seed). Only the vertical walk law changes (move probability $q$, step range in cells),
while the horizontal law stays at $q{=}.8$, $\pm1$--$2$. The scene is redrawn
with probability $.5$ except in the first row. $\rho_h,\rho_v$: lag correlation of the grid positions
(reporting only). $g$: distance of the lag eigenvalue of the direction matched
to each axis from the rest of the whitened spectrum (no labels needed once the
direction is identified). $|\mathrm{corr}|$: matched test correlation of that
axis on the $102$ sealed test scenes.}
\label{tab:mpi3d-pairlaw}
% GENERATED by ap-jepa/repro/reviewer_r2_20260924/make_tables.py; edit the script, not this file.
\setlength{\tabcolsep}{2pt}
\footnotesize
\begin{tabular*}{\linewidth}{@{\extracolsep{\fill}}l cc cccc cccc@{}}
\toprule
& \multicolumn{2}{c}{label lag corr.} & \multicolumn{4}{c}{I-JEPA: eigengap $g$ / test $|\mathrm{corr}|$} & \multicolumn{4}{c}{V-JEPA: eigengap $g$ / test $|\mathrm{corr}|$} \\
\cmidrule(lr){2-3}\cmidrule(lr){4-7}\cmidrule(l){8-11}
Vertical walk law & $\rho_h$ & $\rho_v$ & $g_h$ & $h$ & $g_v$ & $v$ & $g_h$ & $h$ & $g_v$ & $v$ \\
\midrule
Table~\ref{tab:factor-grid} pairs & $0.984$ & $0.985$ & $0.003$ & $0.50$ & $0.004$ & $0.77$ & $0.001$ & $0.44$ & $0.001$ & $0.38$ \\
\midrule
$q{=}.5$, $\pm1$ & $0.900$ & $0.972$ & $0.008$ & $0.78$ & $0.062$ & $0.96$ & $0.010$ & $0.80$ & $0.023$ & $0.86$ \\
$q{=}.8$, $\pm1$--$2$ (tied) & $0.896$ & $0.900$ & $0.036$ & $0.89$ & $0.036$ & $0.95$ & $0.005$ & $0.82$ & $0.016$ & $0.80$ \\
$q{=}.9$, $\pm1$--$2$ & $0.899$ & $0.886$ & $0.025$ & $0.87$ & $0.025$ & $0.93$ & $0.012$ & $0.75$ & $0.012$ & $0.70$ \\
$q{=}.7$, $\pm1$--$3$ & $0.897$ & $0.846$ & $0.009$ & $0.84$ & $0.009$ & $0.86$ & $0.014$ & $0.84$ & $0.014$ & $0.78$ \\
$q{=}.9$, $\pm1$--$3$ & $0.899$ & $0.803$ & $0.040$ & $0.89$ & $0.040$ & $0.91$ & $0.032$ & $0.91$ & $0.018$ & $0.86$ \\
$q{=}.85$, $\pm1$--$4$ (Table~\ref{tab:transformer-extension}) & $0.896$ & $0.716$ & $0.090$ & $0.91$ & $0.042$ & $0.91$ & $0.075$ & $0.92$ & $0.007$ & $0.87$ \\
$q{=}.9$, $\pm1$--$5$ & $0.899$ & $0.601$ & $0.127$ & $0.91$ & $0.016$ & $0.72$ & $0.082$ & $0.92$ & $0.009$ & $0.87$ \\
$q{=}.9$, $\pm1$--$6$ & $0.899$ & $0.511$ & $0.124$ & $0.91$ & $0.002$ & $0.30$ & $0.082$ & $0.92$ & $0.004$ & $0.74$ \\
$q{=}.9$, $\pm1$--$8$ & $0.899$ & $0.311$ & $0.125$ & $0.92$ & $0.000$ & $0.10$ & $0.088$ & $0.92$ & $0.011$ & $0.67$ \\
\bottomrule
\end{tabular*}

\end{table}

\subsubsection{Post-hoc AP applied to every method}
\label{app:posthoc-all}

Table~\ref{tab:posthoc-all} applies the post-hoc map to every method of
Tables~\ref{tab:main} and~\ref{tab:factor-grid}, retrained with the same
pairs, encoder and seeds because the original checkpoints are no longer
available.

\begin{table}[htbp]
\centering
\caption{\textbf{Post-hoc AP on every method} (rerun, five seeds, mean).
Native and post-hoc MCC, and full $R^2$ of the native representation. MPI3D
averages its three versions.}
\label{tab:posthoc-all}
\footnotesize
\setlength{\tabcolsep}{2.5pt}
\begin{tabular*}{\linewidth}{@{\extracolsep{\fill}}l ccc ccc ccc ccc ccc@{}}
\toprule
& \multicolumn{3}{c}{Reacher-hard} & \multicolumn{3}{c}{Cartpole} & \multicolumn{3}{c}{MPI3D} & \multicolumn{3}{c}{Falcor3D} & \multicolumn{3}{c}{Isaac3D} \\
\cmidrule(lr){2-4}\cmidrule(lr){5-7}\cmidrule(lr){8-10}\cmidrule(lr){11-13}\cmidrule(l){14-16}
Method & nat. & PH & $R^2$ & nat. & PH & $R^2$ & nat. & PH & $R^2$ & nat. & PH & $R^2$ & nat. & PH & $R^2$ \\
\midrule
BYOL & .593 & .615 & .664 & .516 & .577 & .662 & .338 & .437 & .624 & .840 & .781 & .860 & .711 & .734 & .751 \\
Barlow Twins & .391 & .488 & .480 & .439 & .566 & .682 & .292 & .471 & .512 & .782 & .823 & .860 & .662 & .752 & .735 \\
VICReg & .541 & .557 & .656 & .431 & .504 & .657 & .064 & .078 & .011 & .800 & .786 & .854 & .668 & .756 & .729 \\
SimDINO & .458 & .739 & .647 & .492 & .605 & .775 & .269 & .269 & .327 & .612 & .745 & .773 & .626 & .824 & .814 \\
LeJEPA & .326 & .491 & .581 & .364 & .630 & .757 & .374 & .629 & .824 & .440 & .777 & .891 & .299 & .467 & .536 \\
dense+SIGReg & .558 & .940 & .959 & .605 & .736 & .868 & .299 & .558 & .608 & .792 & .794 & .929 & .463 & .827 & .834 \\
\apsig{} & .909 & .891 & .937 & .685 & .708 & .860 & .231 & .443 & .422 & .923 & .828 & .941 & .702 & .836 & .808 \\
\appair{} & .886 & .958 & .957 & .676 & .716 & .850 & .390 & .666 & .889 & .895 & .756 & .938 & .700 & .818 & .802 \\
\bottomrule
\end{tabular*}
\end{table}

The map helps when the span keeps the factors and timescales differ, but it
cannot exceed full $R^2$ and does not separate tied timescales (Falcor3D).
On MPI3D it raises MCC although the label timescales are tied.
Appendix~\ref{app:gap-real} shows that recovery follows the gap in the
representation's own lag spectrum, which can be nonzero when two axes change
the image differently. The ordering of \apsig{} and \appair{} differs slightly
from Tables~\ref{tab:main} and~\ref{tab:factor-grid} on some benchmarks, by
less than the seed standard deviations reported there, while PairSIGReg still
prevents the loss of a factor on MPI3D.

\subsubsection{Frozen I-JEPA and V-JEPA on native control videos}
\label{app:natural-video}

We fit the map on frozen I-JEPA and V-JEPA features of DeepMind Control videos
paired only by a fixed frame lag, and score it on held-out episodes.

\begin{table}[htbp]
\centering
\caption{\textbf{Post-hoc AP on native control videos.} MCC of the raw
coordinates and after the map. Full $R^2$ changes by at most $.003$.}
\label{tab:natural-video}
\footnotesize
\begin{tabular}{@{}lcccc@{}}
\toprule
& \multicolumn{2}{c}{I-JEPA} & \multicolumn{2}{c}{V-JEPA} \\
\cmidrule(lr){2-3}\cmidrule(l){4-5}
Video (pair lag) & raw & AP & raw & AP \\
\midrule
Reacher (LeWM frame step) & .499 & .762 & .453 & .700 \\
Reacher (stride $7$) & .479 & .753 & .335 & .494 \\
Cartpole (stride $4$) & .438 & .824 & .513 & .541 \\
\bottomrule
\end{tabular}
\end{table}

The map improves MCC in all six settings (Table~\ref{tab:natural-video}),
and shuffling frames in time removes the gain (MCC $.06$--$.11$).

\subsection{Few-Label Calibration and Overlay Results}
\label{app:few-label}

The calibration and overlay protocols are specified in
Appendix~\ref{app:calibration-protocol}. Table~\ref{tab:readout-full} compares
native and post-hoc coordinates under the same reported calibration budgets.

\begin{table}[htbp]
\centering
\caption{\textbf{Reacher-hard shoulder readout.} Test error in degrees (lower
is better) across calibration budgets $K$. Entries are the median over 100 calibration draws per seed, then the mean over five training seeds. The lower block applies the label-free post-hoc
rotation of Appendix~\ref{app:posthoc} before reading out.}
\label{tab:readout-full}
\small
\begin{tabular}{@{}lcccc@{}}
\toprule
Representation & $K{=}2$ & $K{=}8$ & $K{=}64$ & $K{=}1024$ \\
\midrule
LeJEPA            & $87.9$ & $85.8$ & $82.1$ & $79.6$ \\
dense+SIGReg      & $85.9$ & $83.4$ & $78.7$ & $76.4$ \\
\rowcolor[gray]{0.94}
\apsig{}          & $12.6$ & $11.3$ & $10.8$ & $10.7$ \\
\rowcolor[gray]{0.94}
\appair{}         & $\mathbf{8.9}$ & $\mathbf{8.4}$ & $\mathbf{8.2}$ & $\mathbf{8.2}$ \\
\midrule
\multicolumn{5}{@{}l}{\emph{with post-hoc rotation}} \\
LeJEPA            & $87.3$ & $87.5$ & $84.8$ & $83.8$ \\
dense+SIGReg      & $10.9$ & $9.8$  & $9.6$  & $9.6$ \\
\apsig{}          & $18.4$ & $16.6$ & $16.0$ & $15.8$ \\
\appair{}         & $9.3$  & $8.5$  & $8.3$  & $8.2$ \\
\bottomrule
\end{tabular}
\end{table}

Table~\ref{tab:readout-full} shows that additional calibration labels have
limited benefit when the native coordinates are poorly suited to the prescribed
readout. At $K=2$, \appair{} reaches $8.9^\circ$ shoulder error, compared with
$85.9^\circ$ for dense+SIGReg. At $K=1024$, the dense control still has
$76.4^\circ$ error, and the last paragraph of this section compares it with a
full-dimensional decoder. For the wrist, from $K=8$ upward \apsig{} and \appair{} reach $R^2=0.981$ and
$0.982$, against $0.259$ for dense+SIGReg. We omit the wrist at $K=2$, because
with two samples every nonconstant coordinate has absolute sample correlation
one and this criterion cannot select a coordinate.

The lower block holds each encoder fixed and applies post-hoc alignment before
calibration. Dense+SIGReg then reaches $10.9^\circ$ at $K=2$, closing most of
the native-coordinate gap. \appair{} is already aligned and changes little after this transformation.

The overlay evaluation in Figure~\ref{fig:reacher-joint-readout} has mean shoulder error $16.6^\circ$ for
\appair{} and $59.1^\circ$ for dense+SIGReg. Both AP variants have wrist error
of about $11^\circ$, compared with $57.3^\circ$ for the dense control. These
measurements describe the overlay evaluation, rather than the $K=2$
calibration setting.

\paragraph{Is the label-free pair the right one?}
\label{app:label-ledger}
The $K$ in Table~\ref{tab:readout-full} counts only the labels spent after the
encoder is frozen. The shoulder pair is chosen on unlabelled frames, using only
the prior that the shoulder is a circular joint, which is given to every arm.
For each run we also compute
the \emph{oracle} pair, that is, the pair with the smallest test error when sign and
offset are fitted on all $4096$ training labels. This bounds what any pair rule
could achieve with more supervision. Table~\ref{tab:label-budget} applies the
same code, frames and draws to all eight Reacher-hard arms, including VICReg,
BYOL, Barlow Twins and dense+PairSIGReg. For both AP arms the label-free pair is
the oracle pair in $5/5$ seeds, with a clear CV
margin to the runner-up in $9$ of the $10$ runs ($\approx.19$ against
$\approx.33$). For every control it is not, since no pair stands out. The selected CV is within $.017$ of the runner-up, and the selected pair ranks
$32$--$495$ of $496$. The $K=2$ gap is not a property of the selection rule,
however. Even with all $4096$ labels, the best native pair of any control has an
error of $35$--$79^\circ$ (arm means). The shoulder is simply not carried by any coordinate
pair of those representations. A full-dimensional ridge readout recovers it
given enough labels (Figure~\ref{fig:mechanism-body}(c)). Dense+SIGReg needs
about $120$ labels (log-log interpolation between $K=64$ and $256$) to match
the two-label AP error and reaches $7.4^\circ$ at
$K=1024$ (dense+PairSIGReg reaches $7.6^\circ$), while LeJEPA, VICReg, BYOL and Barlow
Twins remain at $18$--$48^\circ$ even then. With two labels every arm is at $81$--$90^\circ$. Only the post-hoc rotation, which also uses no labels, brings the dense
controls to the AP regime ($10.7$--$10.9^\circ$).

\begin{table}[htbp]
\centering
\caption{\textbf{Two-label readout under one budget for all Reacher-hard arms.}
Sealed test trajectories, five confirmation seeds and unmodified readout code. Oracle:
the selected pair equals the pair with the smallest test error given all $4096$
training labels. Rank: position of the selected pair in that ordering.}
\label{tab:label-budget}
% GENERATED by ap-jepa/repro/reviewer_r2_20260924/make_tables.py; edit the script, not this file.
\setlength{\tabcolsep}{3pt}
\footnotesize
\begin{tabular*}{\linewidth}{@{\extracolsep{\fill}}l c c c c c c@{}}
\toprule
& \multicolumn{3}{c}{label-free pair, native} & best pair & ridge, all $32$ & label-free pair, \\
\cmidrule(lr){2-4}
Representation & $=$ oracle & rank / $496$ & $K{=}2$ & $K{=}4096$ & $K{=}2$ / $K{=}1024$ & post-hoc, $K{=}2$ \\
\midrule
LeJEPA & $0/5$ & $138$--$484$ & $87.9_{\pm1.0}$ & $61.5_{\pm2.2}$ & $88.0$ / $38.5$ & $87.3_{\pm2.3}$ \\
VICReg & $0/5$ & $350$--$495$ & $87.0_{\pm2.2}$ & $47.1_{\pm4.2}$ & $86.9$ / $23.1$ & $88.4_{\pm1.5}$ \\
BYOL & $0/5$ & $143$--$466$ & $75.5_{\pm9.6}$ & $34.9_{\pm2.4}$ & $81.4$ / $18.4$ & $77.0_{\pm8.6}$ \\
Barlow Twins & $0/5$ & $124$--$477$ & $89.4_{\pm0.7}$ & $78.7_{\pm3.3}$ & $90.0$ / $47.8$ & $85.9_{\pm6.4}$ \\
\midrule
dense+SIGReg & $0/5$ & $227$--$472$ & $85.9_{\pm1.8}$ & $40.6_{\pm3.4}$ & $84.7$ / $7.4$ & $10.9_{\pm0.4}$ \\
dense+PairSIGReg & $0/5$ & $32$--$475$ & $82.6_{\pm7.2}$ & $44.4_{\pm3.5}$ & $84.3$ / $7.6$ & $10.7_{\pm0.5}$ \\
\rowcolor[gray]{0.94}
\apsig{} & $5/5$ & $1$ & $12.6_{\pm4.9}$ & $10.7_{\pm3.9}$ & $86.0$ / $10.4$ & $18.4_{\pm15.6}$ \\
\rowcolor[gray]{0.94}
\appair{} & $5/5$ & $1$ & $8.9_{\pm0.4}$ & $8.2_{\pm0.4}$ & $85.7$ / $7.7$ & $9.3_{\pm0.5}$ \\
\bottomrule
\end{tabular*}

\end{table}

\subsection{Regularization Weights}
\label{app:eta}

\subsubsection{Marginal regularization weight}

The $\lambda$ sweep in Figure~\ref{fig:ablation-body}(b) covers
$\lambda\in\{0.003,0.01,0.03,0.1\}$ on two synthetic settings, the safe
$\rho=(0.70,0.60)$ and the dangerous $\rho=(0.97,0.50)$. It includes all four
arms with three development seeds each, $d_{\mathrm{latent}}=32$, and $100$
epochs, for $96$ runs in total. Each job differs from its $\lambda=0.01$
counterpart only in $\lambda$. The panel shows the dangerous setting,
where the regularizer matters most, and the safe setting is flatter.

So that no arm is favoured through its hyperparameter, each arm also selects its
own $\lambda$ under one rule. We average the worst-factor probe $R^2$ over seeds,
take the best $\lambda$, and break ties by MCC. On the dangerous setting the rule
returns $\lambda=0.1$ for identity and $0.03$ for the other three arms, and on
the safe setting $0.1$ and $0.01$. The ordering of the arms is the same under
per-arm selection as under a shared $\lambda$.

\subsubsection{Pair-penalty weight}

The pair weight $\eta$ scales only the additive joint term.
Figure~\ref{fig:ablation-body}(c) sweeps
$\eta\in\{0.03,0.1,0.3,1,3\}$ on the $(0.95,0.60)$ setting at the shared
$\lambda=0.03$, with five development seeds per point. MCC stays within
$.821$--$.850$ across this $100$-fold range, against $.839$ for \apsig{},
$.720$ for dense+SIGReg and $.322$ for LeJEPA, and full $R^2$ stays within
$.83$--$.84$ up to $\eta=1$, falling to $.797$ only at $\eta=3$. The choice of
$\eta$ is therefore not critical. The confirmation runs use $\eta=0.1$ on this
setting. On its five confirmation seeds the two AP variants are tied ($.856$
and $.855$ MCC in Table~\ref{tab:full}), as in the sweep.

\subsection{Timescales and the Approximate-Identifiability Bound}
\label{app:assumptions}

We measure the two quantities the theory depends on, the timescale spectrum of
the factors and the readout deficit $\delta$ of Proposition~\ref{prop:approx},
on the pairs used for training. No encoder is retrained, and labels are used
only to score.

\begin{table}[htbp]
\centering
\caption{\textbf{Lag-one correlations of the scored factors} on the training
pairs, at the stride used for training. A $(\cos,\sin)$ pair of one angle forms
a tied block by construction, and its block mean is used. $\Delta\rho$ is the smallest gap between
distinct blocks, and it prices the basis through \eqref{eq:rotation-penalty}.
It differs from the spectral gap $g$ of Appendix~\ref{app:gap-real},
which is measured against the whole lag spectrum, including non-factor
directions.}
\label{tab:timescales}
\small
\setlength{\tabcolsep}{4pt}
\begin{tabular}{@{}llc@{}}
\toprule
Benchmark (pairs) & Lag-one correlation per factor & $\Delta\rho$ \\
\midrule
Reacher-hard (stride 56) & wrist $.746$; shoulder $(\cos,\sin)$ $.263/.251$ & $.49$ \\
Cartpole (stride 16) & slider $.967$; hinge $(\cos,\sin)$ $.661/.658$ & $.31$ \\
Finger (stride 8) & $(\cos,\sin)$: prox.\ $.591/.887$; distal $.815/.941$; hinge $.883/.872$ & $.004$ \\
MPI3D, all versions (Table~\ref{tab:factor-grid}) & horizontal $.985$, vertical $.985$; scene $1$ & $<10^{-3}$ \\
MPI3D walk (Table~\ref{tab:transformer-extension} rotation) & horizontal $.896$, vertical $.716$; scene $\approx.50^{a}$ & $.18$ \\
Falcor3D & camera $x/y/z$ $.875/.874/.874$ & $<10^{-3}$ \\
Isaac3D & robot $x/y$ $.935/.819$; light dir.\ $.879$; three others $.699$--$.701$ & $.002^{b}$ \\
\bottomrule
\end{tabular}\\[3pt]
\begin{minipage}{\linewidth}\footnotesize
$^{a}$Fraction of pairs that keep the scene. $^{b}$Between camera height,
object scale and light intensity. The other gaps are at least $.056$.
\end{minipage}
\end{table}

\paragraph{Timescales.} Table~\ref{tab:timescales} separates the benchmarks
into two groups. On Reacher-hard and Cartpole the joints move on clearly different
timescales, and the predictor edit is where the MCC gain comes from
(Tables~\ref{tab:ablation} and~\ref{tab:full}). On our MPI3D and Falcor3D pairs the scored factors
share one correlation, so \eqref{eq:rotation-penalty} gives the predictor no
basis preference. The MPI3D result is consistent with this, since the gain over
dense+SIGReg comes from PairSIGReg, and the predictor edit under PairSIGReg is
neutral. On Isaac3D the predictor can separate at most the three
factors whose correlations are distinct.

\begin{table}[htbp]
\centering
\caption{\textbf{Bound of Proposition~\ref{prop:approx} on Reacher-hard.} Five seeds per arm (mean, SD in the text). Whitened $32$-dimensional
representations on $20{,}000$ training pairs. The factor block uses the
measured factor lag matrix. ``Bound'' is $2\|K-K_0\|/g$, capped at $1$
(vacuous) and averaged over per-seed bounds, and ``meas.''\ is the measured sine of the largest principal angle
between the $K$-eigen-directions and the factor directions. The shoulder is a
tied $(\cos,\sin)$ block.}
\label{tab:certificate}
\small
\setlength{\tabcolsep}{3.5pt}
\begin{tabular}{@{}lcc ccc ccc@{}}
\toprule
& & & \multicolumn{3}{c}{Wrist} & \multicolumn{3}{c}{Shoulder block} \\
\cmidrule(lr){4-6}\cmidrule(l){7-9}
Training arm & $\delta$ & $\|K-K_0\|$ & gap $g$ & bound & meas. & gap $g$ & bound & meas. \\
\midrule
identity+SIGReg & $1.44$ & $.436$ & $.020$ & n/a$^{\ast}$ & $.100$ & $.171$ & n/a$^{\ast}$ & $.998$ \\
dense+SIGReg    & $.146$ & $.050$ & $.399$ & $.25$ & $.049$ & $.094$ & $1$ & $.222$ \\
\rowcolor[gray]{0.94}
\apsig{}        & $.266$ & $.056$ & $.473$ & $.24$ & $.037$ & $.167$ & $.70$ & $.164$ \\
\rowcolor[gray]{0.94}
\appair{}       & $.155$ & $.047$ & $.493$ & $.19$ & $.029$ & $.191$ & $.49$ & $.133$ \\
\bottomrule
\end{tabular}\\[2pt]
{\footnotesize $^{\ast}$$\delta>1$, outside the scope of the proposition. The identity arm has lost the shoulder (block $R^2=.003$).}
\end{table}

\paragraph{Approximation bound.} For each run we compute $\delta$,
$\|K-K_0\|$, the bound of Proposition~\ref{prop:approx}(ii) and the actual
angle between the eigen-directions of $K$ and the factor directions
(Table~\ref{tab:certificate}). Summed over the three factor columns, $\delta$
averages $.15$--$.27$ for the dense and AP arms, while the identity arm loses
the shoulder ($\delta=1.44$). The measured $\|K-K_0\|$ ($.047\pm.005$ for
\appair{}) is well below the worst case $\varepsilon(\delta)$, and the bound is
informative. For \appair{} it guarantees the wrist to $\sin\theta\le.19$
(actual $.029$) and the shoulder block to $.49$ (actual $.133$). The bound holds
in all $15$ dense and AP runs, supporting Proposition~\ref{prop:approx}
empirically. It also shows how the regularizer and the predictor interact. The
dense arm retains a non-factor direction whose lag eigenvalue ($.361$) lies
$.094$ above the shoulder block, so its shoulder is not certified. For \appair{} every non-factor eigenvalue is below $.06$, and it gives the tightest bounds of all arms.

\subsection{How Far the Benchmarks Satisfy the Assumptions}
\label{app:assumption-diag}

On the training pairs of every benchmark, the factor transitions are nearly
reversible (antisymmetric part of the lag matrix $\le1.1\%$) and nearly
diagonal (off-diagonal part $\le0.6\%$). The factors are bounded and not
Gaussian (excess kurtosis $-0.8$ to $-1.5$), while the learned marginals are
close to Gaussian ($|\text{skewness}|\le.22$). Gaussianity enters the theory
only to exclude harmonics. Table~\ref{tab:assumption-break} breaks one
assumption at a time in the setting of Table~\ref{tab:app-whitening-anisotropy}, using non-Gaussian noise, a coupling
$\bigl(\begin{smallmatrix}0.95&c\\0&0.50\end{smallmatrix}\bigr)$ that breaks
diagonal dynamics, or
$\bigl(\begin{smallmatrix}0.95&-c\\c&0.50\end{smallmatrix}\bigr)$ that
breaks reversibility.

\begin{table}[htbp]
\centering
\caption{\textbf{Breaking one assumption at a time.} MCC after $20$k steps,
mean over five seeds.}
\label{tab:assumption-break}
\footnotesize
\begin{tabular}{@{}lccc@{}}
\toprule
Assumption violated in the data & LeJEPA & \apsig{} & \appair{} \\
\midrule
none & .937 & .995 & .997 \\
Gaussianity: $t_5$ noise & .954 & .989 & .992 \\
Gaussianity: $t_3$ noise & .907 & .938 & .934 \\
Gaussianity: Laplace noise & .954 & .987 & .991 \\
Gaussianity: uniform noise & .885 & .993 & .996 \\
diagonal dynamics: $c=0.1$ & .929 & .989 & .992 \\
diagonal dynamics: $c=0.2$ & .885 & .975 & .986 \\
diagonal dynamics: $c=0.3$ & .798 & .957 & .982 \\
reversibility: $c=0.1$ & .942 & .995 & .997 \\
reversibility: $c=0.2$ & .953 & .993 & .995 \\
reversibility: $c=0.3$ & .956 & .990 & .993 \\
\bottomrule
\end{tabular}
\end{table}

Recovery degrades gradually and stays above LeJEPA in every case.

\subsection{Timescale Gap and Coordinate Recovery on Real Dynamics}
\label{app:gap-real}

\begin{figure}[htbp]
\centering
\includegraphics[width=0.75\linewidth]{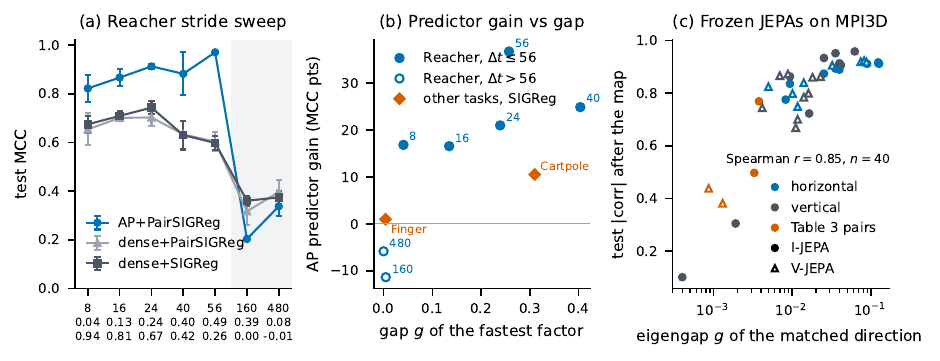}
\caption{\textbf{Timescale gap and coordinate recovery.} \textbf{(a)}
Reacher-hard trained from scratch at seven strides (three seeds, sealed test
trajectories). Tick labels give the stride, $\rho_w-\rho_s$ and $\rho_s$ of the
training pairs. Grey band: the shoulder is unpredictable ($\rho_s\approx0$).
\textbf{(b)} Predictor-only MCC gain against the gap of the fastest factor,
$g=\min(\rho_w-\rho_s,\rho_s)$. Reacher-hard: \appair{} minus dense+PairSIGReg. Other
control tasks: \apsig{} minus dense+SIGReg, five confirmation seeds.
\textbf{(c)} Frozen I-JEPA/V-JEPA
with the map of Table~\ref{tab:transformer-extension}, refitted on ten
unlabelled MPI3D pair laws (Table~\ref{tab:mpi3d-pairlaw}). The plot shows each
axis's sealed-test correlation against the eigengap of its matched direction.}
\label{fig:gap-real}
\end{figure}

Proposition~\ref{prop:approx} makes a specific prediction. What matters for a
factor is its gap $g_i$ to the rest of the lag spectrum, including the
non-factor directions, whose lag correlation is near zero once a factor
decorrelates. The gap between two factors is only one part of $g_i$. We test
this prediction in three settings with real, non-Gaussian dynamics, choosing
them so that small gaps occur (Figure~\ref{fig:gap-real}). All scores are on held-out data.

\paragraph{Reacher-hard stride sweep.} The stored training set is a $113$-frame
render grid per episode (hop $8$). We rebuilt it exactly and formed pairs at
strides $\Delta t\in\{8,\dots,480\}$ from the same trajectories. Each stride has
the same number of pairs ($90{,}100$ where available, otherwise all of them),
the same number of gradient steps, and the same development and test frames.
Only the factor lag correlations change. At $\Delta t=56$ the pairs are exactly
those of Table~\ref{tab:main}. We train \appair{}, dense+PairSIGReg (the
predictor-only control) and dense+SIGReg with the settings of the confirmation runs
(Table~\ref{tab:reacher-stride}). While both factors are predictable
($\Delta t\le56$), the predictor gain is positive at every gap $g>0$, with $+.168$ MCC at $g=.04$ and $+.166$ at $.13$, $+.210$ at $.24$, and
$+.249$ and $+.367$ at $.40$ and $.26$ ($\Delta t=40,56$). Two-label shoulder readout
reaches the regime of Table~\ref{tab:readout-full} only at the two longest strides
($9.4$--$9.7^\circ$ at $\Delta t\in\{40,56\}$, against $39$--$59^\circ$ for
$\Delta t\le24$). Even at the smallest tested gap ($.04$), the predictor
still adds $.168$ MCC.

The gain does not grow monotonically with $g$, so we read the sweep only
by its sign. The long strides confirm the second half of the prediction. For
$\Delta t\ge160$ the shoulder decorrelates ($\rho_s\le.005$) and joins the
near-zero lag spectrum of the non-factor directions, so its gap $g$ vanishes
even though $\rho_w-\rho_s=.39$ at $\Delta t=160$. The shoulder is then
unpredictable from one frame to the next, no method recovers it (MCC below
$.400$ for every arm), and the predictor gain is negative, as expected when
$g=0$. Recovery thus requires every factor to stand apart from the whole
spectrum, not only from the other factors, exactly as
Proposition~\ref{prop:approx} states.

\begin{table}[htbp]
\centering
\caption{\textbf{Reacher-hard stride sweep.} Three seeds ($41$--$43$), sealed
test trajectories. $\rho_w,\rho_s$: lag correlations of the wrist and the
shoulder $(\cos,\sin)$ block on the training pairs. $g=\min(\rho_w-\rho_s,\rho_s)$.
AP gain: \appair{} minus dense+PairSIGReg. Full $R^2$: mean over the three factor
columns. $K{=}2$: label-free two-label shoulder readout, $20$ draws. P and S
denote PairSIGReg and SIGReg. Because these runs use three seeds and the sealed test trajectories, the $\Delta t=56$ row differs slightly from Table~\ref{tab:main}.}
\label{tab:reacher-stride}
% GENERATED by ap-jepa/repro/reviewer_r2_20260924/make_tables.py; edit the script, not this file.
\setlength{\tabcolsep}{2pt}
\footnotesize
\begin{tabular*}{\linewidth}{@{\extracolsep{\fill}}r ccc ccc c ccc c@{}}
\toprule
& \multicolumn{3}{c}{training pairs} & \multicolumn{3}{c}{test MCC} & AP gain & \multicolumn{3}{c}{full $R^2$} & $K{=}2$ ($^\circ$) \\
\cmidrule(lr){2-4}\cmidrule(lr){5-7}\cmidrule(lr){9-11}
$\Delta t$ & $\rho_w$ & $\rho_s$ & $g$ & AP+P & dense+P & dense+S & & AP+P & dense+P & dense+S & AP+P \\
\midrule
$8$ & $0.98$ & $0.94$ & $0.04$ & $.822_{\pm.057}$ & $.654_{\pm.066}$ & $.674_{\pm.036}$ & $+.168$ & $.998$ & $.998$ & $.998$ & $59.1$ \\
$16$ & $0.95$ & $0.81$ & $0.13$ & $.866_{\pm.034}$ & $.701_{\pm.010}$ & $.709_{\pm.021}$ & $+.166$ & $.945$ & $.973$ & $.969$ & $39.9$ \\
$24$ & $0.91$ & $0.67$ & $0.24$ & $.912_{\pm.011}$ & $.703_{\pm.036}$ & $.743_{\pm.027}$ & $+.210$ & $.919$ & $.962$ & $.958$ & $38.9$ \\
$40$ & $0.82$ & $0.42$ & $0.40$ & $.882_{\pm.088}$ & $.633_{\pm.009}$ & $.630_{\pm.059}$ & $+.249$ & $.961$ & $.953$ & $.960$ & $9.7$ \\
$56$ & $0.75$ & $0.26$ & $0.26$ & $.970_{\pm.003}$ & $.603_{\pm.038}$ & $.598_{\pm.028}$ & $+.367$ & $.949$ & $.949$ & $.950$ & $9.4$ \\
\midrule
$160$ & $0.39$ & $0.00$ & $0.00$ & $.203_{\pm.002}$ & $.317_{\pm.058}$ & $.360_{\pm.021}$ & $-.114$ & $.259$ & $.446$ & $.538$ & $88.5$ \\
$480$ & $0.06$ & $-0.01$ & $0.00$ & $.338_{\pm.040}$ & $.396_{\pm.051}$ & $.374_{\pm.028}$ & $-.058$ & $.404$ & $.474$ & $.465$ & $63.6$ \\
\bottomrule
\end{tabular*}

\end{table}

\paragraph{Other control tasks.} Finger-spin is the natural small-gap case. At
its stride the lag correlations of proximal $\sin$ ($.887$) and hinge $\cos$
($.883$) differ by $.004$. The whitened factor-lag spectrum
($.941,.892,.879,.870,.814,.588$) has three eigenvalues within $.022$. The
predictor gain in MCC there is $+.010$ under SIGReg, against $+.105$ on Cartpole
($g=.31$) and $+.326$ on Reacher-hard. On Finger every arm reaches a full $R^2$ of
about $.40$, so $\delta$ lies outside the range of Proposition~\ref{prop:approx}.

\paragraph{Frozen JEPAs on MPI3D.} The post-hoc map needs no training, so we
can vary the pair law freely (Table~\ref{tab:mpi3d-pairlaw}). Across ten laws,
two axes and two backbones, the eigengap of the matched direction predicts the
sealed-test recovery of that axis (Spearman $r=.85$, $n=40$), and low recovery
occurs only at small eigengaps, namely $.38$--$.77$ in the Table~\ref{tab:factor-grid}
construction ($g\le.004$), and $.30$ and $.10$ for I-JEPA when the vertical axis
falls into the cluster of scene directions ($\rho\approx.5$), although
$\rho_h-\rho_v$ is then largest. Conversely, equal position correlations
($\rho_h=.896$, $\rho_v=.900$) still give I-JEPA an eigengap of $.036$ and
recovery of $.89$/$.95$, because the two axes change the image differently. The
quantity that decides recovery is therefore the gap in the representation's own
lag spectrum, which is measurable without labels.

\subsection{LeWM with the AP Terms}
\label{app:lewm-planning}

\paragraph{Setup.} We keep LeWM's architecture, data, training recipe
and official evaluation \citep{maes2026leworldmodel} and add the diagonal
term and the PairSIGReg joint term to its loss with weights $\beta$ and
$\eta$, on embedding pairs a fixed gap apart. We use $\beta=\eta=1$ and gap $1$ on Reacher and Two-Room, and $\beta=0.1$, $\eta=1$ and gap $3$ on Cube, tuned on
evaluation seeds separate from the reported one. Planning uses $50$ episodes
(seed $42$), CEM with $300$ samples and $30$ iterations, and the tenth
training epoch of every run.

\begin{table}[htbp]
\centering
\caption{\textbf{LeWM with and without the AP terms.} Planning success per
training seed (mean), successes over $250$ episodes (evaluation seeds
$42$--$46$), and native MCC and full $R^2$ averaged over training seeds. Cube
scores cover the cube and end-effector positions and the gripper.}
\label{tab:lewm-full}
\footnotesize
\begin{tabular}{@{}llcc@{}}
\toprule
Task & Metric & LeWM & LeWM + AP terms \\
\midrule
Reacher & planning success (\%) & $82$ / $82$ ($82$) & $86$ / $86$ ($86$) \\
 & successes of $250$ & $220$ / $212$ & $229$ / $221$ \\
 & native MCC & $.443$ & $.772$ \\
 & full $R^2$ & $.999$ & $1.000$ \\
\addlinespace[2pt]
Two-Room & planning success (\%) & $86$ / $84$ ($85$) & $100$ / $100$ ($100$) \\
 & successes of $250$ & $220$ / $215$ & $250$ / $250$ \\
 & native MCC & $.399$ & $.795$ \\
 & full $R^2$ & $.996$ & $.999$ \\
\addlinespace[2pt]
Cube & planning success (\%) & $74$ / $72$ / $72$ ($72.7$) & $78$ / $76$ / $80$ ($78.0$) \\
 & native MCC & $.352$ & $.448$ \\
 & full $R^2$ & $.973$ & $.927$ \\
 & cube position error (cm) & $1.3$ & $1.2$ \\
\bottomrule
\end{tabular}
\end{table}

\begin{figure}[htbp]
\centering
\includegraphics[width=0.6\linewidth]{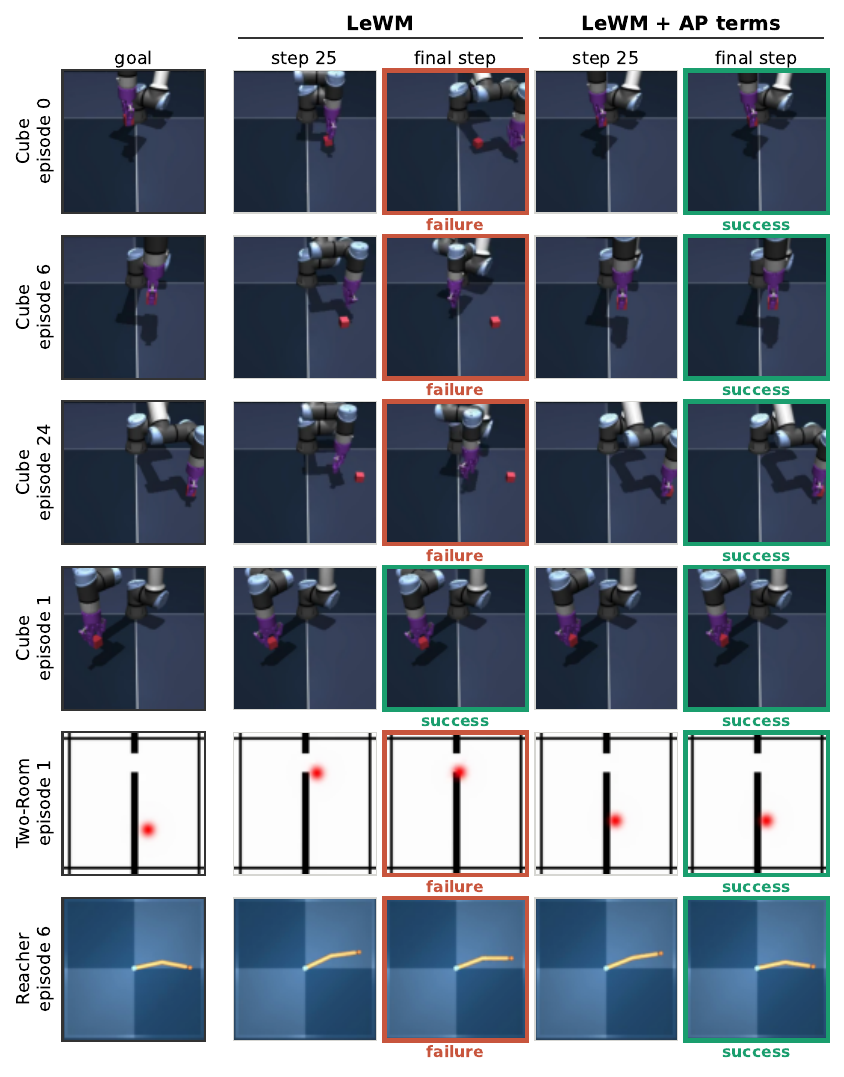}
\caption{\textbf{Goal-image planning rollouts} (official evaluation, seed
$42$, training seed $42$). For each task, the rows are the first episode(s) in
official order on which only the AP model succeeds. These are $3$ of $5$ on Cube (the reverse occurs on $3$), $1$ of $7$ on Two-Room (never the reverse), and $1$ of $7$ on Reacher (the reverse occurs on $5$). Cube episode $1$ is the first
on which both succeed.\label{fig:lewm-cube}}
\end{figure}

\paragraph{Results.} The AP terms raise native MCC on all three tasks
and planning success on every training seed of Two-Room and Cube
(Table~\ref{tab:lewm-full}). On Reacher the difference is within noise over
$250$ episodes. On Two-Room, the diagonal term alone reaches $50/50$ and the
PairSIGReg term alone $45/50$, against $43/50$ for LeWM (one training seed
each). Figure~\ref{fig:lewm-cube} shows example episodes.

\paragraph{Single-factor control.} Here the goal fixes one factor (a
Reacher shoulder angle within $0.1$\,rad, or a Two-Room $x$ or $y$ position
within $16$ pixels, with $160$ start--goal pairs). We select the slowest native
coordinates by lag autocorrelation without labels, fit a linear readout on
$16$ labeled frames, and plan on its squared error
(Table~\ref{tab:lewm-single}).

\begin{table}[htbp]
\centering
\caption{\textbf{Single-factor control.} Success rate (\%) over $160$
start--goal pairs, mean over both training seeds and, for the $16$-label
readouts, over six label draws per seed.}
\label{tab:lewm-single}
\footnotesize
\setlength{\tabcolsep}{4pt}
\begin{tabular}{@{}lcccccc@{}}
\toprule
& \multicolumn{2}{c}{Reacher shoulder} & \multicolumn{2}{c}{Two-Room $x$} & \multicolumn{2}{c}{Two-Room $y$} \\
\cmidrule(lr){2-3}\cmidrule(lr){4-5}\cmidrule(l){6-7}
Planning cost from & LeWM & + AP & LeWM & + AP & LeWM & + AP \\
\midrule
slowest native coordinates, $16$ labels & $9.0$ & $31.5$ & $9.9$ & $35.3$ & $22.3$ & $34.3$ \\
all $192$ coordinates, $16$ labels & $25.1$ & $23.8$ & $20.8$ & $37.2$ & $26.2$ & $38.6$ \\
all $192$ coordinates, all labels & $74.1$ & $69.4$ & $98.4$ & $98.1$ & $95.6$ & $97.5$ \\
goal image & $72.8$ & $73.4$ & $90.0$ & $99.7$ & $53.4$ & $98.4$ \\
\bottomrule
\end{tabular}
\end{table}

\subsection{Computational Cost}
\label{app:overhead}

We time the trainer of Table~\ref{tab:main} on Reacher-hard ($d=32$, batch
$256$, one A100, mean of three runs). An epoch takes $2.89$\,s for LeJEPA,
$3.33$\,s for dense+SIGReg, $3.07$\,s for \apsig{} and $3.76$\,s for
\appair{}. Peak memory ($3{,}166$\,MiB) and checkpoint size ($2.9$\,MB) are
identical across methods.

At $d=2048$ and batch $1024$, the loss takes $2.0$\,ms with \apsig{},
$9.8$\,ms with \appair{} and $18.9$\,ms with dense+SIGReg. Post-hoc AP needs
no training. On $100{,}000$ $1280$-dimensional features it takes $10.6$\,s and
stores one $d\times d$ matrix ($6.5$\,MB).

\end{document}